\pdfoutput=1
\documentclass[11pt]{article}

\usepackage[preprint]{acl}

\usepackage{times}
\usepackage{latexsym}
\usepackage[T1]{fontenc}
\usepackage[utf8]{inputenc}
\usepackage{microtype}
\usepackage{inconsolata}
\usepackage{graphicx}
\usepackage{amsmath}
\usepackage{amssymb}
\usepackage{booktabs}
\usepackage{multirow}
\usepackage{xcolor}

\title{Checkpoint Jitter in LLM Fine-Tuning:\\ Measurement, Mechanisms, and Reliable Evaluation}

\author{Shijie Dong$^{1}$ \quad Zixiang Jin$^{2}$ \quad Jiaxuan Li$^{3}$ \quad Shihao Dong$^{4}$ \quad Yan Wang$^{5}$ \\[4pt]
  \small $^{1}$Graduate School of Information, Production and Systems, Waseda University \\
  \small $^{2}$School of Economics and Management, Dalian University of Technology \\
  \small $^{3}$School of Computer Science and Engineering, University of Electronic Science and Technology of China \\
  \small $^{4}$Tsingcode \quad $^{5}$School of Software Technology, Zhejiang University \\[3pt]
  \small\ttfamily \href{mailto:tou@ruri.waseda.jp}{tou@ruri.waseda.jp} \quad \href{mailto:handsomejzx@163.com}{handsomejzx@163.com} \quad \href{mailto:lijiaxuan@std.uestc.edu.cn}{lijiaxuan@std.uestc.edu.cn} \\
  \small\ttfamily \href{mailto:dongshihaozhenshuai@outlook.com}{dongshihaozhenshuai@outlook.com} \quad \href{mailto:22651149@zju.edu.cn}{22651149@zju.edu.cn}}

\begin{document}
\maketitle

\begin{abstract}
Fine-tuning practice reads the score of a single checkpoint as the state of the model, yet item by item much of what changes between checkpoints is transient, and more samples cannot remove it.
In supervised fine-tuning of three LLM families at a constant learning rate of $10^{-5}$ or more, about 85\% of the mean squared change in an item's pass rate between checkpoints 125 steps apart does not persist. We call this non-persistent part \emph{checkpoint jitter}. At $10^{-5}$, 90\% of it decorrelates within about 55 steps.
Data order drives most of this item-specific jitter. The jitter variance grows with the learning rate $\eta$, scales close to $\eta/\sqrt{B}$ across batch sizes $B$, as in Adam's scaling rule, and nearly vanishes once the rate has decayed.
To estimate per-item pass rates reliably under jitter, we introduce SSF, an online state-space filter that includes the jitter in each current estimate and carries only the persistent item state forward.
After a shared 64-sample start, SSF uses 4 samples per item at each checkpoint; the plain estimate needs 3.86 times as many for equal accuracy.
SSF beats all 15 online baselines, including the strongest, the mixed model GLMM-AR1, in all 26 main runs and ranks first in 15 of 16 evaluation settings, including both RL settings.
Allocating samples by its posterior, SSF keeps its accuracy with 2.28 samples instead of 4.
In six constant-rate runs, weight-averaging the last 8 checkpoints beats the best of them, picked on disjoint items, by 1.06 pass@1 points.
\end{abstract}

\section{Introduction}
\label{sec:intro}

Checkpoints are how we watch a language model learn, and fine-tuning practice reads scores off single checkpoints.
We pick the checkpoint to release by its benchmark score \citep{Nishida:2025:instability}.
RL pipelines pick training prompts by their current per-item pass rate \citep{Qu:2025:mopps,Zhu:2026:kgps}.
Studies of forgetting count examples that flip from correct to wrong during training \citep{Toneva:2018:forgetting}.
Each use reads a checkpoint's score as the model's state and change between checkpoints as learning.
Yet at a constant learning rate, stochastic gradients keep the weights fluctuating \citep{Mandt:2017:sgd}.
Optimisation theory describes this noise in the weights; we measure what it does to individual test items.
We ask three questions. How much of the change in an item's pass rate persists across checkpoints? What sets the part that does not? And how can we evaluate a model reliably in its presence?

\begin{figure}[t]
  \centering
  \includegraphics[width=\columnwidth]{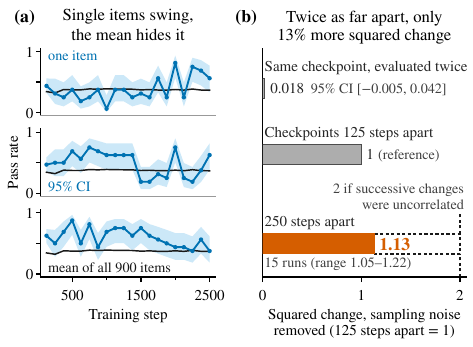}
  \caption{Checkpoint jitter. (a) Pass rates of the items at the quartiles of pooled pass rate among the 214 in $[0.3, 0.7]$, at 20 checkpoints, 125 steps apart (Qwen2.5-1.5B, constant $\eta = 10^{-5}$; 16 samples, 64 at the first; band: 95\% Wilson interval). (b) Mean squared change in pass rate, net of sampling noise, each relative to its own 125-step baseline: one checkpoint evaluated twice (12 runs) and 250 steps apart (15 runs, constant $\eta \ge 10^{-5}$). Uncorrelated zero-mean increments would give 2; by the two-lag estimate $2 - 1.13$, 87\% of 125-step change does not persist (about 85\% across estimators).}
  \label{fig:teaser}
\end{figure}

\begin{figure*}[t]
  \centering
  \includegraphics[width=\textwidth]{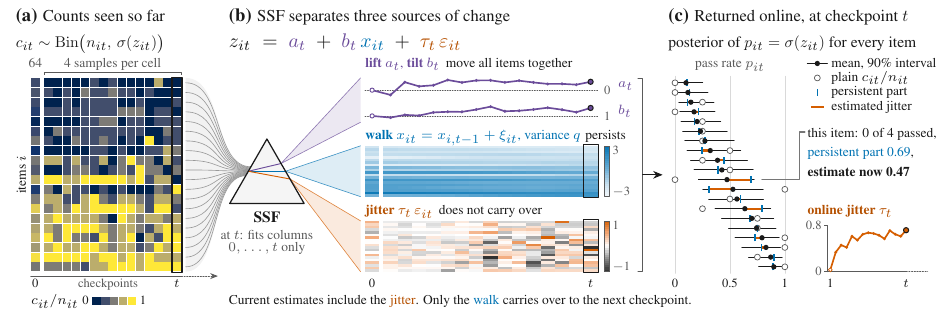}
  \caption{SSF at checkpoint $t$ (step 2000) of the run of Figure~\ref{fig:teaser}a; rows: 20 items sorted by posterior mean pass rate (App.~\ref{app:ssf}).
  (a) Input: counts so far, 4 samples per item and checkpoint (64 at the start).
  (b) Fit: lift $a_t$, tilt $b_t$, walk $x_{it}$ and jitter $\tau_t\varepsilon_{it}$ (posterior means, logit scale); GLMM-AR1 (\S\ref{sec:comparators}) has no tilt and one jitter variance.
  (c) Returned: posterior mean, 90\% interval of $p_{it}$ (blue tick: without the jitter; orange: estimated jitter), online jitter $\tau_t$. Notation: \S\ref{sec:ssf-model}.}
  \label{fig:overview}
\end{figure*}

Net of sampling noise, the mean squared difference between two evaluations of one checkpoint is just 1.8\% of that between
adjacent checkpoints, 125 steps apart (Figure~\ref{fig:teaser}b, \S\ref{sec:jitter-size}).
More samples cannot remove inter-checkpoint change.

Across 15 supervised fine-tuning runs at constant learning rates $\eta \ge 10^{-5}$, doubling the gap from 125 to 250 steps raises the mean squared change in item pass rates by just 13\%, where uncorrelated zero-mean changes would double it. Across estimators, about 85\% of the 125-step change does not persist.
We call this non-persistent part \emph{checkpoint jitter}: an item can look learned at one checkpoint and forgotten at the next (Figure~\ref{fig:teaser}a).
Reordering the same examples regenerates most of it (\S\ref{sec:jitter-mechanism}), and at $10^{-5}$, 90\% of it decorrelates within about 55 steps.
Only 0.26\% of it is common to all items, so averages hide it (\S\ref{sec:jitter-size}).

With few samples per checkpoint, a tracker of item pass rates must pool across checkpoints; pooling that ignores jitter mistakes
swings for learning, and pooling that smooths too hard misses real change.
Our \emph{state-space filter} SSF (\S\ref{sec:ssf}, Figure~\ref{fig:overview}) splits each logit pass rate online into a global lift and tilt, a persistent item walk and jitter.
SSF includes the jitter in its estimate of the current checkpoint's pass rates; only the walk carries over.
\begin{itemize}
  \item \textbf{Measurement.} Jitter dominates item change: at constant $\eta \ge 10^{-5}$, most adjacent-checkpoint change is jitter in 15 main runs of three families and in single-epoch, LoRA, code, 3B and 7B runs.
  \item \textbf{Mechanisms.} Jitter variance grows with $\eta$ and scales close to $\eta/\sqrt{B}$ across batch sizes $B$, as in Adam's scaling rule \citep{Malladi:2022:sde}. Data order sets most of it, bf16 rounding almost none. Decay nearly removes it, yet data order leaves decayed runs apart (\S\ref{sec:jitter}).
  \item \textbf{Reliable evaluation.} At 4 samples per item and checkpoint after a 64-sample start, SSF matches the plain estimate $c/n$ from 3.86 times as many and is calibrated (\S\ref{sec:experiments}). In all 26 runs it beats all 15 online baselines; its edge over the strongest, GLMM-AR1, is about 2\% in sample efficiency, and it is 3.45$\times$ faster on 6 timed runs. It ranks first in 15 of 16 settings (Table~\ref{tab:main}).
  \item \textbf{Practice.} Sample across the history, average the last checkpoints rather than pick one, and let SSF's posterior allocate samples (\S\ref{sec:practice}).
\end{itemize}
We will release the code of SSF and all comparators, and the per-run outputs.

\section{Related Work}
\label{sec:related}

\paragraph{Evaluation noise.}
\citet{Heineman:2025:neurips} rank benchmarks by signal over checkpoint noise and average scores over checkpoints, \citet{Madaan:2024:variance} quantify seed variance, \citet{Nishida:2025:instability} average or ensemble pretraining checkpoints, and \citet{Wang:2025:map} merge them to curb parameter noise.
Per-item gain and loss counts need a null model \citep{Xu:2026:phantom}; evaluations need error bars \citep{Miller:2024:arxiv}.
Per-example curves fluctuate in pretraining \citep{Chang:2023:curves} and retrained models disagree (churn; \citealp{Bhojanapalli:2021:churn}); we ask how much in-run change persists.

\paragraph{Per-item pass-rate estimation.}
\citet{Chen:2021:codex} give the unbiased pass@$k$ estimator; \citet{Kazdan:2025:passk} and \citet{Verine:2026:passk} estimate it from few samples with beta-binomial and empirical-Bayes priors, and FAQ \citep{Wu:2026:faq} pairs a Bayesian factor model with active querying.
To steer RL rollouts, MoPPS \citep{Qu:2025:mopps} keeps discounted Beta posteriors, KGPS \citep{Zhu:2026:kgps} a per-prompt Kalman filter, and VIP \citep{Nguyen:2026:vip} a Gaussian process.
tinyBenchmarks \citep{Polo:2024:icml} and Fluid Benchmarking \citep{Hofmann:2025:colm} score models on few items with item response theory, the latter also during pretraining; dynamic IRT \citep{Ma:2026:dynirt} tracks a learner, not every item.
Classic repeated-measures models pair serial correlation with measurement error, the \emph{nugget} \citep{Diggle:1988:repeated}, and structural state-space models pair a drifting state with it \citep{Harvey:1989:structural,Durbin:2012:statespace}; glmmTMB \citep{Brooks:2017:glmmtmb} fits generalised linear mixed models (GLMMs) with AR(1) random effects.
SSF adds a global tilt and a jitter variance that follows training (\S\ref{sec:comparators}).

\paragraph{Averaging, schedules and SGD noise.}
Weight averaging helps along a trajectory (SWA, \citealp{Izmailov:2018:swa}; LAWA, \citealp{Kaddour:2022:lawa}), most at high learning rates \citep{Sanyal:2023:ewa}, and across fine-tuned models \citep{Wortsman:2022:soups}.
Snapshot ensembles combine one trajectory's checkpoints \citep{Huang:2017:snapshot}, and Temporal Sampling recovers forgotten answers by sampling across them \citep{Li:2025:temporal}.
Warmup-stable-decay (WSD; \citealp{Hu:2024:minicpm}) and a constant rate with a short final decay (cooldown; \citealp{Hagele:2024:scaling}) match cosine decay.
Decay damps fast oscillation \citep{Wen:2024:rivervalley,Liu:2025:thermo}; full-batch gradient descent trains at the edge of stability \citep{Cohen:2021:eos}. SGD's noise scale goes as $\eta/B$ \citep{Mandt:2017:sgd,Smith:2018:bayesian}, Adam's scaling rule as $\eta/\sqrt{B}$ \citep{Malladi:2022:sde}; jitter follows the latter (\S\ref{sec:jitter-batch}).

\paragraph{Order and example dynamics.}
As most adjacent-checkpoint change at constant $\eta \ge 10^{-5}$ is jitter, one correct-to-wrong flip says little about forgetting.
Data order and seeds cause large fine-tuning variance \citep{Dodge:2020:finetuning}; any one source of nondeterminism yields as much run diversity as all combined \citep{Summers:2021:nondeterminism}; optimiser memory can make order effects first-order in $\eta$ \citep{Sweeney:2026:order}.
Forgetting events \citep{Toneva:2018:forgetting} and dataset cartography \citep{Swayamdipta:2020:cartography} track per-example variability; others probe memory and latent dynamics \citep{Sevetlidis:2026:tomography,Sevetlidis:2026:memory,Hu:2023:latent}.

\section{Checkpoint Jitter}
\label{sec:jitter}

\subsection{Setup}
\label{sec:jitter-setup}

We fully fine-tune three base models: OLMo-2-1B \citep{OLMo:2025:olmo2}, Qwen2.5-1.5B \citep{Yang:2024:qwen25} and Llama-3.2-1B \citep{Meta:2024:llama32}. All are trained on MetaMathQA \citep{Yu:2024:metamath} (a 20k-example pool or a nested 5k pool).
Two 3B and two 7B models (10 and 12 runs) replicate the main findings: SSF leads GLMM-AR1 in all 22 runs ($F$ ratio at 7B: 1.009 on the 20k pool, 1.042 on 5k; \S\ref{sec:jitter-lr}, \S\ref{sec:jitter-schedule}, \S\ref{sec:accuracy}; App.~\ref{app:3b}, \ref{app:7b}).
Each run takes 2500 AdamW steps of 64 examples, with a checkpoint every 125 steps.
The 26 main runs (OLMo 8, Qwen 10, Llama 8) have a peak learning rate $\eta$ of $2\times10^{-6}$, $10^{-5}$ or $3\times10^{-5}$: 20 hold $\eta$ constant after warm-up and 6 decay it with a cosine schedule.
Three further WSD branches restart from a constant-LR run at step 2000 and decay $\eta$ linearly to zero \citep{Hagele:2024:scaling}; we use them in \S\ref{sec:jitter-schedule} and \S\ref{sec:practice}.
We evaluate each checkpoint on $I = 900$ items: the 500 MATH-500 problems \citep{Hendrycks:2021:math,Lightman:2023:arxiv}, 200 GSM8K problems \citep{Cobbe:2021:gsm8k} and 200 Reasoning Gym problems \citep{Stojanovski:2025:rg}. At temperature 1.0 we draw 64 samples per item at the first checkpoint and 16 at later ones (32 for items rarely solved at first; App.~\ref{app:setup}).

\subsection{Measuring jitter}
\label{sec:jitter-def}

Let $\hat p_{it} = c_{it}/n_{it}$ be the observed pass rate of item $i$ at checkpoint $t$ ($c_{it}$ of $n_{it}$ correct), with $v_{it} = \hat p_{it}(1-\hat p_{it})/(n_{it}-1)$ its unbiased sampling variance.
For two independent reads $a$ and $b$ of an item (two checkpoints, or two evaluations of one), the noise-corrected \emph{semivariance}
\[
\mathrm{sv}(a,b) = \tfrac12\left[(\hat p_a - \hat p_b)^2 - v_a - v_b\right]
\]
has expectation $\tfrac12(p_a - p_b)^2$.
Its mean over items and checkpoint pairs $h$ checkpoints apart, $h = 1,\dots,8$, is the \emph{variogram} $\gamma(h)$: half the noise-free squared change over $h$ checkpoints.
We fit the line $\gamma(h) = g_0 + g_1 h$ (App.~\ref{app:share}, Figure~\ref{fig:vario}b).
The slope $g_1$ measures change that accumulates with distance, i.e.\ persistent learning.
The intercept $g_0$, the \emph{nugget}, measures change that is present at every lag but does not carry over to the next evaluated checkpoint; we call it \emph{checkpoint jitter}.
Its \emph{share} $s = g_0/\gamma(1)$ estimates the fraction of adjacent-checkpoint change that is jitter, if persistent change is linear in the lag.
Because $g_0$ is a variance of pass rates, it shrinks near 0 and 1; the \emph{effective jitter} $\tau^2_{\mathrm{eff}} = g_0 / \overline{p^2(1-p)^2}$ removes this dependence on accuracy. To first order it is the jitter variance on the logit scale, $\tau_t^2$ in SSF (\S\ref{sec:ssf}).

To isolate evaluation noise, we re-sample 12 runs at steps 1250, 1875 and 2500 with 32 fresh samples per item: two reads of one checkpoint have expected semivariance zero, so any excess is evaluation noise.
Intervals in Sections~\ref{sec:jitter-size}--\ref{sec:jitter-schedule} are 95\% item-bootstrap intervals unless stated otherwise.

\begin{figure*}[t]
\centering
\includegraphics[width=\textwidth]{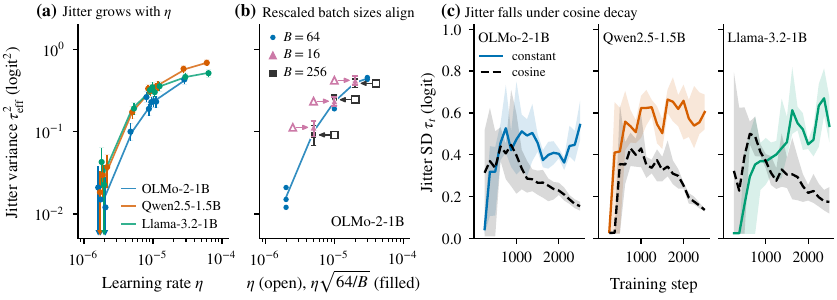}
\caption{Jitter grows with $\eta$, scales close to $\eta/\sqrt{B}$ across batch sizes and falls under cosine decay.
(a) Effective jitter $\tau^2_{\mathrm{eff}}$ against learning rate $\eta$ for 30 constant-LR runs on the 20k pool (95\% intervals, arrows: truncated; lines: family means; App.~\ref{app:lrext}).
(b) OLMo-2-1B at $B = 16$ and 256 against the 13 $B = 64$ runs (line: their means): open at $\eta$, filled at $\eta\sqrt{64/B}$, where the line meets all six intervals.
(c) Online jitter $\tau_t$ of SSF (checkpoints $0,\dots,t$), for constant-LR and cosine runs at $\eta = 10^{-5}$ (mean and range of 4 subsample seeds; App.~\ref{app:ssf}).}
\label{fig:jitter}
\end{figure*}

\subsection{Jitter dominates item change}
\label{sec:jitter-size}

Over the 12 runs, two reads of one checkpoint differ by 0.018 [$-$0.005, 0.042] of the adjacent-checkpoint semivariance: the change between neighbours is a property of the checkpoints.

Most of that change is jitter.
Pooled over the 15 constant-LR runs with $\eta \ge 10^{-5}$, the squared change of an item over 250 steps is only 1.13 times that over 125 steps (Figure~\ref{fig:teaser}b), where uncorrelated zero-mean changes would double it.
The \emph{two-lag share} $s_2 = 2 - \gamma(2)/\gamma(1)$ turns this ratio into the jitter share (1 if no change persists, 0 for a random walk): $s_2 = 0.867$ [0.846, 0.885].
Across estimators that do not assume a line, the jitter share is 0.72--0.92, about 85\%; the two-lag share stays at 0.80--0.89 for spacings of 60 to 750 steps (App.~\ref{app:share}).
Jitter is fast: in four densely saved 1--1.5B windows (one run per family, constant $\eta = 10^{-5}$), checkpoints 10 steps apart share 0.606 of their jitter, those 100 apart almost none, and 90\% decorrelates within 55.1 [43.2, 71.8] steps (90\% interval; App.~\ref{app:dense}).
A fast transient (the jitter) plus a walk fits all four windows (App.\ Figure~\ref{fig:densefits}); a transient alone gives $s_2 = 0.98$, above every run, and $s_2$ recovers the jitter's share in matching simulations (App.~\ref{app:ident}).
The estimated line-based share $s$ is 0.81--1.03 in three constant-rate runs that see 160k examples once, 0.83--0.98 in four LoRA runs and 0.95--1.02 in three code runs (App.~\ref{app:single}, \ref{app:c3}, \ref{app:code}).

\paragraph{Jitter is item-specific.}
Subtracting the per-checkpoint mean pass rate splits the jitter exactly into a common and an item-specific part.
Over these 15 runs the shift common to all items accounts for just 0.26\% [0.11\%, 0.42\%] of the estimated jitter. Jitter moves items separately and largely averages out in the benchmark score, whose checkpoint noise \citet{Heineman:2025:neurips} study (App.~\ref{app:globalitem}).
Greedy verdicts (greedy-answer correctness) carry the same jitter: in 15 constant-LR runs that store them (a partly different set), 14.5\% of items flip between adjacent checkpoints and barely more, 15.3\%, over 1000 steps (App.~\ref{app:greedy}).

\subsection{Jitter grows with the learning rate}
\label{sec:jitter-lr}

Figure~\ref{fig:jitter}a plots $\tau^2_{\mathrm{eff}}$ against $\eta$ ($2\times10^{-6}$ to $6\times10^{-5}$) for 30 constant-LR runs (15 main, 15 further; App.~\ref{app:lrext}, \ref{app:seeds}).
In every family, mean $\tau^2_{\mathrm{eff}}$ rises with each higher $\eta$ (Qwen: 0.0285 to 0.6929).
Every run at a higher $\eta$ exceeds every run of its family at the next lower $\eta$ under all three jitter estimates: the line's intercept $g_0$, the two-lag estimate $2\gamma(1)-\gamma(2)$ and the intercept of a saturating fit (App.~\ref{app:share}).
Jitter also rises with $\eta$ at 3B and on OLMo-2-7B, and at constant $10^{-5}$ it is larger at 7B than at 1--1.5B (App.~\ref{app:3b}, \ref{app:7b}).
At RL's lower rates ($\eta \le 10^{-6}$) it is small, in line with this trend (App.~\ref{app:rl}).

\subsection{Jitter scales close to \texorpdfstring{$\eta/\sqrt{B}$}{eta/sqrt(B)} across batch sizes}
\label{sec:jitter-batch}

When the batch size $B$ changes, the governing step-size variable is $\eta/B$ in SGD noise-scale theory \citep{Mandt:2017:sgd,Smith:2018:bayesian} and $\eta/\sqrt{B}$ in Adam's scaling rule \citep{Malladi:2022:sde}.
We train OLMo-2-1B at batch sizes $B = 16$ and 256 (main runs: 64) on the same 160k examples in the same order. Their learning rates lie on the three lines through $(B,\eta) = (64, 10^{-5})$ that fix $\eta$, $\eta/\sqrt{B}$ or $\eta/B$. Over these six runs and the 13 constant-LR OLMo-2 runs at $B = 64$, we fit $\log\tau^2_{\mathrm{eff}}$ as a quadratic in $\log\eta - c\log(B/64)$ (Appendix~\ref{app:batch}).
The exponent is $c = 0.530$ [0.448, 0.615] (95\%): $c = 0$ ($\eta$) and $c = 1$ ($\eta/B$) are excluded ($p < 10^{-9}$), $c = \tfrac12$ ($\eta/\sqrt{B}$) is not ($p = 0.36$). On the $\eta/\sqrt{B}$ line $\tau^2_{\mathrm{eff}}$ is 0.236, 0.265 and 0.246 at $B = 16$, 64 and 256; at fixed $\eta$ it falls from 0.424 to 0.092 (Fig.~\ref{fig:jitter}b).
With two Qwen2.5-1.5B runs, both families share $c = 0.540$.
So at fixed jitter a 4-fold batch allows $4^{0.54} = 2.1$ times the learning rate.
The full square-root rule, which also rescales Adam's $\beta$ and $\epsilon$, gives the same jitter as fixed $\beta$ and $\epsilon$ in a $B = 256$ run (App.~\ref{app:batch}).

\subsection{Decay nearly removes jitter}
\label{sec:jitter-schedule}

Within a run, decay nearly stops new jitter.
In the last quarter of all 6 cosine runs (steps 1875--2500), the jitter variance $g_0$ is at most 0.066 of the matched constant-LR run's.
At the end of the WSD cooldown (steps 2313--2500), it is 0.046 [$-$0.045, 0.154] of the constant-LR parent's over the same steps, but greedy verdicts still flip at 0.61 of its rate (App.~\ref{app:cooldown}, \ref{app:greedy}).
Decay acts the same way at 3B and 7B and in 3-epoch runs (App.~\ref{app:3b}, \ref{app:7b}, \ref{app:r4}).
SSF's online jitter s.d.\ $\tau_t$ falls under cosine decay, not at constant LR (Fig.~\ref{fig:jitter}c).

Decayed runs still end apart, mostly because of data order.
WSD cooldowns branched from one step-2000 state with different data orders end apart by 0.74 [0.66, 0.82] of the per-checkpoint jitter at a constant rate, and their greedy verdicts differ on 10--18\% of items. Same-order replays end only 0.07 apart, so data order sets about nine tenths of this spread (Appendix~\ref{app:cooldown}).

\subsection{What generates jitter}
\label{sec:jitter-mechanism}

From one main-setup parent run per family (20k pool, $\eta = 10^{-5}$ constant) we branch 125-step forks at steps 1500 and 2250. All families share four kinds, with two replicates each: a replay, a relative weight perturbation of $10^{-7}$, the same examples in a new order, and new examples.
For each kind we measure how far its two replicates diverge, relative to the parent's adjacent-checkpoint change, so 1 means a fresh draw of the jitter (App.\ Table~\ref{tab:mechanism}; 90\% intervals).

\paragraph{Set by data order, not by rounding.}
The mini-batch order since the branch point sets most of the jitter \citep[cf.][]{Dodge:2020:finetuning}: a fork with the same examples in a new order regenerates 0.66--0.85 of it across families, while forks that keep the order (replay, weight perturbation) give only 0.054--0.136 over these 125 steps.
New examples act like a new order; at 7B, a new order regenerates 0.77 and same-order forks only 0.03--0.09 (App.~\ref{app:mechanism}).
Two stochastic bf16 roundings of one fp32 state explain at most 2.1\% of the lag-1 jitter, and fp32 evaluation leaves it unchanged on OLMo-2: jitter lies in the trained weights.

\section{SSF: A Lift-Tilt Filter}
\label{sec:ssf}

\subsection{Model}
\label{sec:ssf-model}

\paragraph{Notation.}
Items are $i = 1, \dots, I$ and checkpoints are $t = 0, \dots, T$; column $t = 0$ is a densely sampled start checkpoint (step 125 in the main runs).
At checkpoint $t$ we draw $n_{it}$ samples for item $i$, and $c_{it}$ of them are correct.
The per-item pass rate is $p_{it}$, and $\mathrm{pass@}k_{it} = 1 - (1 - p_{it})^k$.

\paragraph{Observation and state.}
SSF models
\begin{align*}
c_{it} &\sim \mathrm{Bin}(n_{it}, p_{it}), \quad p_{it} = \sigma(z_{it}), \\
z_{it} &= a_t + b_t\, x_{it} + \tau_t\, \varepsilon_{it}, \quad \varepsilon_{it} \sim \mathcal{N}(0, 1), \\
x_{it} &= x_{i,t-1} + \xi_{it}, \quad \xi_{it} \sim \mathcal{N}(0, q), \quad x_{i0} \sim \pi,
\end{align*}
with $(a_0, b_0) = (0, 1)$, $\sigma$ the logistic function and $\varepsilon_{it}$ independent across evaluated checkpoints.
The prior $\pi$ of the initial states is a smoothed nonparametric maximum-likelihood estimate on a grid; a normal one is as accurate (\S\ref{sec:edge}).

\paragraph{Three sources of change.}
The lift $a_t$ (a global logit shift) and the tilt $b_t$ (a global logit scale) move all items together (Figure~\ref{fig:overview}b).
The walk (item state) $x_{it}$ carries persistent item-specific learning; its step variance $q$ is one number per run.
The jitter $\tau_t \varepsilon_{it}$ does not carry over to the next evaluated checkpoint.
Its standard deviation $\tau_t$ (logit scale) is estimated at every checkpoint and lightly smoothed.

\paragraph{Relation to dynamic GLMMs.}
SSF is a dynamic generalised linear mixed model (a logistic model whose item effects evolve over checkpoints; \S\ref{sec:related}) with two features: jitter renewed at every evaluated checkpoint with a variance $\tau_t^2$ that follows training, as Section~\ref{sec:jitter} measures, and a global tilt $b_t$ besides the lift.
The standard specification GLMM-AR1 (\S\ref{sec:comparators}) has a constant jitter variance and no tilt; Section~\ref{sec:edge} measures what each feature contributes.

\subsection{Online Filter}
\label{sec:ssf-filter}

At checkpoint $t$, SSF refits the model on columns $0, \dots, t$, warm-started from the fit at $t-1$ (with occasional fresh restarts), and reports the posterior at $t$.
The fit is EM (expectation--maximisation) on a grid of item states, with the jitter integrated out by quadrature; the E-step is a forward-backward pass over these columns, and the M-step updates $\pi$, the per-checkpoint parameters $(a_t, b_t, \log \tau_t)$ and $q$ (App.~\ref{app:ssf}).
Fitted to the whole run, the same model gives the reference \emph{offline smoother} SS. SSF's constants come from runs outside the main 26.

\subsection{What SSF Estimates}
\label{sec:ssf-estimates}

For each item, SSF returns the posterior of $p_{it}$, including the item's own jitter at $t$ given the count $c_{it}$. It estimates the pass rate of the checkpoint actually evaluated, not a smoothed trend. The item marked in Figure~\ref{fig:overview}c passes 0 of 4 samples, yet SSF puts it at 0.47 (0.69 without jitter).
The posterior mean of $1 - (1 - p_{it})^k$ gives every pass@$k$ from the same fit, and the predictive distribution of new samples gives intervals (\S\ref{sec:calibration}).
With a free lift $a_t$ and equal sample counts, the fitted mean pass@1 over items equals the observed mean (App.~\ref{app:ssf}). SSF thus leaves the benchmark score intact and adds per-item estimates (prompt filtering, \S\ref{sec:practice}), pass@$k$ for $k \ge 2$ (App.~\ref{app:largek}), $a_t$, $b_t$, $q$ and $\tau_t$ (\S\ref{sec:instrument}).

\paragraph{How much borrowing is worth.}
Jitter caps what pooling across checkpoints can gain, however long the run.
A local Gaussian approximation of the posterior quantifies this: with $m$ samples in a cell (one item at one checkpoint), the model's estimate is worth $m_{\mathrm{eq}} = m + n_0$ samples, where
\[
n_0 = \frac{1}{p(1-p)\,\bigl(\tau_t^2 + b_t^2 P_x\bigr)},
\]
$p = p_{it}$, and $P_x$ is the prior variance of the item state given the other checkpoints (Appendix~\ref{app:ssf}).
Since $P_x \ge 0$ and SSF assumes independent jitter (apt at 125 steps, 1--1.5B; App.~\ref{app:dense}, \ref{app:ssf2}), the other checkpoints are worth $n_0 \le 1 / \bigl(p(1-p)\,\tau_t^2\bigr)$ samples, whatever they show.
SSF's gain over $c/n$ ($F$, \S\ref{sec:protocol}) falls as jitter rises (Figure~\ref{fig:results}b).

\section{Tracking Experiments}
\label{sec:experiments}

\subsection{Protocol}
\label{sec:protocol}

\paragraph{Estimation and held-out samples.}
Methods track each item's pass rate online; each run has 900 items and 19 scored checkpoints, and every scored cell $(i,t)$ has 16 or 32 samples.
For each of 4 subsample seeds, we draw $m=4$ samples per cell for estimation and hold out the rest (12 or 28) as ground truth.
All methods see the same estimation samples plus the start checkpoint $t=0$ with 64 samples per item.

\paragraph{Error and factor $F$.}
For each item we average the squared error of a method's pass@1 estimate against the held-out rate over subsample seeds and checkpoints and subtract the exact unbiased variance of the held-out rate, the noise of the truth.
The sample-equivalent factor $F_M$ is the expected squared error of the plain 4-sample estimate $c/n$ \citep{Chen:2021:codex} divided by method $M$'s error, both summed over items.
$F_M$ counts only samples at scored checkpoints ($F_M = 4$ matches 16 plain samples). For equal error, $c/n$ needs $2.10\times$ SSF's total budget with 64 start samples and $3.19\times$ with 4 (255 against 80 per item); there SSF beats WK-F (\S\ref{sec:comparators}) and, on subsample seed 0, GLMM-AR1 (App.~\ref{app:startbudget}).
A ratio $F_{\mathrm{SSF}}/F_M$ above 1 favours SSF.
We pool runs by the geometric mean of per-run factors; intervals are 95\% percentile intervals from 300 item-bootstrap replicates (Appendix~\ref{app:setup-protocol}; seed and run resampling: Appendix~\ref{app:boot}).

\begin{table*}[t]
\centering
\footnotesize
\setlength{\tabcolsep}{2.0pt}
\begin{tabular}{@{}lcccc|ccccccc|cc|ccc@{}}
\toprule
 & \multicolumn{4}{c|}{Main runs} & \multicolumn{7}{c|}{Other recipes and data} & \multicolumn{2}{c|}{Fast change} & \multicolumn{3}{c}{Other} \\
 & & & Cos. & 5k + & Fresh & 1 & & & DPO & Clip & Lin. & From & RL from & Other & & \\
Method & All & 5k & decay & cos. & seeds & epoch & OOD & LoRA & start & on/off & decay & base & DPO$^\ast$ & RL$^\ast$ & 3B & Code \\
Runs & 26 & 8 & 6 & 9 & 9 & 5 & 5 & 4 & 2 & 6 & 6 & 25 & 2 & 2 & 10 & 3 \\
\midrule
Plain $c/n$ & 1.00 & 1.00 & 1.00 & 1.00 & 1.00 & 0.99 & 0.99 & 1.01 & 1.00 & 1.00 & 1.00 & 1.00 & 0.99 & 1.00 & 1.00 & 1.00 \\
\multicolumn{17}{@{}l}{\textit{Per-checkpoint empirical Bayes}} \\
BB-V / LinMix & 1.28 & 1.27 & 1.26 & 1.26 & 1.30 & 1.30 & 1.50 & 1.25 & 1.24 & 1.24 & 1.33 & 1.28 & 1.17 & 1.20 & 1.22 & 1.32 \\
ZOIBB & 1.27 & 1.26 & 1.26 & 1.26 & 1.28 & 1.28 & 1.42 & 1.24 & 1.24 & 1.23 & 1.31 & 1.27 & 1.18 & 1.19 & 1.21 & 1.28 \\
VIP-post$^\ddagger$ & 0.88 & 0.81 & 0.85 & 0.81 & 0.90 & 1.00 & 0.62 & 0.97 & 0.91 & 0.91 & 0.90 & 0.88 & 0.94 & 1.05 & 1.03 & 0.94 \\
\multicolumn{17}{@{}l}{\textit{Online trackers}} \\
MoPPS (decay 1.0) & 1.79 & 1.42 & 1.48 & 1.47 & 2.14 & 2.26 & 4.74 & 2.88 & 2.65 & 2.08 & 2.37 & 1.98 & 1.87 & 6.98 & 1.38 & 4.43 \\
MoPPS (decay 0.5) & 1.63 & 1.35 & 1.59 & 1.45 & 1.75 & 2.07 & 1.12 & 1.99 & 1.84 & 1.72 & 1.89 & 1.39 & 1.99 & 3.16 & 1.86 & 1.95 \\
KGPS-pub-lr$^\dagger$ & 1.87 & 1.42 & 1.76 & 1.59 & 2.14 & 2.59 & 1.50 & 2.42 & 2.48 & 2.02 & 2.41 & 1.09 & 2.62 & 4.62 & 1.88 & 2.67 \\
KGPS-pub-g & 1.19 & 1.04 & 1.20 & 1.11 & 1.25 & 1.38 & 0.78 & 1.00 & -- & 1.05 & 1.53 & 1.13 & -- & -- & -- & -- \\
FAQ-pred & 1.98 & 1.53 & 2.06 & 1.90 & 2.26 & 2.43 & 2.44 & 2.53 & 2.65 & 2.03 & 2.80 & 1.52 & -- & -- & 1.68 & 2.85 \\
\multicolumn{17}{@{}l}{\textit{Statistical models (glmmTMB)}} \\
GLMM-0 & 3.31 & 2.64 & 3.25 & 3.02 & 3.80 & 4.30 & \underline{5.38} & 3.87 & 4.34 & 3.53 & 4.80 & 2.87 & 3.66 & 8.96 & 2.89 & 5.20 \\
GLMM-AR1 & \underline{3.79} & \underline{2.90} & \underline{3.83} & \underline{3.52} & \underline{4.29} & \underline{4.53} & 5.36 & \underline{4.56} & \underline{5.12} & \underline{3.75} & \underline{5.50} & \underline{3.04} & \underline{5.09} & \underline{9.55} & \underline{3.27} & \textbf{5.59} \\
\multicolumn{17}{@{}l}{\textit{Our baselines}} \\
BBH-L & 3.19 & 2.22 & 3.11 & 2.72 & 3.83 & 4.09 & 5.30 & 4.40 & 4.64 & 3.37 & 5.07 & 2.82 & 4.60 & 9.27 & 2.69 & 5.38 \\
LCB2F & 3.06 & 2.35 & 2.72 & 2.48 & 3.55 & 3.84 & 4.36 & 3.90 & 4.13 & 3.21 & 4.29 & 2.66 & 4.06 & 8.80 & 2.67 & 4.84 \\
WK-F$^\dagger$ & 3.50 & 2.65 & 3.65 & 3.38 & 4.00 & 4.13 & 5.29 & 4.45 & 4.63 & 3.49 & 5.01 & 2.49 & 4.28 & 8.28 & 2.97 & 5.36 \\
ZOIBB-H & 2.86 & 2.14 & 2.75 & 2.61 & 3.36 & 3.50 & 5.30 & 4.24 & 4.13 & 3.09 & 4.19 & 2.54 & 3.23 & 8.25 & 2.33 & 5.34 \\
\midrule
\textbf{SSF (ours)} & \textbf{3.86} & \textbf{2.99} & \textbf{3.94} & \textbf{3.64} & \textbf{4.33} & \textbf{4.56} & \textbf{5.55} & \textbf{4.68} & \textbf{5.14} & \textbf{3.80} & \textbf{5.56} & \textbf{3.17} & \textbf{5.39} & \textbf{9.74} & \textbf{3.31} & \underline{5.52} \\
\bottomrule
\end{tabular}
\caption{SSF ranks first in 15 of 16 settings and second on code. Entries: sample-equivalent factor $F$ (higher is better; 4 samples per cell; $F = 4$: as accurate as 16 plain samples), geometric mean over the column's runs; bold: best, underlined: second. \textbf{GLMM-AR1 is given its best fit in every column} (the better of a warm- and a cold-start fit at each checkpoint). Main runs (\S\ref{sec:jitter-setup}): all 26, the 5k pool, cosine decay, and both (3 main, 6 new-seed runs). Other columns: fresh seeds (App.~\ref{app:seeds}); single-epoch runs on the main items and on 300 other items (OOD; App.~\ref{app:single}); LoRA and DPO start (App.~\ref{app:c3}); gradient clipping on/off and a short linear decay (App.~\ref{app:r4}); tracking from the base model (App.~\ref{app:robust}); RL from a DPO model and two other RL trajectories (App.~\ref{app:rl}); 3B (App.~\ref{app:3b}); code SFT (App.~\ref{app:code}). Columns share runs: 81 distinct training runs in 11 disjoint groups; per-run values in App.~\ref{app:perrun}. $^\ast$One of the two runs is a released 1B RL trajectory used in development; SSF is also best on the other run. $^\dagger$Noise chosen on the whole run (look-ahead). $^\ddagger$On a fully observed panel, the clipped observed rate. --: not run on every run of the column (KGPS-pub-g needs a training log; FAQ ran on one run per RL column).}
\label{tab:main}
\end{table*}

\subsection{Comparators}
\label{sec:comparators}

The 15 online baselines form four groups (Appendix Table~\ref{tab:main_full}).
\textbf{Per-checkpoint empirical Bayes} shrinks toward a prior fitted at each checkpoint: BB-V (the beta-binomial of \citealp{Kazdan:2025:passk}), ZOIBB and LinMix \citep{Verine:2026:passk}; VIP-post \citep{Nguyen:2026:vip} uses clipped $c/n$ here.
\textbf{Online trackers} carry each item's history forward across checkpoints: MoPPS (two decays; \citealp{Qu:2025:mopps}), KGPS (two process noises; \citealp{Zhu:2026:kgps}) and FAQ's factor model \citep{Wu:2026:faq}.
\textbf{Statistical models} refit a binomial mixed model (GLMM) to the whole history at every checkpoint with glmmTMB \citep{Brooks:2017:glmmtmb}: both have a fixed effect per checkpoint and a per-cell random intercept (constant jitter variance); GLMM-0 adds a constant item intercept, GLMM-AR1 a per-item AR(1) effect.
\textbf{Our baselines} are simpler trackers: a walk-only filter (WK-F), an online IRT model (LCB2F) and history-pooled beta-binomials (BBH-L, ZOIBB-H).
We run MoPPS, FAQ and glmmTMB from released code and reimplement the others (Appendix~\ref{app:comparators}); to favour baselines, WK-F and KGPS-pub-lr set noise on the whole run and GLMM-AR1 keeps fits with a non-positive-definite Hessian (Limitations).

\subsection{Accuracy}
\label{sec:accuracy}

\begin{figure}[t]
\centering
\includegraphics[width=\columnwidth]{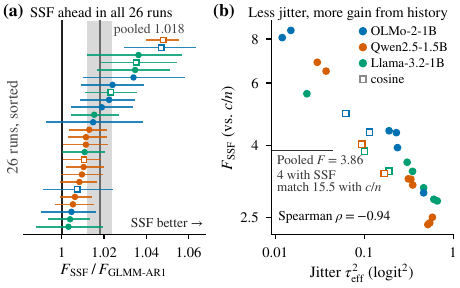}
\caption{SSF beats GLMM-AR1, the strongest baseline, in all 26 runs. $F$: plain $c/n$ needs $F$ times the samples for equal error. (a) $F_{\mathrm{SSF}}/F_{\mathrm{GLMM\text{-}AR1}}$ per run; 95\% item-bootstrap interval above 1 in 17; grey band: pooled 1.018 [1.012, 1.024]. (b) SSF's $F$ against the run's jitter $\tau^2_{\mathrm{eff}}$ (\S\ref{sec:jitter}); Spearman $\rho = -0.94$. Colours as in Figure~\ref{fig:jitter}; open squares: cosine. All methods: App.\ Figure~\ref{fig:results_full}.}
\label{fig:results}
\end{figure}

\paragraph{SSF beats all 15 online baselines in all 26 runs.}
SSF reaches $F = 3.863$ [3.746, 3.999] (App.\ Table~\ref{tab:main_full}, Figure~\ref{fig:results_full}): with 4 samples per cell it is as accurate as the plain estimate with 15.5.
On 4,277 sparse prompt revisits of a GRPO run, the setting MoPPS and KGPS were built for, their squared forecast error is 1.29--1.50 times SSF's (App.~\ref{app:rlreplay}).

\paragraph{SSF beats the strongest baseline, GLMM-AR1, in all 26 main runs.}
Like SSF, GLMM-AR1 pools each item's history; it is the best published method in every run.
SSF is about 2\% more sample-efficient: $F_{\mathrm{SSF}}/F_{\mathrm{GLMM\text{-}AR1}}$ is 1.018 [1.012, 1.024] pooled; the point ratio is above 1 in all 26 runs and the per-run interval in 17 (Figure~\ref{fig:results}a, App.~\ref{app:perrun}).
The edge holds under run-level random effects (1.017) and when the five shared data orders are resampled (App.~\ref{app:units}). The best of six GLMM-AR1 specifications screened on development runs also trails SSF in all 26 runs (App.~\ref{app:tuning}).

\paragraph{SSF ranks first in 15 of 16 settings.}
SSF has the highest $F$ in every setting of Table~\ref{tab:main} but code SFT, where only GLMM-AR1 is ahead. It is 1.60--2.06 times as sample-efficient as the best of the online trackers (MoPPS, KGPS, FAQ) in most settings (at least 1.17 in all).
Of the 81 distinct training runs in the table, SSF beats GLMM-AR1 in 75, including every fresh-seed and new-seed cosine run (App.~\ref{app:perrun}); in all twelve 7B runs it beats all 15 baselines (App.~\ref{app:7b}).
Its edge is larger where training changes fast: 1.045 over GLMM-AR1 from the base model with step 125 included (above 1 in all 25 runs) and 1.189 at step 125 alone (App.~\ref{app:complement}).

\paragraph{Jitter and tilt matter.}
\label{sec:edge}
Fixing $\tau_t$ at a floor (SSF-T0) divides $F$ by 1.044 [1.040, 1.047] (SSF better in 25 of 26 runs); removing the walk divides it by 1.060 (App.~\ref{app:ablations}).
A simplified SSF with one shared jitter and a normal item prior still beats GLMM-AR1 in all 26 runs; the tilt carries about half of the edge, letting $\tau_t$ vary helps most in the 5k-pool cosine runs, and the item prior's shape does not matter (App.~\ref{app:edge}).
As the model predicts, jitter does not carry over: SSF's one-step forecast, which treats the next checkpoint's jitter as new, has 4.8\% lower squared error than reusing SSF's estimate and 1.0\% lower than the best of four GLMM-AR1 forecasts (App.~\ref{app:forecast}).

\subsection{Beyond accuracy}
\label{sec:calibration}
\label{sec:cost}

SSF's 90\% predictive intervals are calibrated: they cover 0.896--0.904 of held-out counts in every run (mean over 4 subsample seeds; App.\ Figure~\ref{fig:calib}); on subsample seed 0 they are closer to 0.90 than GLMM-AR1's in 22 of 26 runs.
All 1976 main-run SSF fits succeeded; 1.9\% of GLMM-AR1's have a Hessian that is not positive definite (App.~\ref{app:comparators}).
SSF is faster: on 6 runs its 19 updates take 1.5--2.5 CPU-minutes, GLMM-AR1's 3.45 times as long on average, growing with the history (App.~\ref{app:cost}, Figure~\ref{fig:update_cost}); sampling takes 10--14 GPU-minutes.

\paragraph{SSF also measures jitter.}
\label{sec:instrument}
The variogram of \S\ref{sec:jitter} gives one value per run; SSF's $\tau_t$ tracks jitter per checkpoint from 4 samples per item (Fig.~\ref{fig:jitter}c). A per-checkpoint jitter variance in GLMM-AR1 (GLMM-AR1-TV) often falls to zero (App.~\ref{app:edge}).

\section{Consequences for Evaluation Practice}
\label{sec:practice}

\begin{figure*}[t]
\centering
\includegraphics[width=\textwidth]{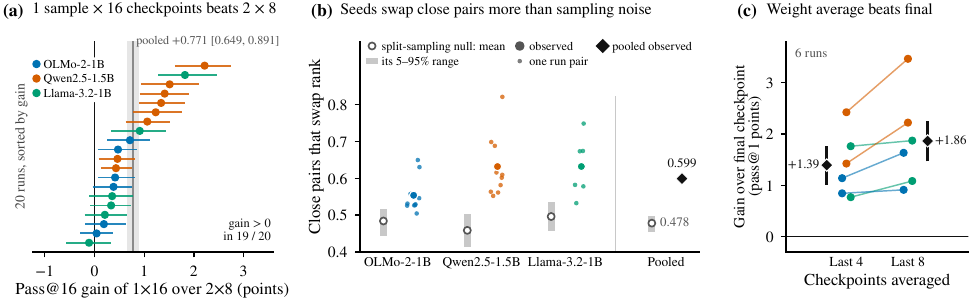}
\caption{At a constant learning rate, jitter changes how to sample, pick and average checkpoints (colours: model family; details: App.~\ref{app:practice}).
(a) One sample at each of the last 16 checkpoints beats two at each of the last 8 in 19 of 20 runs (bars: 95\% intervals; line and band: mean gain).
(b) At $\eta = 10^{-5}$, two seeds rank close checkpoints in opposite order more often than sampling noise explains (filled: observed; open: sampling noise alone; small dots: single run pairs).
(c) The weight average of the last 4 or 8 checkpoints beats the final checkpoint on average (lines: 6 runs; diamonds: means with 90\% intervals).}
\label{fig:practice}
\end{figure*}

\paragraph{Sample across the history, not only the end.}
Jitter is renewed at every checkpoint, so spreading samples pays: in 20 constant-LR runs, drawing one sample at each of the last 16 checkpoints beats two at each of the last 8 in 19 of 20 runs, by $+0.771$ $[0.649, 0.891]$ pass@16 points (chance of a success in 16 attempts) on average (95\% interval; Figure~\ref{fig:practice}a). Temporal Sampling \citep{Li:2025:temporal} gains the same way.

\paragraph{Picking from one evaluation is fragile at constant LR.}
At $\eta = 10^{-5}$, one seed's best step, used on another seed, loses 1.17 points to that seed's best (noise alone: 0.59; App.~\ref{app:practice}).
In the same runs, close checkpoints (mean gap at most 1 point) swap rank across seeds more often than sampling noise explains (0.599 against 0.478; Figure~\ref{fig:practice}b); simulated benchmark-level jitter reproduces 76--89\% of the excess (App.~\ref{app:globalitem}).
Cosine decay beats a constant rate in all 6 pairs, judged by the best or the final checkpoint.

\paragraph{Average the tail rather than pick from it.}
On six constant-LR runs, the weight average of the last 8 checkpoints beats the final checkpoint by $+1.86$ points with no development split (Figure~\ref{fig:practice}c; $+1.52$ to $+5.10$ on six OLMo-2-7B runs; App.~\ref{app:7b}), in line with merging \citep{Kaddour:2022:lawa,Hagele:2024:scaling,Tian:2025:wsm}.
On the same test items it also beats the best of the 8, picked on disjoint items, by $+1.06$ $[0.48, 1.64]$ points (90\% interval), and on three runs it matches a WSD cooldown (App.~\ref{app:practice}).

\paragraph{Let the posterior decide where to sample.}
An allocator takes one sample per item at each scored checkpoint and spends the rest where SSF's posterior variance would fall most. It matches uniform 4-sample SSF with 2.28 samples per item and scored checkpoint, a 1.76-fold saving [1.72, 1.79] (95\% interval), above 1 in all 26 runs; counting the 64 start samples, a run needs about 23\% fewer samples (App.~\ref{app:adaptive}).
With the estimator fixed (subsample seed 0), SSF's posterior saves more than the history-pooled rate or a history Beta posterior in all 26 runs.
In offline RL-style prompt filtering, all 8 answers are correct or all wrong (zero advantage) for 22.0\% of prompts kept by $c/n$, 10.8\% by SSF and 11.1\% by GLMM-AR1 (App.~\ref{app:downstream}).

\section{Conclusion}
\label{sec:conclusion}

At constant learning rates $\geq 10^{-5}$, about 85\% of the squared change in item pass rates over 125 steps does not persist: it is item-specific checkpoint jitter, 90\% of which decorrelates within about 55 steps at $10^{-5}$.
It is set mostly by data order, grows with $\eta$ (across batch sizes, close to $\eta/\sqrt{B}$) and nearly stops under decay.
SSF tracks pass rates through it online and ranks first in 15 of 16 settings.
In six constant-$\eta$ runs, weight-averaging the last 8 checkpoints beats the best of the 8, picked on disjoint items, by 1.06 pass@1 points.

\section*{Limitations}
\label{sec:limitations}

\paragraph{Scope.}
Our main runs use full supervised fine-tuning on MetaMathQA with three 1--1.5B base models. Our 3B and 7B experiments use a single batch size and cover at most three learning rates per model (Appendices~\ref{app:3b} and~\ref{app:7b}). In RL, the lower learning rates make it hard to isolate the effect of the training objective on jitter (Appendix~\ref{app:rl}). How jitter and SSF's sample efficiency vary in instruction following or dialogue remains open (Appendix~\ref{app:scopesum}).

\paragraph{Variation across runs.}
The 26 main runs share three base models and five data orders. This overlap limits how precisely we can predict the gap between SSF and GLMM-AR1 on a new run (Appendix~\ref{app:units}).

\paragraph{Code SFT.}
On code, GLMM-AR1 ranks first and SSF second ($F=5.59$ and $5.52$, respectively, in Table~\ref{tab:main}). The three runs use one seed per family and differ from the math runs in initialisation, training length, checkpoint spacing, benchmarks and grading. These differences make it hard to attribute the change in ranking to the domain alone (Appendix~\ref{app:code}).

\paragraph{Mechanism evidence.}
The main forks in Section~\ref{sec:jitter-mechanism} cover 125 steps, with one parent run per family, two branch points and two replicates per kind. At 7B we have one parent, one branch point and one pair per kind. The fp32 check uses OLMo-2 only. These comparisons leave open how much data order matters over longer horizons. What drives changes in jitter during constant-rate training also remains open (Appendix~\ref{app:mechanism}).

\paragraph{Checkpoint spacing.}
The jitter share depends on the interval between checkpoints, which is 125 steps in the main runs. SSF assumes independent jitter across evaluated checkpoints. At 1--1.5B we detect shared jitter at 10 steps but none at 100. Our estimate of the time scale comes from one run per family at a single learning rate. At 7B we have only a single dense window, so we cannot rule out shared jitter at 125 steps (Appendices~\ref{app:share}, \ref{app:dense} and~\ref{app:ident}).

\paragraph{Comparators.}
We reimplement most baselines. WK-F and KGPS-pub-lr tune their noise scales on the entire run, giving them access to future checkpoints. We accept GLMM-AR1 fits even when their Hessian is not positive definite. KGPS-pub-g approximates the norm of the parameter change when setting its noise scale (Appendix~\ref{app:comparators}).

\paragraph{Uncertainty and use.}
The main intervals resample items with runs and subsample draws held fixed (Appendix~\ref{app:boot}). The tests behind Section~\ref{sec:practice} have no adjustment for multiple comparisons (Appendix~\ref{app:practice}). We evaluate RL prompt filtering offline, leaving its effect on training untested. SSF refits the full history at each checkpoint, so its update time may grow over much longer histories (Appendix~\ref{app:cost}).

\section*{Ethics Statement}
\label{sec:ethics}

All models and data in this work are publicly available.
We fine-tune three public base models (OLMo-2-1B, Qwen2.5-1.5B, Llama-3.2-1B) on MetaMathQA and evaluate on public test items from MATH-500, GSM8K and Reasoning Gym.
No human subjects, annotators or personal data are involved.

Compute is modest.
All training and sampling ran on one RTX 4090 (48\,GB variant), except the 7B runs of Appendix~\ref{app:7b} and their branches and forks, which were trained and sampled on two A100 GPUs. Measured 1--1.5B SFT training jobs on the RTX 4090 took 0.5--2.4 GPU-hours each (the short ones are the 500-step WSD branches), and a sampling job about 2.5 minutes.

The work aims to reduce a risk in current practice: over-trusting a score measured on a single checkpoint.
We show that such scores carry short-lived checkpoint jitter.
We provide a filter that reports per-item pass rates with calibrated predictive uncertainty, so that conclusions about training rest on more than one noisy evaluation.

\bibliography{refs}

\appendix
\section*{Appendix Contents}
\label{app:contents}

\noindent\textbf{Where to look.} How the 85\% jitter share is obtained: App.~\ref{app:share}--\ref{app:ident} and~\ref{app:dense}.
What drives SSF's edge over GLMM-AR1, and whether tuning explains it: App.~\ref{app:edge} and \ref{app:units}--\ref{app:tuning}.
Code, 3B, 7B, single-epoch and new-task runs: App.~\ref{app:code}--\ref{app:single}.

\begingroup
\small
\makeatletter
\setlength{\parskip}{0pt}
\addvspace{0.5em}\@dottedtocline{1}{0em}{1.4em}{\hyperref[app:setup]{\textbf{\ref*{app:setup}}\hspace{0.7em}\textbf{Experimental Setup}}}{\pageref{app:setup}}
\@dottedtocline{2}{1.4em}{2.5em}{\hyperref[app:setup-runs]{\ref*{app:setup-runs}\hspace{0.7em}Runs}}{\pageref{app:setup-runs}}
\@dottedtocline{2}{1.4em}{2.5em}{\hyperref[app:setup-train]{\ref*{app:setup-train}\hspace{0.7em}Training}}{\pageref{app:setup-train}}
\@dottedtocline{2}{1.4em}{2.5em}{\hyperref[app:setup-data]{\ref*{app:setup-data}\hspace{0.7em}Training data}}{\pageref{app:setup-data}}
\@dottedtocline{2}{1.4em}{2.5em}{\hyperref[app:setup-prompt]{\ref*{app:setup-prompt}\hspace{0.7em}Prompt}}{\pageref{app:setup-prompt}}
\@dottedtocline{2}{1.4em}{2.5em}{\hyperref[app:setup-ckpt]{\ref*{app:setup-ckpt}\hspace{0.7em}Checkpoints and scored columns}}{\pageref{app:setup-ckpt}}
\@dottedtocline{2}{1.4em}{2.5em}{\hyperref[app:setup-eval]{\ref*{app:setup-eval}\hspace{0.7em}Evaluation set, sampling and grading}}{\pageref{app:setup-eval}}
\@dottedtocline{2}{1.4em}{2.5em}{\hyperref[app:setup-protocol]{\ref*{app:setup-protocol}\hspace{0.7em}Estimation protocol}}{\pageref{app:setup-protocol}}
\addvspace{0.5em}\@dottedtocline{1}{0em}{1.4em}{\hyperref[app:ssf]{\textbf{\ref*{app:ssf}}\hspace{0.7em}\textbf{SSF Fitting Details}}}{\pageref{app:ssf}}
\addvspace{0.5em}\@dottedtocline{1}{0em}{1.4em}{\hyperref[app:comparators]{\textbf{\ref*{app:comparators}}\hspace{0.7em}\textbf{Comparator Details}}}{\pageref{app:comparators}}
\@dottedtocline{2}{1.4em}{2.5em}{\hyperref[app:cost]{\ref*{app:cost}\hspace{0.7em}Update cost}}{\pageref{app:cost}}
\addvspace{0.5em}\@dottedtocline{1}{0em}{1.4em}{\hyperref[app:perrun]{\textbf{\ref*{app:perrun}}\hspace{0.7em}\textbf{Per-Run Results}}}{\pageref{app:perrun}}
\@dottedtocline{2}{1.4em}{2.5em}{\hyperref[app:lrext]{\ref*{app:lrext}\hspace{0.7em}Learning-rate extension}}{\pageref{app:lrext}}
\addvspace{0.5em}\@dottedtocline{1}{0em}{1.4em}{\hyperref[app:robust]{\textbf{\ref*{app:robust}}\hspace{0.7em}\textbf{Robustness and Attribution of SSF's Edge}}}{\pageref{app:robust}}
\@dottedtocline{2}{1.4em}{2.5em}{\hyperref[app:edge]{\ref*{app:edge}\hspace{0.7em}What drives the edge}}{\pageref{app:edge}}
\@dottedtocline{2}{1.4em}{2.5em}{\hyperref[app:complement]{\ref*{app:complement}\hspace{0.7em}Where SSF and GLMM-AR1 differ}}{\pageref{app:complement}}
\@dottedtocline{2}{1.4em}{2.5em}{\hyperref[app:startbudget]{\ref*{app:startbudget}\hspace{0.7em}Start-checkpoint budget}}{\pageref{app:startbudget}}
\@dottedtocline{2}{1.4em}{2.5em}{\hyperref[app:boot]{\ref*{app:boot}\hspace{0.7em}Joint bootstrap}}{\pageref{app:boot}}
\@dottedtocline{2}{1.4em}{2.5em}{\hyperref[app:seeds]{\ref*{app:seeds}\hspace{0.7em}Runs with fresh seeds}}{\pageref{app:seeds}}
\addvspace{0.5em}\@dottedtocline{1}{0em}{1.4em}{\hyperref[app:analyses]{\textbf{\ref*{app:analyses}}\hspace{0.7em}\textbf{Additional Analyses}}}{\pageref{app:analyses}}
\@dottedtocline{2}{1.4em}{2.5em}{\hyperref[app:ablations]{\ref*{app:ablations}\hspace{0.7em}Ablations of SSF}}{\pageref{app:ablations}}
\@dottedtocline{2}{1.4em}{2.5em}{\hyperref[app:largek]{\ref*{app:largek}\hspace{0.7em}Large $k$}}{\pageref{app:largek}}
\@dottedtocline{2}{1.4em}{2.5em}{\hyperref[app:practice]{\ref*{app:practice}\hspace{0.7em}Details of the practice analyses}}{\pageref{app:practice}}
\@dottedtocline{2}{1.4em}{2.5em}{\hyperref[app:mechanism]{\ref*{app:mechanism}\hspace{0.7em}Mechanism details}}{\pageref{app:mechanism}}
\@dottedtocline{2}{1.4em}{2.5em}{\hyperref[app:dense]{\ref*{app:dense}\hspace{0.7em}Persistence within the evaluation spacing}}{\pageref{app:dense}}
\@dottedtocline{2}{1.4em}{2.5em}{\hyperref[app:grading]{\ref*{app:grading}\hspace{0.7em}Grading and truncation}}{\pageref{app:grading}}
\addvspace{0.5em}\@dottedtocline{1}{0em}{1.4em}{\hyperref[app:scope]{\textbf{\ref*{app:scope}}\hspace{0.7em}\textbf{Downstream Decisions, Code and RL}}}{\pageref{app:scope}}
\@dottedtocline{2}{1.4em}{2.5em}{\hyperref[app:scopesum]{\ref*{app:scopesum}\hspace{0.7em}Scope and limitations in detail}}{\pageref{app:scopesum}}
\@dottedtocline{2}{1.4em}{2.5em}{\hyperref[app:downstream]{\ref*{app:downstream}\hspace{0.7em}Downstream decisions}}{\pageref{app:downstream}}
\@dottedtocline{2}{1.4em}{2.5em}{\hyperref[app:code]{\ref*{app:code}\hspace{0.7em}Code SFT}}{\pageref{app:code}}
\@dottedtocline{2}{1.4em}{2.5em}{\hyperref[app:3b]{\ref*{app:3b}\hspace{0.7em}Replication at 3B}}{\pageref{app:3b}}
\@dottedtocline{2}{1.4em}{2.5em}{\hyperref[app:7b]{\ref*{app:7b}\hspace{0.7em}Replication at 7B}}{\pageref{app:7b}}
\@dottedtocline{2}{1.4em}{2.5em}{\hyperref[app:single]{\ref*{app:single}\hspace{0.7em}Single-epoch training and new tasks}}{\pageref{app:single}}
\@dottedtocline{2}{1.4em}{2.5em}{\hyperref[app:c3]{\ref*{app:c3}\hspace{0.7em}LoRA, a DPO start and EMA weights}}{\pageref{app:c3}}
\@dottedtocline{2}{1.4em}{2.5em}{\hyperref[app:r4]{\ref*{app:r4}\hspace{0.7em}Gradient clipping and a short linear decay}}{\pageref{app:r4}}
\@dottedtocline{2}{1.4em}{2.5em}{\hyperref[app:rl]{\ref*{app:rl}\hspace{0.7em}RL trajectories}}{\pageref{app:rl}}
\addvspace{0.5em}\@dottedtocline{1}{0em}{1.4em}{\hyperref[app:extra]{\textbf{\ref*{app:extra}}\hspace{0.7em}\textbf{Size, Structure and Tracking of Jitter: Further Analyses}}}{\pageref{app:extra}}
\@dottedtocline{2}{1.4em}{2.5em}{\hyperref[app:share]{\ref*{app:share}\hspace{0.7em}How large is the jitter share?}}{\pageref{app:share}}
\@dottedtocline{2}{1.4em}{2.5em}{\hyperref[app:ident]{\ref*{app:ident}\hspace{0.7em}What the two-lag share identifies}}{\pageref{app:ident}}
\@dottedtocline{2}{1.4em}{2.5em}{\hyperref[app:globalitem]{\ref*{app:globalitem}\hspace{0.7em}Common and item-specific jitter}}{\pageref{app:globalitem}}
\@dottedtocline{2}{1.4em}{2.5em}{\hyperref[app:greedy]{\ref*{app:greedy}\hspace{0.7em}Greedy answers and out-of-source items}}{\pageref{app:greedy}}
\@dottedtocline{2}{1.4em}{2.5em}{\hyperref[app:units]{\ref*{app:units}\hspace{0.7em}Run-level inference for SSF versus GLMM-AR1}}{\pageref{app:units}}
\@dottedtocline{2}{1.4em}{2.5em}{\hyperref[app:tuning]{\ref*{app:tuning}\hspace{0.7em}Is the edge a tuning dividend?}}{\pageref{app:tuning}}
\@dottedtocline{2}{1.4em}{2.5em}{\hyperref[app:rlreplay]{\ref*{app:rlreplay}\hspace{0.7em}Tracking real RL rollouts}}{\pageref{app:rlreplay}}
\@dottedtocline{2}{1.4em}{2.5em}{\hyperref[app:forecast]{\ref*{app:forecast}\hspace{0.7em}Forecasting the next checkpoint}}{\pageref{app:forecast}}
\@dottedtocline{2}{1.4em}{2.5em}{\hyperref[app:ssf2]{\ref*{app:ssf2}\hspace{0.7em}SSF2: correlated jitter for dense checkpoints}}{\pageref{app:ssf2}}
\addvspace{0.5em}\@dottedtocline{1}{0em}{1.4em}{\hyperref[app:rev3]{\textbf{\ref*{app:rev3}}\hspace{0.7em}\textbf{Batch Size, Cooldown Forks and Adaptive Evaluation}}}{\pageref{app:rev3}}
\@dottedtocline{2}{1.4em}{2.5em}{\hyperref[app:batch]{\ref*{app:batch}\hspace{0.7em}Batch-size scaling of jitter}}{\pageref{app:batch}}
\@dottedtocline{2}{1.4em}{2.5em}{\hyperref[app:cooldown]{\ref*{app:cooldown}\hspace{0.7em}Cooldown forks}}{\pageref{app:cooldown}}
\@dottedtocline{2}{1.4em}{2.5em}{\hyperref[app:adaptive]{\ref*{app:adaptive}\hspace{0.7em}Adaptive evaluation budget}}{\pageref{app:adaptive}}
\makeatother
\endgroup

\section{Experimental Setup}
\label{app:setup}

\subsection{Runs}
\label{app:setup-runs}

We fine-tune three base (not instruction-tuned) models: OLMo-2-1B (\texttt{allenai/OLMo-2-0425-1B}; \citealp{OLMo:2025:olmo2}), Qwen2.5-1.5B (\texttt{Qwen/Qwen2.5-1.5B}; \citealp{Yang:2024:qwen25}) and Llama-3.2-1B (\texttt{meta-llama/Llama-3.2-1B}; \citealp{Meta:2024:llama32}).
Every run is full-parameter supervised fine-tuning on mathematics.
Table~\ref{tab:runs} lists the 26 runs: 8 OLMo, 10 Qwen and 8 Llama.

The runs form two groups.
The learning-rate group (runs 1--14, seeds 1 and 2) varies the peak learning rate $\eta$ at a constant schedule: $\eta = 2\times10^{-6}$ (5 runs), $10^{-5}$ (7 runs, two of them on the small pool) and $3\times10^{-5}$ (2 runs).
The schedule group (runs 15--26, seed 3) crosses family, pool size and schedule (constant or cosine) at $\eta = 10^{-5}$.
In total, 20 runs use a constant schedule and 6 use cosine decay; 19 runs use $\eta = 10^{-5}$; 8 runs use the small pool.

Three further WSD branches (one per family) restart from the constant main-pool seed-3 runs.
They are used for the decay-window statistics of Section~\ref{sec:jitter} and the cooldown comparison of Appendix~\ref{app:practice}, and are not among the 26 tracked runs.
The cooldown forks of Appendix~\ref{app:cooldown} rerun these three parents and branch seven further 500-step runs from each at step 2000, plus a second rerun with four same-order replay branches; they are not among the 26 runs either.
Six further constant-LR runs on the 20k pool (seed 3), at $\eta = 5\times10^{-6}$, $3\times10^{-5}$ and $6\times10^{-5}$, are used only for the learning-rate analysis and are not among the 26 runs either (Appendix~\ref{app:lrext}).
All method constants were fixed on separate development runs, disjoint from the 26 and from every other run of Table~\ref{tab:main} except the two released OLMo-2-1B RL trajectories (Appendix~\ref{app:rl}).

\begin{table}[t]
\centering
\footnotesize
\begin{tabular}{rllllc}
\toprule
\# & Family & Pool & $\eta$ & Schedule & Seed \\
\midrule
1 & OLMo & 20k & $10^{-5}$ & constant & 1 \\
2 & OLMo & 20k & $10^{-5}$ & constant & 2 \\
3 & OLMo & 20k & $2\times10^{-6}$ & constant & 1 \\
4 & OLMo & 20k & $2\times10^{-6}$ & constant & 2 \\
5 & Qwen & 20k & $10^{-5}$ & constant & 1 \\
6 & Qwen & 20k & $10^{-5}$ & constant & 2 \\
7 & Qwen & 5k & $10^{-5}$ & constant & 1 \\
8 & Qwen & 20k & $3\times10^{-5}$ & constant & 1 \\
9 & Qwen & 20k & $2\times10^{-6}$ & constant & 1 \\
10 & Qwen & 20k & $2\times10^{-6}$ & constant & 2 \\
11 & Llama & 20k & $10^{-5}$ & constant & 1 \\
12 & Llama & 5k & $10^{-5}$ & constant & 1 \\
13 & Llama & 20k & $3\times10^{-5}$ & constant & 1 \\
14 & Llama & 20k & $2\times10^{-6}$ & constant & 1 \\
\midrule
15 & OLMo & 20k & $10^{-5}$ & constant & 3 \\
16 & OLMo & 20k & $10^{-5}$ & cosine & 3 \\
17 & OLMo & 5k & $10^{-5}$ & constant & 3 \\
18 & OLMo & 5k & $10^{-5}$ & cosine & 3 \\
19 & Qwen & 20k & $10^{-5}$ & constant & 3 \\
20 & Qwen & 20k & $10^{-5}$ & cosine & 3 \\
21 & Qwen & 5k & $10^{-5}$ & constant & 3 \\
22 & Qwen & 5k & $10^{-5}$ & cosine & 3 \\
23 & Llama & 20k & $10^{-5}$ & constant & 3 \\
24 & Llama & 20k & $10^{-5}$ & cosine & 3 \\
25 & Llama & 5k & $10^{-5}$ & constant & 3 \\
26 & Llama & 5k & $10^{-5}$ & cosine & 3 \\
\bottomrule
\end{tabular}
\caption{The 26 fine-tuning runs. Pool: number of MetaMathQA training examples. $\eta$: peak learning rate. Every schedule has a 75-step linear warm-up. Runs 1--14 form the learning-rate group, runs 15--26 the schedule group; runs with the same family, pool and seed 3 see identical batches.}
\label{tab:runs}
\end{table}

\subsection{Training}
\label{app:setup-train}

Every run takes 2500 optimiser steps with 64 examples per step (micro-batch 8, 8 accumulation steps) and a maximum sequence length of 1024 tokens.
This is 8 epochs of the 20k pool and 32 epochs of the 5k pool.
We use AdamW \citep{Loshchilov:2019:adamw} with $\beta = (0.9, 0.999)$, $\epsilon = 10^{-8}$, weight decay 0 and gradient clipping at norm 1.0.
Master weights are fp32 with bf16 autocast, and gradient checkpointing is on.
The loss is the token mean over all completion tokens of the optimiser batch.

Every schedule starts with a linear warm-up over 3\% of training (75 steps).
The constant schedule then holds $\eta$ to step 2500.
The cosine schedule sets $\eta_s = \eta\,\bigl(1 + \cos(\pi (s - 75)/2425)\bigr)/2$, which reaches 0 at step 2500.
A WSD branch restarts from the full state (including optimiser moments) of its constant parent at step 2000, keeps the data order, and decays linearly, $\eta_s = 10^{-5}(2500 - s)/500$ for $s \in (2000, 2500]$.

The data order is a deterministic per-epoch permutation keyed by the run seed.
Each run trains on one NVIDIA RTX 4090 GPU (a 48\,GB variant); measured 1--1.5B SFT training jobs took 0.5--2.4 GPU-hours (the short ones are the 500-step WSD branches). The 7B runs of Appendix~\ref{app:7b} are the exception: they were trained on two A100 GPUs.
Software: vLLM 0.32.0 \citep{Kwon:2023:vllm}, PyTorch 2.13.0 and Transformers 5.19.0.

\subsection{Training data}
\label{app:setup-data}

The training pools come from MetaMathQA \citep{Yu:2024:metamath}, balanced 50\% GSM-type and 50\% MATH-type by the \texttt{type} field.
The main pool has 20,000 examples; the small pool is a nested subset of 5,000.
We drop examples whose question plus response exceed 3000 characters.
We decontaminate against every evaluation set by 13-gram overlap, applied to both the question and MetaMathQA's \texttt{original\_question} field.

\subsection{Prompt}
\label{app:setup-prompt}

Training and evaluation use the same prompt:
\begin{quote}\small
\texttt{Below is an instruction that describes a task. Write a response that appropriately completes the request.}\\[2pt]
\texttt{\#\#\# Instruction:}\\
\texttt{\{question\}}\\[2pt]
\texttt{\#\#\# Response: Let's think step by step.}
\end{quote}

\subsection{Checkpoints and scored columns}
\label{app:setup-ckpt}

Each run saves a checkpoint every 125 steps (5\% of training), 20 checkpoints in all.
The first, at step 125, is the dense start checkpoint $t = 0$.
It gets 64 samples per item and is never scored.
The scored checkpoints are $t = 1, \dots, 19$ (steps 250 to 2500).
The main protocol does not use the base model (step 0).
The constant main-pool seed-3 runs also save four extra checkpoints in the last 500 steps for the WSD window; these are excluded from tracking, so all 26 runs have the same 125-step grid.

\subsection{Evaluation set, sampling and grading}
\label{app:setup-eval}

The evaluation set has $I = 900$ items: all 500 items of MATH-500 \citep{Hendrycks:2021:math,Lightman:2023:arxiv}, 200 GSM8K test items \citep{Cobbe:2021:gsm8k} and 200 Reasoning Gym items \citep{Stojanovski:2025:rg}.
The Reasoning Gym items are 25 each from 8 generators: basic arithmetic, simple equations, polynomial equations, fraction simplification, gcd, lcm, prime factorization and number sequences.
No item is dropped in any run.

We sample with vLLM in bf16 at temperature 1.0, top-$p$ 1.0 and at most 1024 new tokens.
At $t = 0$ every item gets 64 samples.
At later checkpoints an item gets 16 samples, or 32 if it is a boundary item, i.e.\ its start success rate lies in $(0, 0.15]$.
The boundary list is fixed per run from the start checkpoint; in one example run (Qwen, 20k, constant, seed 3) it holds 259 of the 900 items.

The grader extracts the last ``The answer is: $X$'' (strict).
The lenient grader falls back, in order, to the last \texttt{\textbackslash boxed\{$X$\}}, ``answer is $X$'', ``Answer: $X$'', ``\#\#\#\#'' and the last number.
Answers are compared with math-verify 0.9.0.
A sample that reaches 1024 tokens counts as a failure.
All accuracy results use lenient grading; strict grading serves as a control for the jitter estimates.

Some analyses in the schedule group use extra samples: 32 fresh samples per item at steps 1250, 1875 and 2500 (a same-checkpoint control), and 256 samples on a fixed 300-item subset at the same checkpoints (large-$k$ analysis).
The control compares semivariances from which each cell's unbiased binomial variance is subtracted.
Without the subtraction, the same-checkpoint/adjacent ratio over the 12 runs is 0.483 [0.460, 0.506] at the evaluated sample counts (16 or 32 per scored cell, 32 per second read) and 0.843 [0.828, 0.860] with 4 samples per cell (hypergeometric 4-of-$n$ draws, 4 seeds), against 0.018 [$-0.005$, 0.042] and 0.015 [$-0.063$, 0.089] with it: so at these budgets sampling noise makes up about half (16--32 samples) or 0.84 (4 samples) of the raw change between adjacent checkpoints, and the correction removes it.

\subsection{Estimation protocol}
\label{app:setup-protocol}

\paragraph{Subsampling.}
For each of 4 subsample seeds, every scored cell ($n_{it} = 16$ or 32) is split by a hypergeometric draw into $m = 4$ estimation samples and a held-out rest of 12 or 28 samples.
Each method sees only the estimation samples of scored cells plus the whole start column.
The estimate at $t$ uses columns $0, \dots, t$ only.
The one exception favours the baselines: three comparators (Appendix~\ref{app:comparators}) choose a single noise hyperparameter by marginal likelihood over all columns of the run; their state estimates are still online.

\paragraph{Error.}
Let $U_k$ be the unbiased pass@$k$ estimator \citep{Chen:2021:codex}; at $k = 1$, $U_1 = c/n$.
For method $M$ with estimate $e_{it}$, the per-item error is
\[
d_i^M = \overline{(e_{it} - U_k^{\mathrm{ho}})^2 - \widehat{\mathrm{Var}}[U_k^{\mathrm{ho}}]},
\]
averaged over seeds and scored columns.
Here $U_k^{\mathrm{ho}}$ is computed on the held-out samples, and its exact unbiased variance is subtracted to remove the noise of the held-out truth.
The plain reference $u_i$ is the mean of $\widehat{\mathrm{Var}}[U_k]$ for the 4-sample estimate.
Both variances are the exact variance of the U-statistic $U_k$ at the given number of samples, a linear combination of $(1-p)^{j}$, $k \le j \le 2k$, with each power estimated without bias from all $n_{it} \ge 2k$ samples of the cell.
The factor is $F_M = \sum_i u_i / \sum_i d_i^M$.
At $k = 1$ the plain error falls as $1/n$, so method $M$ is as accurate as a plain estimate from $4F_M$ samples; for $k \ge 2$ it falls faster than $1/n$ at these sample sizes, and $F_M$ is a ratio of mean squared errors, not a multiple of samples.
A ratio of two methods is $F_A/F_B$.

\paragraph{Calibration.}
We compute a randomised probability integral transform (PIT) of every held-out count under the method's posterior predictive distribution, jitter included.
Coverage is the share of PIT values in $(0.05, 0.95)$; the nominal value is 0.90.

\paragraph{Intervals.}
Per-run intervals use 300 item-bootstrap replicates and 95\% percentile intervals.
One resampled item vector per replicate is shared by all checkpoints, seeds and methods, and by all runs, since every run has the same 900 items.
In the main results, subsample seeds are averaged, not resampled, so intervals reflect item sampling only, conditional on the runs and the subsample draws.
Appendix~\ref{app:boot} repeats the main comparisons with a joint bootstrap.
Pooled results weight runs equally and take the geometric mean over runs of each replicate.
When a comparison uses the best comparator in a run, that comparator is chosen by point $F$ and held fixed across replicates.

\paragraph{Random effects.}
As a check on between-run heterogeneity, we also fit a random-effects model to the per-run log ratios.
The within-run variance is the bootstrap variance of the log ratio.
We use the DerSimonian--Laird estimate of the between-run variance, the Hartung--Knapp--Sidik--Jonkman variance (with its scaling factor truncated below at 1), and a Student $t_{R-1}$ 95\% interval over the $R = 26$ runs.
For SSF against GLMM-AR1 this gives 1.0171 [1.0116, 1.0226], close to the pooled percentile interval 1.0180 [1.0117, 1.0236].

\section{SSF Fitting Details}
\label{app:ssf}

This appendix gives the fitting procedure of SSF (Section~\ref{sec:ssf}) and sketches the equivalent-sample-size law.
All constants below were fixed on separate development runs; of the runs we evaluate, only the two released OLMo-2-1B RL trajectories were among them (one in each RL column of Table~\ref{tab:main}; Appendices~\ref{app:perrun} and~\ref{app:rl}).

\paragraph{Grid.}
The item state $x_{it}$ is discretised on a 121-point grid from $-12$ to $12$ in steps of $0.2$ (logit scale).
The prior $\pi$ of $x_{i0}$ is a nonparametric maximum-likelihood estimate on this grid, smoothed by an EMS (expectation--maximisation--smoothing) step with a Gaussian kernel of standard deviation $0.3$.

\paragraph{Jitter quadrature.}
The jitter $\tau_t \varepsilon_{it}$ is integrated out with 21 Gauss--Hermite nodes.
Each cell likelihood is therefore a weighted average of 21 binomial terms per grid point.

\paragraph{EM.}
The E-step is a forward-backward pass over the checkpoints on the grid.
The M-step has three parts.
It updates $\pi$ by the smoothed EMS step.
It updates $(a_t, b_t, \log \tau_t)$ column by column with a safeguarded Newton step that never lowers the objective; at column $0$ only $\tau_0$ is free, and every $\tau_t$ is kept in $[0.01, 4]$.
It updates $q$ from the expected transitions, combined with a profile of the marginal likelihood; values of $q$ below $2 \times 10^{-4}$ are set to $0$.

\paragraph{Penalties.}
First-difference penalties of weight 20 act on $b_t$ and on $\log \tau_t$.
They keep the tilt and the jitter path smooth over checkpoints.
The lift $a_t$ is not penalised.

\paragraph{Starts.}
Each fit from scratch uses four starts $(q, \tau_t) = (0.02, 0.5)$, $(0.005, 0.25)$, $(0.08, 1.0)$ and $(0.03, 0.02)$.
The last start lets the fit reach solutions with very small jitter.
We keep the converged start with the highest log-likelihood.

\paragraph{Convergence and score identity.}
A run of EM stops when the log-likelihood changes by less than $0.01$ on three consecutive iterations and the score identity holds at every scored column.
The score identity states that the fitted mean pass@1 equals the observed mean, $\sum_i n_{it}\, \mathrm{E}[p_{it} \mid \text{data}] = \sum_i c_{it}$.
With equal $n_{it}$, as in the main protocol, this is the item mean; under adaptive allocation (Appendix~\ref{app:adaptive}) it is the sample-weighted mean, and the item mean of SSF's estimates need not equal that of $c/n$.
It holds exactly at a stationary point in the free lift $a_t$.
We require it within $0.02$ percentage points.
EM runs for at most 300 iterations; a start that has not met both conditions by then counts as not converged.
By the identity, SSF keeps full-set pass@1 at the plain mean (within this tolerance), so benchmark-level scores are preserved, not re-estimated; SSF's gains are in per-item quantities and in pass@$k$ for $k \ge 2$.

\paragraph{Warm starts and fresh refits.}
Online, the first scored column is fitted from the four starts.
At each later column $t$, SSF warm-starts EM on columns $0, \dots, t$ from the fit at $t-1$.
At columns $2, 3, 4, 6, 8, 11, 15$ (and at $20, 27, 36, 48$ in longer runs) it also runs a fresh fit from the first start $(0.02, 0.5)$.
Of the converged candidates, the one with the higher log-likelihood is kept and continues the chain.
The fresh refits matter because jitter and walk are not separately identified after one scored checkpoint.
Without them, a warm-started chain can stay at a near-zero $\tau_t$ that the smoothing penalty then holds in place.

\paragraph{Early $\tau_t$.}
The online jitter path of Figure~\ref{fig:jitter}c carries the first-difference penalty on $\log \tau_t$ above.
At the first few checkpoints, jitter and walk are not yet separable, so the online $\tau_t$ can sit near zero there.

\paragraph{Details of Figure~\ref{fig:overview}.}
The figure shows the online fit of the constant-LR Qwen2.5-1.5B run of Figure~\ref{fig:teaser}a ($\eta = 10^{-5}$, subsample seed 0) at column $t = 15$ (step 2000), on columns $0, \dots, 15$.
Rows are the 20 items at evenly spaced ranks of the posterior mean of $p_{it}$ among the 455 items for which it lies in $[0.1, 0.9]$, sorted by it (lowest at the top); panels (a)--(c) share rows and order.
In (b), the lines are $a_s$ and $b_s$ for $s = 0, \dots, t$ (vertical ranges $-0.40$ to 0.62 and 0.80 to 1.40; dashed: the fixed values $a_0 = 0$ and $b_0 = 1$ of the start checkpoint), and the maps are the posterior means of $x_{is}$ (colour range $-3$ to 3) and of $\tau_s \varepsilon_{is}$ (colour range $-1$ to 1).
In (c), the interval is the 5\%--95\% posterior interval of $p_{it}$, the blue tick is the posterior mean of the persistent part $\sigma(a_t + b_t x_{it})$, and the thick bar joins it to the posterior mean of $p_{it}$: the estimated jitter of the cell on the probability scale.
With 4 samples per cell the posterior mean of a cell's jitter is shrunk towards zero, so the jitter map and the bars show less spread than the jitter itself has.
The small plot shows the online jitter $\tau_s$ of each checkpoint $s = 1, \dots, t$, estimated from columns $0, \dots, s$ only (one subsample seed; Figure~\ref{fig:jitter}c averages four).
Its first point is open: one scored checkpoint cannot separate jitter from walk.
Row 11 is annotated; the bottom line restates \S\ref{sec:ssf}.

\paragraph{Rescue.}
If no candidate converges at an online column, SSF runs the full multi-start fit on columns $0, \dots, t$.
If that also fails, the fit is reported as failed.
In the 26 evaluated runs SSF had no failed fit and needed no rescue; tracked from the base model, one fit needed more than 300 iterations (Appendix~\ref{app:complement}).

\paragraph{Equivalent-sample-size law: sketch.}
Fix an item and a checkpoint with $m$ samples, and approximate the posterior of $z_{it}$ locally by a Gaussian.
The other checkpoints give a prior for the item state $x_{it}$ with variance $P_x$.
On the logit scale this prior is worth a variance $\tau_t^2 + b_t^2 P_x$ about $z_{it}$, because the jitter at $t$ is independent of the other evaluated checkpoints.
The cell's own $m$ samples carry information $m\, p(1-p)$, and the prior carries $1 / (\tau_t^2 + b_t^2 P_x)$.
Dividing the prior information by the information of one sample, $p(1-p)$, gives its worth in samples,
\[
n_0 = \frac{1}{p(1-p)\,\bigl(\tau_t^2 + b_t^2 P_x\bigr)}, \qquad m_{\mathrm{eq}} = m + n_0 .
\]
For a local-level walk the steady-state prediction variance is $P_- = \bigl(q + \sqrt{q^2 + 4qR}\bigr)/2$ with $R = \bigl(\tau_t^2 + 1/(m\,p(1-p))\bigr)/b_t^2$.
The filter uses $P_x = P_-$; the offline smoother SS uses $P_x \approx P_-/2$ for an interior checkpoint.
On finite runs we compute $P_x$ exactly by forward and backward Kalman variances over the run's actual columns, with the same fitted parameters.
As $q \to 0$, $P_x \to 0$ and $n_0 \le 1/\bigl(p(1-p)\,\tau_t^2\bigr)$: the jitter caps what borrowing can be worth.
With $v = p(1-p)$, the predicted efficiency of a run is $m_{\mathrm{eq}}/m = \bar{v} \big/ \bigl(m\, \overline{v/(m + n_0)}\bigr)$, where bars average over items and scored columns.
For SS, this prediction lies within 30\% of the observed efficiency in all 26 runs (predicted/observed 0.844--1.181).
Because the parameters are fitted on the scored data, this checks the calibration of the posterior variance rather than an out-of-sample prediction.

\section{Comparator Details}
\label{app:comparators}

All methods receive the same data: for each run and subsample seed, the $m=4$ estimation samples of every scored cell
$(i,t)$ and the whole start column $t=0$. Unless noted, every method is online: its estimate of $p_{it}$ uses columns
$0,\dots,t$ only. Each method returns a per-item pass@1 estimate, which we score with the factor $F$
(Section~\ref{sec:experiments}). Below, $c$ and $n$ denote the correct count and the sample count of one cell.
Where authors released code, we ran it unchanged; Table~\ref{tab:comp-code} lists the versions.

\begin{table*}[t]
\centering
\footnotesize
\begin{tabular}{lll}
\hline
Method & Source & Version \\
\hline
MoPPS & \texttt{thu-rllab/MoPPS} & commit \texttt{4110c5ab} \\
FAQ-pred & \texttt{skbwu/efficiently-evaluating-llms} & commit \texttt{7debecf3} \\
GLMM-0, GLMM-AR1 & R package glmmTMB & 1.1.14 \\
\hline
\end{tabular}
\caption{Released code used for the comparators. The MoPPS sampler file is used byte-identical; the FAQ core lines
are copied verbatim (Apache-2.0) into a thin wrapper.}
\label{tab:comp-code}
\end{table*}

\paragraph{Plain (U).}
The unbiased per-cell estimator of \citet{Chen:2021:codex}; at $k=1$ it is $c/n$.

\paragraph{Per-checkpoint empirical Bayes (BB-V, ZOIBB, LinMix).}
These follow \citet{Verine:2026:passk}, treating one checkpoint as one ``model'' of that paper. BB-V fits a
dataset-level $\mathrm{Beta}(a,b)$ prior over items at each checkpoint by marginal maximum likelihood and returns the
posterior mean $(a+c)/(a+b+n)$; it is the beta-binomial form of \citet{Kazdan:2025:passk}. ZOIBB adds point masses at 0
and 1, $p \sim \pi_0\delta_0 + \pi_1\delta_1 + (1-\pi_0-\pi_1)\,\mathrm{Beta}(a,b)$, with $(a,b,\pi_0,\pi_1)$ fitted per
checkpoint by evidence maximisation. The paper names no optimiser, so we use a deterministic multistart (EM, Nelder--Mead
from several starts, a start grid, a final polish) and keep the largest evidence. LinMix mixes the two,
$w(m)\,\mathrm{ZOIBB} + (1-w(m))\,\mathrm{BB}$ with $w(m)=\mathrm{clip}((m-5)/(100-5),0,1)$. The paper does not state the
two thresholds; we read them from its tables. At $m=4$, LinMix equals BB-V exactly. Adaptation: we report the per-item
posterior mean instead of the dataset average.

\paragraph{MoPPS.}
We run the released sampler of \citet{Qu:2025:mopps} column by column: a discounted Beta--Bernoulli posterior with prior
$\mathrm{Beta}(1,1)$; the estimate is the posterior mean. We use two decay ratios: 1.0 (the paper's MATH
setting) and 0.5. Adaptation: the per-item prior, which the code initialises lazily, is set once for
every item before the first update.

\paragraph{KGPS.}
No code is released, so we reimplement Eqs.~3--9 of \citet{Zhu:2026:kgps}: a Kalman filter on a logit random walk with
initial variance $P_0=1.0$ and the delta-method observation $y=\mathrm{logit}(\mathrm{clip}(c/n,d,1-d))$, $R=1/(np(1-p))$,
$d=1/(2n)$, with $p$ the inverse logit of the filter's previous state mean, clipped to $[d,1-d]$. The two variants differ in the process noise $Q_t$. KGPS-pub-lr sets $Q_t$ proportional to the learning-rate
mass between checkpoints, read from the training log, and picks the scale by the Gaussian marginal likelihood over the
whole run. KGPS-pub-g uses $Q_t = 0.1\sqrt{d_{\text{params}}}$ times the learning-rate mass: the paper's $\gamma=0.1$ with
the parameter-change norm replaced by a stand-in, so its scale is not faithful.

\paragraph{FAQ-pred.}
We adapt the factor model of \citet{Wu:2026:faq}. At column $t$, the ``historical models'' are columns $0,\dots,t-1$
(one row each, fractional targets $c/n$) and the new model is column $t$. The rank $K$ and penalty $\lambda$ come from
FAQ's own 5-fold cross-validation ($K\in\{8,16,32,64\}$, $\lambda$ from $10^{1}$ to $10^{-5}$; 2000 AdamW epochs,
learning rate $10^{-2}$, seed 858). FAQ's rank-one posterior update then absorbs the $4\times I$ binary outcomes ($I$ items) of
column $t$, and the estimate is FAQ's posterior predictive. Adaptations: $K=1$ while $t<3$, when too few rows exist for
the cross-validation split; at full sampling budget FAQ's sampling policy and its mean estimator play no role, so we use
neither.

\paragraph{VIP-post.}
On a fully observed panel the posterior mean of VIP \citep{Nguyen:2026:vip} reduces to the clipped observed rate
$\mathrm{clip}(c/n, 1/(2n), 1-1/(2n))$. Its factor is therefore near plain (0.880, against 1.002 for plain), and we
list it for completeness.

\paragraph{GLMM-0 and GLMM-AR1.}
These are standard dynamic generalised linear mixed models, fitted with glmmTMB \citep{Brooks:2017:glmmtmb} as
released. At every scored column $t$ we refit on columns $0,\dots,t$:
{\edef\keepbaselineskip{\the\baselineskip}\small\baselineskip=\keepbaselineskip\relax
\begin{align*}
\text{AR1:}\;& \texttt{cbind(c, n-c)} \sim \texttt{0 + tf}\\
             & \quad \texttt{+ ar1(0 + tf | item)}\\
             & \quad \texttt{+ (1 | item:t)},\\
\text{0:}\;  & \texttt{cbind(c, n-c)} \sim \texttt{0 + tf}\\
             & \quad \texttt{+ (1 | item) + (1 | item:t)}.
\end{align*}}
Here \texttt{tf} is a fixed effect per checkpoint, \texttt{ar1(\dots)} a per-item AR(1) random effect across
checkpoints, and \texttt{(1 | item:t)} a per-cell random intercept with one constant variance. The estimate is
\texttt{predict(type = "response")} at column $t$, i.e.\ the sigmoid of the conditional modes. The per-cell term is the
closest GLMM analogue of our jitter, but its variance is the same at every checkpoint in the standard specification;
GLMM-AR1-TV below relaxes this.

\paragraph{GLMM fitting and retry ladder.}
Each fit is warm-started from the fit at $t-1$. A fit that errors, exceeds the 600\,s cap, returns a nonzero optimiser
code or non-finite parameters moves down a four-step ladder: (1) warm start with glmmTMB's default \texttt{nlminb}
control; (2) glmmTMB's default start; (3) default start with \texttt{iter.max} $=$ \texttt{eval.max} $=5000$;
(4) default start with \texttt{optim} (BFGS). The first accepted fit is used. We accept a fit with optimiser code 0 and
finite parameters. A positive-definite Hessian is recorded but not required. Over the 1976 online fits per method
(26 runs, 4 subsample seeds, 19 scored checkpoints), the accepted fit had a Hessian that was not positive definite in
37 GLMM-AR1 fits (1.9\%) and 220 GLMM-0 fits (11.1\%). With this rule, 95 of the kept GLMM-AR1 fits (4.8\%) needed more than one
attempt, 62 of them reached the last step, and every fit returned an estimate. In the fits with a non-positive-definite
Hessian, glmmTMB still returned finite standard errors, but with a convergence warning.
A warm start alone can stop at a boundary optimum with a zero cell variance, so GLMM-AR1 is also fit at every checkpoint from glmmTMB's default start, and the fit with the higher likelihood is kept; this holds everywhere in the paper, including the 7B runs of Table~\ref{tab:7b}, where it changes GLMM-AR1's factor by at most 0.02\%; the counts above are for the kept fits. On the 26 main runs this lowers SSF/GLMM-AR1 from 1.024 to 1.018 and changes 12 of the 26 runs.

\paragraph{GLMM-AR1 variants.}
Two variants of GLMM-AR1 help locate the source of SSF's edge (Appendix~\ref{app:edge}).
\emph{GLMM-AR1-PM} uses the same online fits but replaces the plug-in prediction by an approximate posterior mean:
the mean of the sigmoid of $\eta \sim N(\hat\eta, \mathrm{se}^2)$, where $\hat\eta$ and $\mathrm{se}$ are glmmTMB's
link-scale prediction and its standard error (20 Gauss--Hermite nodes). These standard errors come from a
Laplace/\texttt{sdreport} approximation, so GLMM-AR1-PM is not an exact posterior mean.
It reaches $F = 3.620$ [3.506, 3.755], against 3.795 [3.670, 3.950] for the plug-in prediction
(PM/plug-in 0.954 [0.946, 0.960]; the posterior mean is better in 0 of 26 runs).
\emph{GLMM-AR1-TV} gives the cell effect its own variance at each checkpoint:
{\edef\keepbaselineskip{\the\baselineskip}\small\baselineskip=\keepbaselineskip\relax
\begin{align*}
\text{TV:}\;& \texttt{cbind(c, n-c)} \sim \texttt{0 + tf}\\
            & \quad \texttt{+ ar1(0 + tf | item)}\\
            & \quad \texttt{+ diag(0 + tf | item)}.
\end{align*}}
The \texttt{diag} term is an independent item effect at each checkpoint with its own standard deviation $s_t$; equal
$s_t$ give back \texttt{(1 | item:t)}. We fit it with a non-default, stabilised warm start: every nugget $\log s_t$ is
floored at $\log 0.1$, and the new column starts at the median of the floored previous values. The retry ladder is
unchanged, and, as for GLMM-AR1, each fit is also run from glmmTMB's default start and the fit with the higher likelihood is kept. Over the 1976 online fits (26 runs, 4 seeds), no fit failed, 411 (20.8\%) of the kept fits had a Hessian that was not
positive definite and 893 (45.2\%) came from the default start; GLMM-AR1 on the same run-seeds has a non-positive-definite
Hessian in 1.9\% of fits. The floor is used because with glmmTMB's warm start as specified (the fit at $t-1$, its
last $\log s_t$ repeated for the new column), many nugget standard deviations collapse to zero and stay there in later
warm-started fits. We scored that version, with the same default-start refit, on 7 runs (subsample seed 0): 30 of 133 kept fits had a Hessian that was not
positive definite, and GLMM-AR1-TV/GLMM-AR1 was 0.946 [0.935, 0.954]. The stabilised start is the version compared with SSF.

\paragraph{Our baselines.}
We also built four further baselines. Their fixed constants (the LCB2F ridge and the BBH-L decay) were set by
leave-one-run-out on separate development runs; WK-F tunes its noise by marginal likelihood.
\emph{WK-F} is an exact binomial grid filter (121-point logit grid on $[-9,9]$) with a per-item Gaussian random walk
only: no lift, tilt or jitter, and an empirical-Bayes nonparametric prior fitted on the start column.
\emph{LCB2F} fits online two-parameter logistic fixed effects $z=a_t+b_t\theta_i$ on columns $0,\dots,t$ (ridge 0.2 on
$\theta_i$), uses a leave-cell-out $\theta_i$, and shrinks each cell towards $p_0=\sigma(a_t+b_t\theta_i)$ as
$(c+s_tp_0)/(n+s_t)$ with $s_t$ by marginal likelihood per checkpoint. \emph{BBH-L} pools the counts of columns
$s\le t$ with weights $0.8^{t-s}$ (start column included), fits a Beta prior by the method of moments with effective
sample sizes, takes the posterior mean, and then applies one logit shift per column so that the item mean matches the
column's mean 4-sample estimate. It extends the beta-binomial of \citet{Kazdan:2025:passk} with the use of earlier
trials as a prior. \emph{ZOIBB-H} puts the ZOIBB prior on BBH-L's pooled counts.
In the appendices, ``best own'' is the most accurate of WK-F, LCB2F and BBH-L in a run.

\paragraph{Look-ahead.}
Three comparators use future columns to set one noise hyperparameter, which favours them. WK-F picks its walk variance
$q$ by the exact marginal likelihood over all columns of the run (grid up to 2.4). KGPS-pub-lr picks its noise scale
by the Gaussian marginal likelihood over the run, and the KGPS-style KG-F (Appendix~\ref{app:analyses}) does the same. Their state estimates remain
online. SSF, GLMM-0 and GLMM-AR1 use no future column.

\subsection{Update cost}
\label{app:cost}
\begin{figure}[t]
\centering
\includegraphics[width=\columnwidth]{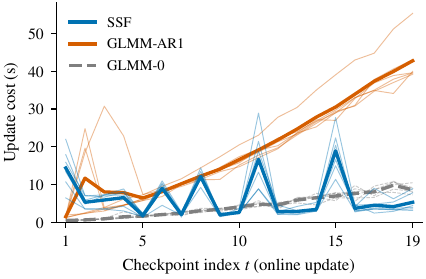}
\caption{SSF's update time stays roughly flat as the history grows, while GLMM-AR1's two refits grow with it.
Seconds per online update at each checkpoint for SSF, GLMM-AR1 and GLMM-0 (dashed); thin: 6 benchmark runs; thick: mean.
SSF's spikes are scheduled fresh restarts at fixed checkpoints.}
\label{fig:update_cost}
\end{figure}

Figure~\ref{fig:update_cost} shows the cost of each online update in the six-run benchmark of \S\ref{sec:cost} (one CPU thread; per update, SSF's CPU seconds, equal to its wall time within 0.1\,s per run, and R's elapsed seconds per fit, for GLMM-AR1 summed over its warm-start and default-start fits).
Table~\ref{tab:beyond} collects the comparison of \S\ref{sec:calibration}.
In this benchmark SSF takes 88--148\,s per run, GLMM-0 90--98\,s and GLMM-AR1 373--485\,s, 2.52--4.54 times as long as SSF in each run and 3.45 times on average (mean of the six per-run ratios; ratio of summed times 3.33); SSF is more accurate than GLMM-0 (SSF/GLMM-0 1.166 [1.149, 1.184]).
For scale, drawing the samples these updates use takes 595--840\,s of vLLM generation per run on one RTX 4090 (19 checkpoints $\times$ 4 samples $\times$ 900 items; 38.3\,s per checkpoint on average, plus about 39\,s to load each checkpoint), and the 64-sample start column 510--810\,s more; SSF's updates thus add about 10--25\% to the generation time of the scored checkpoints. WK-F takes about 3--4\,s per run and BBH-L about 5\,ms.

\begin{table}[t]
\centering
\footnotesize
\setlength{\tabcolsep}{3pt}
\begin{tabular}{@{}lcc@{}}
\toprule
 & SSF & GLMM-AR1 \\
\midrule
90\% coverage, intervals & 0.892--0.903 & 0.893--0.921 \\
90\% coverage, plug-in & -- & 0.792--0.865 \\
Hessian not PD & -- & 37/1976 (1.9\%) \\
Rescue/retry needed & 0/1976 & 95/1976 (4.8\%) \\
19 updates (min) & 1.5--2.5 & 6.2--8.1 \\
Update, first 5 ckpts (s) & 3.6--9.4 & 3.4--16.2 \\
Update, last 5 ckpts (s) & 4.9--9.0 & 34.2--46.7 \\
\bottomrule
\end{tabular}
\caption{SSF and GLMM-AR1 beyond accuracy (ranges over runs). Coverage: subsample seed 0, 26 runs; GLMM-AR1 intervals use glmmTMB's conditional standard errors, plug-in its point prediction only. Fits: 26 runs $\times$ 4 seeds $\times$ 19. Times: 6 runs, one CPU thread.}
\label{tab:beyond}
\end{table}

\section{Per-Run Results}
\label{app:perrun}

\begin{figure*}[t]
\centering
\includegraphics[width=\textwidth]{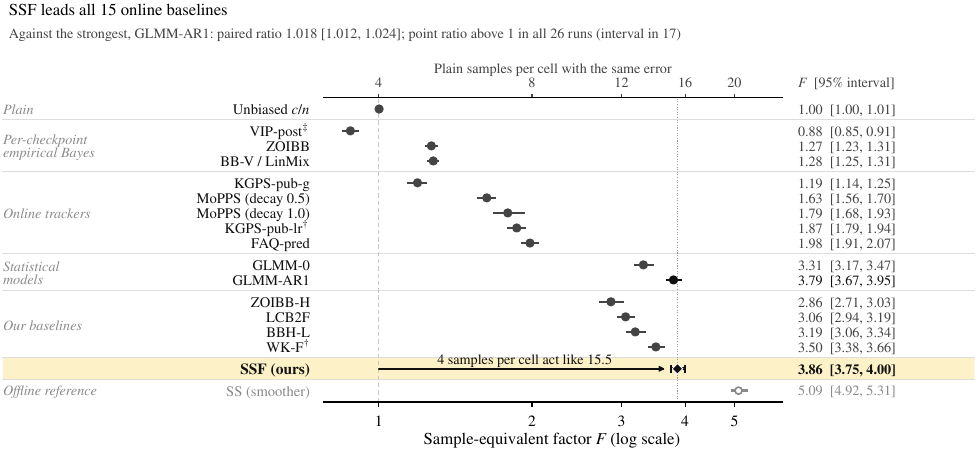}
\caption{SSF leads all 15 online baselines in the sample-equivalent factor $F$: with 4 samples per cell it is as accurate as plain $c/n$ with 15.5 samples per cell (26 runs, 900 items $\times$ 19 scored checkpoints; geometric mean over runs, 95\% item-bootstrap interval; top axis: $4F$; BB-V and LinMix coincide). $^\dagger$Noise chosen on the whole run (look-ahead); $^\ddagger$see Table~\ref{tab:main_full}. Grey: the offline smoother SS, which sees future checkpoints, as a reference. Run by run against GLMM-AR1 (point ratio above 1 in all 26 runs, interval in 17): Figure~\ref{fig:results}a.}
\label{fig:results_full}
\end{figure*}

Table~\ref{tab:main_full} lists every method on the 26 main runs with intervals of $F$, Figure~\ref{fig:results_full} plots all methods, and Table~\ref{tab:perrun} lists accuracy, calibration and jitter for each of the 26 runs.
Tables~\ref{tab:perrun_other} and~\ref{tab:perrun_second} list every other run of Table~\ref{tab:main}; the code and per-run outputs we will release cover every method on every run evaluation it was run on.

\paragraph{Runs behind Table~\ref{tab:main}.}
The 16 columns of Table~\ref{tab:main} rest on 81 distinct training runs and 30 second evaluations of them (25 main runs tracked from the base model, 5 single-epoch runs on the 300 other items, OOD), in 11 disjoint groups: the main runs with the six new-seed 5k-pool cosine runs (All, 5k, Cos., 5k+cos., Base), fresh seeds, single-epoch runs (1 ep., OOD), LoRA, DPO start, clipping, linear decay, the two RL columns, 3B and code.
Counting each training run once and with GLMM-AR1 at its best fit, SSF is more accurate than GLMM-AR1 in 75 of the 81 runs, and in those 75 it is the most accurate method on each; the six exceptions are the three code runs (0.9968, 0.9918, 0.9716), the Qwen2.5 single-epoch constant-LR runs with seeds 5 and 6 (0.9928, 0.9912) and the clipped OLMo-2 run at $B = 16$ (0.9957), in each of which GLMM-AR1 is the most accurate method.
SSF has the highest pooled $F$ in 10 of the 11 groups, all but code.
Each RL column contains one of the two released OLMo-2-1B RL trajectories on which the method constants were fixed (Appendix~\ref{app:rl}); on the other run of each column SSF is also the most accurate method (our GRPO run: SSF/GLMM-AR1 1.017 [1.002, 1.031]; the 7B trajectory: 1.028 [0.969, 1.077]), and without the two trajectories SSF is ahead of GLMM-AR1 in 73 of 79 runs.

\begin{table*}[t]
\centering
\footnotesize
\setlength{\tabcolsep}{5pt}
\begin{tabular}{@{}llcccc@{}}
\toprule
Group & Method & Online & $F$ [95\%] & SSF / method [95\%] & Runs SSF better \\
\midrule
Plain & Unbiased $c/n$ & yes & 1.002 [0.998, 1.006] & 3.856 [3.732, 3.995] & 26/26 \\
\midrule
\multirow{3}{*}{\shortstack[l]{Per-checkpoint\\empirical Bayes}}
 & BB-V / LinMix & yes & 1.280 [1.245, 1.311] & 3.018 [2.929, 3.127] & 26/26 \\
 & ZOIBB & yes & 1.269 [1.231, 1.305] & 3.044 [2.958, 3.154] & 26/26 \\
 & VIP-post$^\ddagger$ & yes & 0.880 [0.846, 0.913] & 4.390 [4.198, 4.638] & 26/26 \\
\midrule
\multirow{5}{*}{\shortstack[l]{Online\\trackers}}
 & MoPPS (decay 1.0) & yes & 1.793 [1.680, 1.935] & 2.155 [2.058, 2.242] & 26/26 \\
 & MoPPS (decay 0.5) & yes & 1.630 [1.561, 1.698] & 2.369 [2.265, 2.498] & 26/26 \\
 & KGPS-pub-lr & yes$^\dagger$ & 1.867 [1.789, 1.945] & 2.069 [2.000, 2.160] & 26/26 \\
 & KGPS-pub-g & yes & 1.192 [1.139, 1.247] & 3.241 [3.083, 3.442] & 26/26 \\
 & FAQ-pred & yes & 1.983 [1.908, 2.068] & 1.949 [1.918, 1.977] & 26/26 \\
\midrule
\multirow{2}{*}{\shortstack[l]{Statistical\\models}}
 & GLMM-0 (glmmTMB) & yes & 3.312 [3.175, 3.474] & 1.166 [1.149, 1.184] & 26/26 \\
 & GLMM-AR1 (glmmTMB) & yes & 3.795 [3.670, 3.950] & 1.018 [1.012, 1.024] & 26/26 \\
\midrule
\multirow{4}{*}{\shortstack[l]{Our\\baselines}}
 & BBH-L & yes & 3.192 [3.057, 3.343] & 1.210 [1.189, 1.230] & 26/26 \\
 & LCB2F & yes & 3.055 [2.937, 3.188] & 1.264 [1.244, 1.286] & 26/26 \\
 & WK-F & yes$^\dagger$ & 3.504 [3.380, 3.659] & 1.102 [1.089, 1.115] & 26/26 \\
 & ZOIBB-H & yes & 2.859 [2.713, 3.031] & 1.351 [1.311, 1.387] & 26/26 \\
\midrule
 & \textbf{SSF (ours)} & yes & \textbf{3.863 [3.746, 3.999]} & -- & -- \\
\midrule
\textcolor{gray}{Offline} & \textcolor{gray}{SS, offline smoother (ours)} & \textcolor{gray}{no} & \textcolor{gray}{5.093 [4.919, 5.311]} & \textcolor{gray}{--} & \textcolor{gray}{--} \\
\bottomrule
\end{tabular}
\caption{Every method on the 26 main runs (Table~\ref{tab:main}, column All): accuracy of per-item pass@1 estimates, 26 runs (900 items $\times$ 19 scored checkpoints, 4 samples per cell). $F$: sample-equivalent factor, the error of the plain 4-sample estimate over the method's noise-corrected error against held-out samples (higher is better), geometric mean over runs; SSF / method $> 1$: SSF more accurate; last column: runs in which it is. Brackets: 95\% item-bootstrap intervals. $^\dagger$Noise hyperparameter chosen on the whole run (look-ahead, favouring the baseline). $^\ddagger$On a fully observed panel VIP's posterior mean is the clipped observed rate. The offline smoother (grey) sees future checkpoints; reference only. Further GLMM-AR1 variants: Appendix~\ref{app:edge}.}
\label{tab:main_full}
\end{table*}

The pooled accuracy factors in the main text are geometric means of the per-run values in the $F_{\mathrm{SSF}}$ and SSF/GLMM-AR1 columns of Table~\ref{tab:perrun}.

\paragraph{Accuracy.}
SSF is more accurate than the plain per-checkpoint estimate in every run.
$F_{\mathrm{SSF}}$ ranges from 2.384 to 8.459 (median 3.476).
The five largest values are the five runs at $\eta = 2\times10^{-6}$.

\paragraph{Strongest baseline.}
SSF/GLMM-AR1 exceeds 1 in all 26 runs, from 1.0032 to 1.0481 (median 1.0122).
GLMM-AR1 is the strongest published method in every run, so this column is SSF's smallest margin over any compared method in each run.
Item sampling alone resolves this margin from 1 in 17 of the 26 runs; the per-run 95\% item-bootstrap interval includes 1 in the other 9 (runs 1, 4, 5, 6, 10, 11, 14, 16, 21), all with small margins (point ratios 1.0032--1.0148, against up to 1.0481 overall). These intervals, like all others, reflect item sampling only, conditional on the runs and the subsample draws.
With subsample seeds resampled as well (B = 2000), the per-run interval lies above 1 in 14 of 26 runs, while the pooled interval endpoints move by at most 0.003 (Appendix~\ref{app:boot}).

\paragraph{Jitter caps the value of borrowing.}
Figure~\ref{fig:results}b plots $F_{\mathrm{SSF}}$ against $\tau^2_{\mathrm{eff}}$.
The rank correlation is $-0.94$: the more jitter a run has, the fewer samples pooling across checkpoints can replace, in line with the cap $n_0 \le 1/(p(1-p)\tau_t^2)$ of \S\ref{sec:ssf-estimates}.
The relation holds at a fixed learning rate: among the 13 constant-schedule runs at $\eta = 10^{-5}$ the rank correlation is $-0.93$.
The five runs with $\tau^2_{\mathrm{eff}} \le 0.038$ have $F$ = 5.597--8.459, the seven with $\tau^2_{\mathrm{eff}} > 0.45$ have $F$ = 2.384--3.030.
For SS, the law's prediction of the realised efficiency $m_{\mathrm{eq}}/m$ lies within 30\% of the observed value in all 26 runs (predicted/observed 0.844--1.181; an in-sample check of the posterior variance, Appendix~\ref{app:ssf}).

\begin{figure}[t]
\centering
\includegraphics[width=\columnwidth]{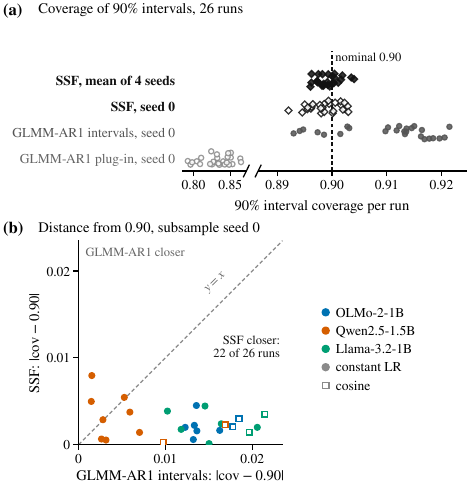}
\caption{Calibration of 90\% predictive intervals, 26 runs (coverage: share of randomised PIT values of held-out counts in $(0.05, 0.95)$).
(a) Coverage per run: SSF averaged over 4 subsample seeds (0.896--0.904) and on subsample seed 0 (0.892--0.903); GLMM-AR1 on seed 0 with glmmTMB's conditional standard errors (0.893--0.921) and with its point prediction only (plug-in, 0.792--0.865). Dashed: nominal 0.90; the left segment of the broken axis is compressed.
(b) Seed 0: distance from 0.90, SSF against GLMM-AR1's intervals (all fits; the standard error is finite in every fit), equal axes. SSF is closer in 22 of 26 runs. Filled: constant LR; open: cosine.}
\label{fig:calib}
\end{figure}

\paragraph{Calibration.}
The 90\% PIT coverage of SSF lies between 0.896 and 0.904 in every run.
On subsample seed 0, SSF is closer to the nominal 0.90 than GLMM-AR1's intervals (conditional standard errors, all fits) in 22 of 26 runs; the largest deviation from 0.90 is 0.008 for SSF and 0.021 for GLMM-AR1 (Figure~\ref{fig:calib}).

\paragraph{Jitter.}
The nugget share $s$ and $\tau^2_{\mathrm{eff}}$ (Section~\ref{sec:jitter-def}) are high under constant $\eta \ge 10^{-5}$ and lower at $\eta = 2\times10^{-6}$ and under cosine decay.
Because $\gamma(1)$ is the observed lag-1 semivariance, not the fitted line, $s$ is not capped at 1; it slightly exceeds 1 in three runs (1.014, 1.003, 1.032), where the fitted intercept $g_0$ is slightly above $\gamma(1)$ because persistent change is concave; their two-lag shares are 0.859, 0.792 and 0.873 (Appendix~\ref{app:share}).

\begin{table*}[t]
\centering
\footnotesize
\begin{tabular}{rlllcrrrrr}
\toprule
\# & Family & Pool & Sched. & $\eta$ & $F_{\mathrm{SSF}}$ & SSF/GLMM-AR1 & PIT90 & $s$ & $\tau^2_{\mathrm{eff}}$ \\
\midrule
1 & OLMo & 20k & const & $1\times10^{-5}$ & 4.396 & 1.0046 & 0.899 & 0.928 & 0.1904 \\
2 & OLMo & 20k & const & $1\times10^{-5}$ & 3.938 & 1.0224 & 0.900 & 0.968 & 0.2369 \\
3 & OLMo & 20k & const & $2\times10^{-6}$ & 8.459 & 1.0339 & 0.898 & 0.460 & 0.0150 \\
4 & OLMo & 20k & const & $2\times10^{-6}$ & 8.071 & 1.0148 & 0.900 & 0.466 & 0.0120 \\
5 & Qwen & 20k & const & $1\times10^{-5}$ & 3.213 & 1.0095 & 0.900 & 0.995 & 0.3138 \\
6 & Qwen & 20k & const & $1\times10^{-5}$ & 3.086 & 1.0083 & 0.898 & 0.999 & 0.3511 \\
7 & Qwen & 5k & const & $1\times10^{-5}$ & 2.384 & 1.0130 & 0.898 & 0.975 & 0.5197 \\
8 & Qwen & 20k & const & $3\times10^{-5}$ & 2.500 & 1.0103 & 0.897 & 0.984 & 0.5847 \\
9 & Qwen & 20k & const & $2\times10^{-6}$ & 6.870 & 1.0115 & 0.896 & 0.550 & 0.0297 \\
10 & Qwen & 20k & const & $2\times10^{-6}$ & 6.487 & 1.0053 & 0.899 & 0.653 & 0.0373 \\
11 & Llama & 20k & const & $1\times10^{-5}$ & 3.373 & 1.0039 & 0.899 & 0.941 & 0.3494 \\
12 & Llama & 5k & const & $1\times10^{-5}$ & 2.811 & 1.0347 & 0.896 & 0.964 & 0.6058 \\
13 & Llama & 20k & const & $3\times10^{-5}$ & 3.030 & 1.0108 & 0.896 & 1.000 & 0.4658 \\
14 & Llama & 20k & const & $2\times10^{-6}$ & 5.597 & 1.0032 & 0.904 & 0.354 & 0.0227 \\
15 & OLMo & 20k & const & $1\times10^{-5}$ & 4.342 & 1.0189 & 0.900 & 0.947 & 0.2301 \\
16 & OLMo & 20k & cosine & $1\times10^{-5}$ & 4.922 & 1.0074 & 0.902 & 0.548 & 0.0621 \\
17 & OLMo & 5k & const & $1\times10^{-5}$ & 2.932 & 1.0240 & 0.897 & 1.014 & 0.4658 \\
18 & OLMo & 5k & cosine & $1\times10^{-5}$ & 4.352 & 1.0471 & 0.902 & 0.815 & 0.1147 \\
19 & Qwen & 20k & const & $1\times10^{-5}$ & 3.204 & 1.0114 & 0.900 & 0.929 & 0.3355 \\
20 & Qwen & 20k & cosine & $1\times10^{-5}$ & 4.024 & 1.0104 & 0.901 & 0.652 & 0.0942 \\
21 & Qwen & 5k & const & $1\times10^{-5}$ & 2.410 & 1.0062 & 0.897 & 1.003 & 0.5459 \\
22 & Qwen & 5k & cosine & $1\times10^{-5}$ & 3.327 & 1.0481 & 0.904 & 0.837 & 0.1676 \\
23 & Llama & 20k & const & $1\times10^{-5}$ & 3.579 & 1.0153 & 0.898 & 0.939 & 0.3041 \\
24 & Llama & 20k & cosine & $1\times10^{-5}$ & 3.845 & 1.0231 & 0.900 & 0.587 & 0.1008 \\
25 & Llama & 5k & const & $1\times10^{-5}$ & 2.781 & 1.0363 & 0.898 & 1.032 & 0.6633 \\
26 & Llama & 5k & cosine & $1\times10^{-5}$ & 3.374 & 1.0353 & 0.897 & 0.687 & 0.1897 \\
\bottomrule
\end{tabular}
\caption{Per-run results for all 26 runs. Sched.: learning-rate schedule (constant or cosine); $\eta$: peak learning rate.
$F_{\mathrm{SSF}}$: sample-equivalent factor of SSF against the plain estimate. SSF/GLMM-AR1: ratio of factors ($>1$: SSF more accurate).
PIT90: share of held-out counts inside SSF's 90\% predictive interval (nominal 0.90).
$s$: line-based nugget share $g_0/\gamma(1)$ (two-lag shares: Appendix~\ref{app:share}); $\tau^2_{\mathrm{eff}}$: effective logit-scale jitter variance. Run numbers as in Table~\ref{tab:runs}; Pool: 20k main pool or its 5k subset.}
\label{tab:perrun}
\end{table*}

\begin{table*}[p]
\centering
\scriptsize
\setlength{\tabcolsep}{3pt}
\resizebox{\textwidth}{!}{%
\begin{tabular}{@{}llcccccc@{}}
\toprule
Column & Run & $F_{\mathrm{SSF}}$ & $F_{\mathrm{GLMM\text{-}AR1}}$ & SSF/GLMM-AR1 & best online & best own & best \\
\midrule
5k+cos. & Llama-3.2-1B, 5k pool, cosine, seed 5 & 3.234 & 3.135 & 1.031 & 1.74 (FAQ) & 3.06 (WK-F) & SSF \\
5k+cos. & Llama-3.2-1B, 5k pool, cosine, seed 6 & 3.545 & 3.444 & 1.030 & 1.76 (FAQ) & 3.28 (WK-F) & SSF \\
5k+cos. & OLMo-2-1B, 5k pool, cosine, seed 5 & 4.348 & 4.229 & 1.028 & 2.35 (FAQ) & 4.12 (WK-F) & SSF \\
5k+cos. & OLMo-2-1B, 5k pool, cosine, seed 6 & 4.268 & 4.143 & 1.030 & 2.33 (FAQ) & 4.00 (WK-F) & SSF \\
5k+cos. & Qwen2.5-1.5B, 5k pool, cosine, seed 5 & 3.279 & 3.183 & 1.030 & 1.92 (KGPS-lr) & 2.99 (WK-F) & SSF \\
5k+cos. & Qwen2.5-1.5B, 5k pool, cosine, seed 6 & 3.265 & 3.183 & 1.026 & 1.85 (KGPS-lr) & 3.03 (WK-F) & SSF \\
\midrule
Seeds & Llama-3.2-1B, $10^{-5}$, seed 5 & 3.427 & 3.406 & 1.006 & 1.82 (FAQ) & 3.20 (WK-F) & SSF \\
Seeds & Llama-3.2-1B, $10^{-5}$, seed 6 & 3.277 & 3.236 & 1.012 & 1.71 (FAQ) & 2.99 (WK-F) & SSF \\
Seeds & Llama-3.2-1B, $2{\times}10^{-6}$, seed 5 & 5.268 & 5.250 & 1.003 & 2.75 (FAQ) & 4.95 (WK-F) & SSF \\
Seeds & OLMo-2-1B, $10^{-5}$, seed 5 & 4.134 & 4.081 & 1.013 & 2.26 (MoPPS 1.0) & 3.77 (WK-F) & SSF \\
Seeds & OLMo-2-1B, $10^{-5}$, seed 6 & 4.165 & 4.127 & 1.009 & 2.34 (MoPPS 1.0) & 3.90 (WK-F) & SSF \\
Seeds & OLMo-2-1B, $2{\times}10^{-6}$, seed 5 & 7.815 & 7.699 & 1.015 & 4.48 (MoPPS 1.0) & 7.52 (WK-F) & SSF \\
Seeds & Qwen2.5-1.5B, $10^{-5}$, seed 5 & 3.217 & 3.175 & 1.013 & 2.05 (KGPS-lr) & 2.92 (WK-F) & SSF \\
Seeds & Qwen2.5-1.5B, $10^{-5}$, seed 6 & 3.000 & 2.976 & 1.008 & 1.97 (MoPPS 0.5) & 2.74 (WK-F) & SSF \\
Seeds & Qwen2.5-1.5B, $2{\times}10^{-6}$, seed 5 & 6.953 & 6.917 & 1.005 & 3.68 (MoPPS 1.0) & 6.81 (BBH-L) & SSF \\
\midrule
1 ep. & Llama-3.2-1B, 1 epoch, constant, seed 5 & 4.268 & 4.199 & 1.016 & 2.12 (FAQ) & 3.82 (BBH-L) & SSF \\
1 ep. & Llama-3.2-1B, 1 epoch, cosine, batch 128, seed 5 & 4.442 & 4.352 & 1.021 & 2.19 (FAQ) & 3.98 (BBH-L) & SSF \\
1 ep. & Qwen2.5-1.5B, 1 epoch, constant, seed 5 & 4.433 & 4.465 & 0.993 & 3.17 (MoPPS 1.0) & 4.11 (WK-F) & GLMM-AR1 \\
1 ep. & Qwen2.5-1.5B, 1 epoch, constant, seed 6 & 4.509 & 4.549 & 0.991 & 3.27 (MoPPS 1.0) & 4.18 (WK-F) & GLMM-AR1 \\
1 ep. & Qwen2.5-1.5B, 1 epoch, cosine, batch 128, seed 5 & 5.200 & 5.118 & 1.016 & 3.22 (KGPS-lr) & 4.68 (WK-F) & SSF \\
\midrule
LoRA & OLMo-2-1B, LoRA r16, $2{\times}10^{-4}$, seed 5 & 5.616 & 5.593 & 1.004 & 3.43 (MoPPS 1.0) & 5.52 (WK-F) & SSF \\
LoRA & OLMo-2-1B, LoRA r64, $10^{-4}$, seed 5 & 4.943 & 4.871 & 1.015 & 3.07 (MoPPS 1.0) & 4.74 (WK-F) & SSF \\
LoRA & Qwen2.5-1.5B, LoRA r16, $2{\times}10^{-4}$, seed 5 & 4.208 & 4.034 & 1.043 & 2.63 (MoPPS 1.0) & 3.97 (BBH-L) & SSF \\
LoRA & Qwen2.5-1.5B, LoRA r64, $10^{-4}$, seed 5 & 4.101 & 3.940 & 1.041 & 2.51 (KGPS-lr) & 3.81 (BBH-L) & SSF \\
\midrule
DPO & OLMo-2-1B-DPO, full FT, $10^{-5}$, seed 5 & 3.631 & 3.612 & 1.005 & 2.02 (MoPPS 1.0) & 3.34 (WK-F) & SSF \\
DPO & OLMo-2-1B-DPO, full FT, $10^{-6}$, seed 5 & 7.271 & 7.248 & 1.003 & 3.52 (FAQ) & 6.85 (BBH-L) & SSF \\
\midrule
Clip & OLMo-2-1B, batch 16, $5{\times}10^{-6}$, clip, seed 5 & 3.964 & 3.981 & 0.996 & 2.12 (FAQ) & 3.71 (WK-F) & GLMM-AR1 \\
Clip & OLMo-2-1B, batch 16, $5{\times}10^{-6}$, clip, seed 6 & 4.168 & 4.117 & 1.012 & 2.19 (FAQ) & 3.81 (WK-F) & SSF \\
Clip & OLMo-2-1B, batch 16, $5{\times}10^{-6}$, no clip, seed 5 & 4.230 & 4.196 & 1.008 & 2.25 (MoPPS 1.0) & 3.89 (WK-F) & SSF \\
Clip & OLMo-2-1B, batch 16, $5{\times}10^{-6}$, no clip, seed 6 & 3.991 & 3.936 & 1.014 & 2.17 (MoPPS 1.0) & 3.72 (WK-F) & SSF \\
Clip & Qwen2.5-1.5B, batch 16, $5{\times}10^{-6}$, clip, seed 5 & 3.210 & 3.155 & 1.017 & 2.10 (KGPS-lr) & 2.90 (WK-F) & SSF \\
Clip & Qwen2.5-1.5B, batch 16, $5{\times}10^{-6}$, no clip, seed 5 & 3.339 & 3.267 & 1.022 & 2.14 (KGPS-lr) & 3.03 (WK-F) & SSF \\
\midrule
Lin. & Llama-3.2-1B, 3 epochs, linear decay, seed 5 & 5.001 & 4.968 & 1.007 & 2.57 (FAQ) & 4.61 (WK-F) & SSF \\
Lin. & Llama-3.2-1B, 3 epochs, linear decay, seed 6 & 5.123 & 5.070 & 1.010 & 2.64 (FAQ) & 4.71 (WK-F) & SSF \\
Lin. & OLMo-2-1B, 3 epochs, linear decay, seed 5 & 6.766 & 6.686 & 1.012 & 3.60 (MoPPS 1.0) & 6.28 (BBH-L) & SSF \\
Lin. & OLMo-2-1B, 3 epochs, linear decay, seed 6 & 6.742 & 6.644 & 1.015 & 3.35 (MoPPS 1.0) & 6.17 (BBH-L) & SSF \\
Lin. & Qwen2.5-1.5B, 3 epochs, linear decay, seed 5 & 4.914 & 4.861 & 1.011 & 2.78 (KGPS-lr) & 4.55 (BBH-L) & SSF \\
Lin. & Qwen2.5-1.5B, 3 epochs, linear decay, seed 6 & 5.132 & 5.085 & 1.009 & 2.89 (KGPS-lr) & 4.66 (BBH-L) & SSF \\
\midrule
RL from DPO & OLMo-2-1B RLVR stage 2 (released)$^\ast$ & 6.117 & 5.553 & 1.102 & 3.01 (KGPS-lr) & 4.96 (BBH-L) & SSF \\
RL from DPO & OLMo-2-1B-DPO, our GRPO, $10^{-6}$ & 4.750 & 4.673 & 1.017 & 2.46 (FAQ) & 4.40 (WK-F) & SSF \\
\midrule
Other RL & OLMo-2-1B RLVR stage 1 (released)$^\ast$ & 9.826 & 9.707 & 1.012 & 5.91 (MoPPS 1.0) & 9.06 (BBH-L) & SSF \\
Other RL & OLMo-2-7B PPO (released) & 9.651 & 9.386 & 1.028 & 8.25 (MoPPS 1.0) & 9.49 (BBH-L) & SSF \\
\midrule
3B & Llama-3.2-3B, 20k pool, $2{\times}10^{-6}$, seed 3 & 4.075 & 4.001 & 1.018 & 2.23 (KGPS-lr) & 3.67 (WK-F) & SSF \\
3B & Llama-3.2-3B, 20k pool, $3{\times}10^{-5}$, seed 3 & 2.627 & 2.601 & 1.010 & 1.43 (MoPPS 0.5) & 2.35 (WK-F) & SSF \\
3B & Llama-3.2-3B, 20k pool, constant, seed 3 & 2.914 & 2.858 & 1.020 & 1.68 (KGPS-lr) & 2.59 (WK-F) & SSF \\
3B & Llama-3.2-3B, 20k pool, constant, seed 5 & 2.842 & 2.813 & 1.010 & 1.66 (KGPS-lr) & 2.51 (WK-F) & SSF \\
3B & Llama-3.2-3B, 20k pool, cosine, seed 3 & 3.361 & 3.305 & 1.017 & 1.77 (KGPS-lr) & 3.04 (WK-F) & SSF \\
3B & Qwen2.5-3B, 20k pool, $2{\times}10^{-6}$, seed 3 & 5.686 & 5.626 & 1.011 & 2.94 (FAQ) & 5.45 (BBH-L) & SSF \\
3B & Qwen2.5-3B, 20k pool, $3{\times}10^{-5}$, seed 3 & 2.478 & 2.438 & 1.016 & 1.65 (MoPPS 0.5) & 2.17 (LCB2F) & SSF \\
3B & Qwen2.5-3B, 20k pool, constant, seed 3 & 3.097 & 3.070 & 1.009 & 1.98 (MoPPS 0.5) & 2.80 (WK-F) & SSF \\
3B & Qwen2.5-3B, 20k pool, constant, seed 5 & 3.097 & 3.039 & 1.019 & 1.96 (MoPPS 0.5) & 2.77 (WK-F) & SSF \\
3B & Qwen2.5-3B, 20k pool, cosine, seed 3 & 3.938 & 3.894 & 1.011 & 2.17 (KGPS-lr) & 3.62 (WK-F) & SSF \\
\midrule
Code & Llama-3.2-1B, code SFT, seed 1 & 4.894 & 4.910 & 0.997 & 3.77 (MoPPS 1.0) & 4.71 (BBH-L) & GLMM-AR1 \\
Code & OLMo-2-1B, code SFT, seed 1 & 5.952 & 6.126 & 0.972 & 4.86 (MoPPS 1.0) & 5.97 (WK-F) & GLMM-AR1 \\
Code & Qwen2.5-1.5B, code SFT, seed 1 & 5.764 & 5.811 & 0.992 & 4.76 (MoPPS 1.0) & 5.61 (WK-F) & GLMM-AR1 \\
\bottomrule
\end{tabular}}
\caption{Every Table~\ref{tab:main} run outside the 26 main runs, one row per training run ($F$: sample-equivalent factor, 4 samples per cell, pooled over 4 subsample seeds; GLMM-AR1 at its best fit, as in Table~\ref{tab:main}). Column: the Table~\ref{tab:main} column; the 5k+cos.\ column also contains three main runs (Table~\ref{tab:perrun}). Best online: best online tracker (MoPPS (decay 1.0, 0.5), KGPS-pub-lr, KGPS-pub-g and FAQ-pred) in that run; best own: best of WK-F, LCB2F and BBH-L, as in the other appendices; best: method with the highest $F$ among those run (gaps: Table~\ref{tab:main}). $^\ast$Development trajectory (Appendix~\ref{app:rl}). Point values; intervals in the appendix of each setting.}
\label{tab:perrun_other}
\end{table*}

\begin{table*}[tp]
\centering
\scriptsize
\setlength{\tabcolsep}{3pt}
\resizebox{\textwidth}{!}{%
\begin{tabular}{@{}llcccccc@{}}
\toprule
Column & Run & $F_{\mathrm{SSF}}$ & $F_{\mathrm{GLMM\text{-}AR1}}$ & SSF/GLMM-AR1 & best online & best own & best \\
\midrule
OOD & Llama-3.2-1B, 1 epoch, constant, seed 5 & 5.194 & 4.596 & 1.130 & 4.15 (MoPPS 1.0) & 5.15 (BBH-L) & ZOIBB-H \\
OOD & Llama-3.2-1B, 1 epoch, cosine, batch 128, seed 5 & 5.362 & 5.028 & 1.066 & 4.40 (MoPPS 1.0) & 5.50 (BBH-L) & BBH-L \\
OOD & Qwen2.5-1.5B, 1 epoch, constant, seed 5 & 5.281 & 5.258 & 1.005 & 4.91 (MoPPS 1.0) & 4.86 (BBH-L) & SSF \\
OOD & Qwen2.5-1.5B, 1 epoch, constant, seed 6 & 6.299 & 6.462 & 0.975 & 5.85 (MoPPS 1.0) & 6.72 (WK-F) & WK-F \\
OOD & Qwen2.5-1.5B, 1 epoch, cosine, batch 128, seed 5 & 5.664 & 5.620 & 1.008 & 4.59 (MoPPS 1.0) & 5.20 (BBH-L) & SSF \\
\midrule
Base & main run 1, from the base model & 3.463 & 3.350 & 1.034 & 2.28 (MoPPS 1.0) & 3.15 (BBH-L) & SSF \\
Base & main run 2, from the base model & 3.221 & 3.109 & 1.036 & 2.11 (MoPPS 1.0) & 2.95 (BBH-L) & SSF \\
Base & main run 3, from the base model & 5.049 & 4.679 & 1.079 & 3.18 (MoPPS 1.0) & 4.30 (BBH-L) & SSF \\
Base & main run 4, from the base model & 4.916 & 4.616 & 1.065 & 3.13 (MoPPS 1.0) & 4.26 (BBH-L) & SSF \\
Base & main run 5, from the base model & 2.740 & 2.699 & 1.015 & 1.80 (MoPPS 0.5) & 2.50 (LCB2F) & SSF \\
Base & main run 6, from the base model & 2.664 & 2.635 & 1.011 & 1.80 (MoPPS 1.0) & 2.43 (BBH-L) & SSF \\
Base & main run 7, from the base model & 2.210 & 2.185 & 1.011 & 1.51 (MoPPS 0.5) & 2.00 (LCB2F) & SSF \\
Base & main run 8, from the base model & 2.291 & 2.257 & 1.015 & 1.50 (MoPPS 1.0) & 2.09 (LCB2F) & SSF \\
Base & main run 9, from the base model & 4.443 & 4.343 & 1.023 & 2.77 (MoPPS 1.0) & 4.11 (BBH-L) & SSF \\
Base & main run 10, from the base model & 4.285 & 4.187 & 1.023 & 2.69 (MoPPS 1.0) & 4.00 (BBH-L) & SSF \\
Base & main run 11, from the base model & 3.039 & 2.867 & 1.060 & 1.91 (MoPPS 1.0) & 2.78 (BBH-L) & SSF \\
Base & main run 12, from the base model & 2.561 & 2.452 & 1.045 & 1.62 (MoPPS 1.0) & 2.17 (WK-F) & SSF \\
Base & main run 13, from the base model & 2.821 & 2.575 & 1.096 & 1.77 (MoPPS 1.0) & 2.52 (WK-F) & SSF \\
Base & main run 14, from the base model & 4.696 & 4.358 & 1.078 & 2.85 (MoPPS 1.0) & 4.44 (BBH-L) & SSF \\
Base & main run 15, from the base model & 3.467 & 3.300 & 1.050 & 2.27 (MoPPS 1.0) & 3.11 (BBH-L) & SSF \\
Base & main run 16, from the base model & 3.729 & 3.520 & 1.059 & 2.19 (MoPPS 1.0) & 3.43 (BBH-L) & SSF \\
Base & main run 17, from the base model & 2.569 & 2.486 & 1.033 & 1.67 (MoPPS 1.0) & 2.21 (LCB2F) & SSF \\
Base & main run 18, from the base model & 3.565 & 3.388 & 1.052 & 2.19 (MoPPS 1.0) & 3.20 (BBH-L) & SSF \\
Base & main run 19, from the base model & 2.725 & 2.683 & 1.015 & 1.79 (MoPPS 1.0) & 2.49 (LCB2F) & SSF \\
Base & main run 20, from the base model & 3.341 & 3.284 & 1.017 & 1.93 (MoPPS 0.5) & 3.15 (BBH-L) & SSF \\
Base & main run 21, from the base model & 2.224 & 2.188 & 1.016 & 1.47 (MoPPS 0.5) & 2.02 (LCB2F) & SSF \\
Base & main run 22, from the base model & 2.922 & 2.814 & 1.038 & 1.64 (MoPPS 0.5) & 2.58 (BBH-L) & SSF \\
Base & main run 23, from the base model & 3.198 & 2.940 & 1.088 & 2.01 (MoPPS 1.0) & 2.92 (BBH-L) & SSF \\
Base & main run 25, from the base model & 2.551 & 2.412 & 1.058 & 1.63 (MoPPS 1.0) & 2.21 (WK-F) & SSF \\
Base & main run 26, from the base model & 2.979 & 2.696 & 1.105 & 1.72 (MoPPS 1.0) & 2.65 (BBH-L) & SSF \\
\bottomrule
\end{tabular}}
\caption{Second evaluations of runs listed elsewhere, one row per run: tracking from the base model (Base, 25 of the 26 main runs, step 125 also scored, numbered as in Table~\ref{tab:perrun}; for run 24 see Appendix~\ref{app:complement}) and the single-epoch runs on 300 items from other generators (OOD; Appendix~\ref{app:single}). Columns as in Table~\ref{tab:perrun_other}.}
\label{tab:perrun_second}
\end{table*}

\subsection{Learning-rate extension}
\label{app:lrext}

Six further constant-LR runs on the 20k pool extend the learning-rate range of \S\ref{sec:jitter-lr}: $\eta = 5\times10^{-6}$ for each family, $3\times10^{-5}$ for OLMo and $6\times10^{-5}$ for Qwen and Llama.
They follow the setup of Appendix~\ref{app:setup} with seed 3 and are not among the 26 runs of Table~\ref{tab:runs}.
Table~\ref{tab:lrext} lists them; Table~\ref{tab:lrslopes} gives the local slopes over 30 constant-LR runs on the 20k pool (the 15 of Table~\ref{tab:runs}, these six and the nine fresh-seed runs of Appendix~\ref{app:seeds}).
These are exploratory analyses; intervals are 95\% item-bootstrap intervals with the runs fixed.

\paragraph{Monotone rise.}
In every family, the mean $\tau^2_{\mathrm{eff}}$ at each learning rate is larger than at the next lower rate, and every run at a higher rate has a larger $\tau^2_{\mathrm{eff}}$ than every run at the next lower rate.
The rise appears in all item-bootstrap replicates at every step except Llama's last ($3\times10^{-5}$ to $6\times10^{-5}$: 92.7\% of replicates; slope interval includes 0).
The line-based nugget share rises as well: 0.354--0.653 at $2\times10^{-6}$ (Table~\ref{tab:perrun}), 0.797--0.883 at $5\times10^{-6}$ and 0.951--1.035 at $3\times10^{-5}$ and $6\times10^{-5}$.

\paragraph{Concave shape.}
The local log-log slope falls with the learning rate in every family (Table~\ref{tab:lrslopes}).
A common slope with family intercepts (least squares of $\log\tau^2_{\mathrm{eff}}$ on $\log\eta$) is 1.088 [1.012, 1.306] over the 30 runs; resampling runs within each family and learning rate with two or more runs as well gives [0.970, 1.334], and leaving out one run at a time gives 1.044--1.183.
On the 24 main and fresh-seed runs (the 15 of Table~\ref{tab:runs} and the nine fresh seeds; $2\times10^{-6}$, $10^{-5}$ and $3\times10^{-5}$), the same fit gives 1.366 [1.264, 1.672].
Over the 30 runs, its mean residuals are negative at the lowest and the highest rate of every family and positive at $5\times10^{-6}$ and $10^{-5}$, so a single slope does not describe the shape and its value depends on the range of $\eta$; we report it only as a summary.

\paragraph{SSF on these runs.}
$F_{\mathrm{SSF}}$ is 2.387--5.211, SSF beats the best of the online baselines WK-F, LCB2F and BBH-L in all six runs (SSF/best 1.049--1.168, every interval above 1), and its 90\% PIT coverage is 0.896--0.900.
GLMM-AR1 was fitted only to the OLMo $3\times10^{-5}$ run, as the 1B partner of a 7B run: SSF/GLMM-AR1 is 1.012 there (Table~\ref{tab:7b}).

\begin{table*}[t]
\centering
\footnotesize
\begin{tabular}{llrrrlr}
\toprule
Family & $\eta$ & $s$ & $\tau^2_{\mathrm{eff}}$ & $F_{\mathrm{SSF}}$ & SSF/best (best) & PIT90 \\
\midrule
OLMo & $5\times10^{-6}$ & 0.804 & 0.1005 [0.0779, 0.1271] & 5.211 & 1.049 [1.018, 1.075] (WK-F) & 0.900 \\
OLMo & $3\times10^{-5}$ & 0.951 & 0.4340 [0.3807, 0.4850] & 3.087 & 1.143 [1.115, 1.171] (WK-F) & 0.899 \\
Qwen & $5\times10^{-6}$ & 0.883 & 0.1741 [0.1443, 0.2062] & 4.182 & 1.081 [1.062, 1.100] (BBH-L) & 0.898 \\
Qwen & $6\times10^{-5}$ & 1.035 & 0.6929 [0.6379, 0.7535] & 2.387 & 1.168 [1.147, 1.191] (WK-F) & 0.896 \\
Llama & $5\times10^{-6}$ & 0.797 & 0.1921 [0.1603, 0.2245] & 3.876 & 1.090 [1.071, 1.115] (WK-F) & 0.899 \\
Llama & $6\times10^{-5}$ & 0.961 & 0.5180 [0.4599, 0.5730] & 2.942 & 1.118 [1.092, 1.141] (WK-F) & 0.900 \\
\bottomrule
\end{tabular}
\caption{The six further constant-LR runs of the learning-rate analysis (20k pool, seed 3). $s$: line-based nugget share; $\tau^2_{\mathrm{eff}}$: effective jitter variance with 95\% item-bootstrap interval; $F_{\mathrm{SSF}}$: sample-equivalent factor of SSF against the plain estimate; SSF/best: ratio of SSF's factor to that of the best online baseline among WK-F, LCB2F and BBH-L in that run ($>1$: SSF more accurate); PIT90 as in Table~\ref{tab:perrun}.}
\label{tab:lrext}
\end{table*}

\begin{table*}[t]
\centering
\footnotesize
\begin{tabular}{lccc}
\toprule
Step in $\eta$ & OLMo & Qwen & Llama \\
\midrule
$2\times10^{-6} \to 5\times10^{-6}$ & 2.00 [1.44, 2.93] & 1.98 [1.66, 2.36] & 1.93 [1.49, 2.53] \\
$5\times10^{-6} \to 10^{-5}$ & 1.20 [0.87, 1.53] & 0.97 [0.75, 1.19] & 0.80 [0.58, 1.03] \\
$10^{-5} \to 3\times10^{-5}$ & 0.57 [0.48, 0.69] & 0.49 [0.40, 0.58] & 0.30 [0.21, 0.42] \\
$3\times10^{-5} \to 6\times10^{-5}$ & -- & 0.24 [0.10, 0.39] & 0.15 [$-$0.06, 0.33] \\
\bottomrule
\end{tabular}
\caption{Local log-log slope of $\tau^2_{\mathrm{eff}}$ between adjacent learning rates over 30 constant-LR runs on the 20k pool (the value at each rate is the mean over its one to five runs; 95\% item-bootstrap intervals).}
\label{tab:lrslopes}
\end{table*}

\section{Robustness and Attribution of SSF's Edge}
\label{app:robust}

This appendix asks where SSF's accuracy edge comes from (\S\ref{app:edge}), where it differs from GLMM-AR1 (\S\ref{app:complement}), how much it depends on the dense start checkpoint (\S\ref{app:startbudget}), how its intervals change when subsample seeds and runs are resampled too (\S\ref{app:boot}), and how it does on runs with fresh seeds (\S\ref{app:seeds}).
Unless stated otherwise, the protocol is that of \S\ref{sec:protocol}: 26 runs, 4 subsample seeds, pass@1, and 95\% item-bootstrap intervals with $B = 300$.

\subsection{What drives the edge}
\label{app:edge}

SSF differs from the standard GLMM-AR1 in its per-checkpoint jitter $\tau_t$, its per-checkpoint tilt $b_t$ and its nonparametric item prior (\S\ref{sec:ssf}); it also reports a posterior mean, where GLMM-AR1 reports a plug-in prediction.
We test the jitter and the posterior mean from both sides: we remove the variation of $\tau_t$ from SSF, and we add a posterior mean or a per-checkpoint nugget variance to GLMM-AR1 (Appendix~\ref{app:comparators}).
We also remove SSF's tilt and its nonparametric prior.
Table~\ref{tab:edge} collects the results.

\begin{table*}[t]
\centering
\footnotesize
\begin{tabular}{lccc}
\hline
Method & $F$ [95\%] & SSF/method [95\%] & SSF ahead \\
\hline
\multicolumn{4}{l}{\emph{All 26 runs, 4 subsample seeds}} \\
SSF & 3.863 [3.746, 3.999] & -- & -- \\
SSF-T0 (no jitter) & 3.702 [3.586, 3.840] & 1.044 [1.040, 1.047] & 25/26 \\
SSF-T1 (one shared $\tau$) & 3.854 [3.734, 3.993] & 1.002 [1.001, 1.003] & 11/26 \\
GLMM-AR1 (plug-in) & 3.795 [3.670, 3.950] & 1.018 [1.012, 1.024] & 26/26 \\
GLMM-AR1-PM & 3.620 [3.506, 3.755] & 1.067 [1.058, 1.077] & 26/26 \\
SSF-noTilt ($b_t = 1$) & 3.830 [3.712, 3.971] & 1.009 [1.006, 1.013] & 25/26 \\
SSF-normal (normal prior) & 3.866 [3.749, 4.001] & 0.999 [0.998, 1.000] & 7/26 \\
SSF-noTilt-normal & 3.837 [3.718, 3.983] & 1.007 [1.003, 1.011] & 24/26 \\
\hline
\multicolumn{4}{l}{\emph{Subsample seed 0, 24 runs (2 degenerate fits excluded)}} \\
SSF & 3.735 [3.614, 3.862] & -- & -- \\
GLMM-AR1 (plug-in) & 3.672 [3.534, 3.804] & 1.017 [1.011, 1.024] & 22/24 \\
GLMM-AR1-TV & 3.652 [3.513, 3.787] & 1.023 [1.017, 1.029] & 23/24 \\
GLMM-AR1-TV, posterior mean & 3.503 [3.382, 3.632] & 1.066 [1.057, 1.077] & 24/24 \\
\hline
\end{tabular}
\caption{Where SSF's edge comes from. $F$: sample-equivalent factor over the plain 4-sample estimate. SSF ahead: runs in which SSF/method $> 1$. PM: approximate posterior mean from glmmTMB's standard errors. TV: a separate cell-noise variance at every checkpoint. SSF-normal: the prior of $x_{i0}$ is a normal on the same grid, fitted by moments, instead of the nonparametric estimate. The lower block uses one subsample seed and leaves out runs 3 and 24 (see text).}
\label{tab:edge}
\end{table*}

\paragraph{Jitter matters; its variation matters under cosine decay.}
Fixing the jitter at a floor (SSF-T0) costs 1.044.
A single learned jitter shared by all scored checkpoints (SSF-T1) recovers most of this: SSF-T1/SSF-T0 is 1.041 [1.038, 1.044], above 1 in 25 of 26 runs.
The per-checkpoint variation of $\tau_t$ adds 1.0024 [1.0014, 1.0034] overall.
It is neutral under a constant rate (0.9999 [0.9987, 1.0013], 20 runs) and helps under cosine decay (1.0108 [1.0092, 1.0125], 5 of 6 runs), where the schedule makes the jitter non-stationary.
The cosine gain rests on the three small-pool cosine runs (Appendix~\ref{app:ablations}), so we do not claim it in general.
A shared-jitter SSF still exceeds GLMM-AR1 in all 26 runs (SSF-T1/GLMM-AR1 1.016 [1.010, 1.021]).
So does the simplest variant with a tilt, one shared jitter and a normal item prior (SSF-T1-normal, $F = 3.857$ [3.737, 3.996]): it beats GLMM-AR1 in all 26 runs (1.016 [1.011, 1.022]) and SSF-T0 by 1.042 [1.039, 1.045] (25 of 26 runs).
So most of the edge over GLMM-AR1 remains with a single shared jitter; the per-checkpoint variation of $\tau_t$ adds a smaller part.
SSF-T1-normal is thus a lighter default that suffices for a constant-rate run, and its posterior also allocates samples as well as SSF's (Appendix~\ref{app:adaptive}); the per-checkpoint $\tau_t$ is what Section~\ref{sec:instrument} reads.

\paragraph{The tilt matters; the prior's shape does not.}
Fixing the tilt at $b_t = 1$ (SSF-noTilt) costs 1.009 [1.006, 1.013], above 1 in 25 of 26 runs.
This is 0.49 [0.37, 0.63] of SSF's edge over GLMM-AR1; SSF-noTilt still leads GLMM-AR1 by 1.009 [1.005, 1.013], in all 26 runs.
The shape of SSF's item prior hardly matters: with a normal prior (SSF-normal), SSF/SSF-normal is 0.999 [0.998, 1.000], the normal prior marginally ahead in 19 of 26 runs.
Without the tilt the normal prior is again marginally ahead (SSF-noTilt/SSF-noTilt-normal 0.998 [0.997, 0.999]).
The 90\% PIT coverage of all three variants is 0.90--0.91.
So SSF's edge comes from its jitter and its tilt, not from the shape of its item prior.

\paragraph{A posterior mean does not close the gap.}
Replacing GLMM-AR1's plug-in prediction by its approximate posterior mean lowers its accuracy: GLMM-AR1-PM/GLMM-AR1 is 0.954 [0.946, 0.960], and the posterior mean is better in none of the 26 runs.
SSF's lead over GLMM-AR1-PM is 1.067 (1.060 under a constant rate, 1.092 under cosine decay).
The standard errors behind GLMM-AR1-PM are a Laplace/\texttt{sdreport} approximation, so this result shows only that switching GLMM-AR1 to this posterior mean does not close the gap.
It does not show that SSF's own posterior mean is the source of its edge.

\paragraph{A per-checkpoint nugget does not help GLMM-AR1.}
GLMM-AR1-TV needs the non-default warm start of Appendix~\ref{app:comparators}.
In two runs on subsample seed 0 (runs 3 and 24) its fits reach degenerate optima, with an AR(1) item standard deviation below 0.01 and a nugget standard deviation above 2.5.
Without these two runs, GLMM-AR1-TV/GLMM-AR1 is 0.995 [0.992, 0.997] (above 1 in 6 of 24 runs): GLMM-AR1-TV is slightly less accurate.
SSF stays ahead of GLMM-AR1-TV by 1.023 [1.017, 1.029] (23 of 24 runs), further than it is ahead of GLMM-AR1 on the same runs (1.017).
With the two runs included, SSF/GLMM-AR1-TV is 1.037 on seed 0; computed on all 4 seeds it is 1.047 (1.103 for OLMo-2).
These larger ratios come from degenerate optima in short histories; they do not measure SSF's edge.

\paragraph{The nugget path of GLMM-AR1-TV.}
On subsample seed 0, the per-checkpoint nugget standard deviation of GLMM-AR1-TV's final fit has a rank correlation with SSF's final $\tau_t$ of 0.667 on average over the 26 runs (range 0.225--0.923).
Its path also falls under cosine decay, but it often collapses to zero: in all six cosine runs it is 0.00 (to two decimals) at each of the last five checkpoints, and 14 of the 20 constant-rate runs have at least one checkpoint at 0.00.
The mean over the last five checkpoints divided by the mean over the first five scored ones is 0.000 for GLMM-AR1-TV (median over the cosine runs; range 0.000--0.002) against 0.367 for SSF.
Under a constant rate the two medians are 1.131 and 1.215.
GLMM-AR1-TV is also slower than SSF in our runs (median 529.8\,s against 295.5\,s per run and seed), measured on a shared machine, not under the equal conditions of the benchmark in \S\ref{sec:cost}.

\subsection{Where SSF and GLMM-AR1 differ}
\label{app:complement}

SSF and GLMM-AR1 make different errors.
To see where, we split cells by how much their pass rate moves from the previous scored checkpoint ($|\Delta p| \le 0.15$ or $> 0.15$).
If the move is measured on the same samples that score the error, a cell whose truth happens to be noisy is more likely to land among the jumps, so the split itself selects on the error: with $p = 0.5$ at both checkpoints, two 32-sample reads differ by more than 0.15 with probability 0.260.
We therefore cross-fit: in each cell the held-out samples are split at random into two halves (14 and 14, or 6 and 6); cells are grouped on one half, $|\hat p^{A}_{t} - \hat p^{A}_{t-1}|$ (at $t = 1$ the start column), and the error is scored on the other half with its own unbiased variance removed, so neither the methods nor the grouping see the scoring samples; the halves then swap, and we average over 20 random splits (the spread across splits is below 0.001).
Table~\ref{tab:complement} gives the ratio SSF/GLMM-AR1 within each group, summed over cells and pooled over 4 subsample seeds; the ungrouped ratios are unchanged (math, 14 runs: 1.012).

\begin{table}[t]
\centering
\footnotesize
\setlength{\tabcolsep}{3pt}
\resizebox{\columnwidth}{!}{%
\begin{tabular}{@{}lccc@{}}
\toprule
 & $|\Delta p| \le 0.15$ & $|\Delta p| > 0.15$ & share \\
\midrule
Math, 14 runs & 1.000 [0.998, 1.004] & 1.018 [1.015, 1.022] & 66\% \\
Math, 3 runs & 1.006 [1.000, 1.013] & 1.019 [1.011, 1.028] & 64\% \\
Code, 3 runs & 0.983 [0.978, 0.989] & 1.004 [0.995, 1.012] & 35\% \\
\bottomrule
\end{tabular}}
\caption{SSF/GLMM-AR1 ($>1$ favours SSF) on cells that change little or much between adjacent scored checkpoints, grouped on one half of the held-out samples and scored on the other (cross-fitted, 20 splits; 95\% item-bootstrap intervals). Share: SSF's error on the cells with $|\Delta p| > 0.15$ as a fraction of its total. Math, 14 runs: the runs of the held-out evaluation below; math, 3 runs: the three main-pool constant-rate runs among the other 12; code, 3 runs: the code-SFT runs of Appendix~\ref{app:code}.}
\label{tab:complement}
\end{table}

\paragraph{SSF's edge lies in the jumps.}
On cells that jump, SSF is 1.8--1.9\% more accurate than GLMM-AR1 (above 1 in 12 of the 14 math runs); on cells that change little the two are level.
With a stricter threshold of 0.25, grouped against the full held-out set of the previous checkpoint, SSF's lead on jumps is 1.040 [1.036, 1.044] (14 runs) and 1.033 [1.022, 1.044] (3 runs), and stable cells stay level (1.000 [0.997, 1.003]).
On code, the two are level on jumps (1.004 [0.995, 1.012]) and GLMM-AR1 is ahead on stable cells (0.983 [0.978, 0.989]), which carry 65\% of SSF's error there against 34\% in math; this matches GLMM-AR1's lead on code (0.987, Appendix~\ref{app:code}).
SSF is relatively stronger on jumps than on stable cells in every group and variant we tried.

\paragraph{Starting from the base model.}
The step from the base model to the first SFT checkpoint is the largest jump of a run.
To test it, we start tracking at the base model (step 0, 4 samples per item) instead of the dense step-125 checkpoint, give step 125 the usual 4 samples, and score steps 250--2500 as before.
GLMM-AR1 is refit at each checkpoint from its warm start and from a cold start, and the better fit is kept; at the usual start this gives SSF/GLMM-AR1 1.018 [1.011, 1.023].
We pool 25 of the 26 runs. In the other, a Llama-3.2-1B cosine run, EM was still improving at its 300-iteration limit in one fit (one checkpoint of one subsample seed); with a higher limit it converges after 517 iterations, and SSF leads in this run too, by 1.109 [1.094, 1.126] with step 125 included.
From the base model SSF leads by 1.032 [1.028, 1.036] on the same checkpoints, by 1.045 [1.041, 1.048] with step 125 included (above 1 in all 25 runs, with intervals excluding 1 in 25 against 16 at the usual start), and by 1.189 [1.156, 1.221] on step 125 alone.
The lead is largest for Llama-3.2-1B (1.045--1.109 with step 125, including the run above) and smallest for Qwen2.5-1.5B (1.011--1.038).
GLMM-AR1's single AR(1) process does not absorb the jump from the base model.
Adding an item-level random jump at the first SFT checkpoint narrows the gap to 1.032 [1.028, 1.037] (above 1 in all 25 runs, intervals excluding 1 in 24); SSF needs no change.

\paragraph{Variants of SSF.}
Three changes to SSF target the stable cells: a second, slower jitter scale; empirical-Bayes shrinkage of $\tau_t$ and $b_t$ across checkpoints; and a mean-reverting (Ornstein--Uhlenbeck) term added to the item walk.
Against GLMM-AR1 on code, the second and third reach 0.989 and 0.987, against 0.987 for SSF itself: the code gap persists under these changes.
The first is worse than SSF on 12 math runs (SSF/variant 1.004), the second changes SSF by under 0.1\%, and the third is 7--15 times slower.
SSF is used unchanged.

\paragraph{Combining the two.}
Three combinations of SSF and GLMM-AR1 were screened on 12 of the 26 math runs and the 3 code runs: an equal-weight average of the two predicted rates, weights updated from each method's past predictive score, and a gate that picks one method per cell.
Only the equal average beat GLMM-AR1 in both domains, and only it was scored, once, on the remaining 14 math runs.
There it is level with SSF (1.000 [0.997, 1.003]; ahead of SSF in 8 of 14 runs) and beats GLMM-AR1 in all 14 runs (1.012 [1.009, 1.015]).
On code, where GLMM-AR1 leads SSF, it is level with GLMM-AR1 (1.002 [0.999, 1.005]), but it needs both fits, about 4.4 times SSF's run time.
So the average adds little where SSF leads and mainly helps on the code runs, where GLMM-AR1 is ahead.
A combination that adapts to the share of stable cells is left for future work.

\subsection{Start-checkpoint budget}
\label{app:startbudget}

All methods see the start checkpoint $t = 0$ with 64 samples per item.
These are 0.457 of each item's estimation samples ($64$ of $64 + 19 \times 4 = 140$).
To measure how much SSF's results depend on this dense start, we thin the start column to $m_0 = 4$, 16 or 32 samples per item by nested hypergeometric draws and rescore all online methods with the same held-out targets.
Table~\ref{tab:startbudget} gives the results.

\begin{table*}[t]
\centering
\footnotesize
\begin{tabular}{rccccc}
\hline
$m_0$ & Start share & $F_{\mathrm{SSF}}$ [95\%] & SSF/best [95\%] & PIT90 & $W_{\mathrm{SSF}}$ ($W_{\mathrm{WK\text{-}F}}$) \\
\hline
4 & 0.050 & 3.353 [3.272, 3.449] & 1.073 [1.064, 1.080] & 0.896--0.903 & 3.185 (2.946) \\
16 & 0.174 & 3.620 [3.522, 3.736] & 1.077 [1.069, 1.085] & 0.896--0.903 & 2.990 (2.737) \\
32 & 0.296 & 3.759 [3.653, 3.887] & 1.085 [1.075, 1.095] & 0.896--0.903 & 2.645 (2.408) \\
64 & 0.457 & 3.863 [3.746, 3.999] & 1.094 [1.084, 1.105] & 0.896--0.904 & 2.097 (1.902) \\
\hline
\end{tabular}
\caption{SSF with $m_0$ start samples per item (26 runs, 4 seeds). Start share: fraction of each item's estimation samples in the start column. Best: the most accurate of WK-F, LCB2F and BBH-L in each run at that $m_0$; SSF/best $> 1$ in all 26 runs at every $m_0$. PIT90: range of SSF's 90\% coverage over runs. $W$: whole-budget factor, counting the start column (below); WK-F has the highest $W$ of these three baselines at every $m_0$; GLMM-AR1, fitted on subsample seed 0 at $m_0 = 4$ and 64, is reported below.}
\label{tab:startbudget}
\end{table*}

SSF's lead does not depend on the dense start.
With 4 start samples per item, SSF still beats the best of WK-F, LCB2F and BBH-L in all 26 runs (1.073$\times$) and stays calibrated.
Against GLMM-AR1, fitted on subsample seed 0 only, SSF/GLMM-AR1 is 1.017 [1.013, 1.020] at $m_0 = 4$ and 1.019 [1.013, 1.025] at $m_0 = 64$; SSF is ahead in 25 of 26 runs at $m_0 = 4$ (the exception is run 9, 0.9988) and in 24 of 26 at $m_0 = 64$ (the exceptions are runs 14 and 16).
What scales with the start is the absolute factor: $F_{\mathrm{SSF}}$ at $m_0 = 4$ is 0.868 [0.859, 0.876] of its value at $m_0 = 64$, lower in all 26 runs (per-run range 0.660--0.954).
SSF's pass@4 factor (a ratio of mean squared errors, App.~\ref{app:setup-protocol}) falls from 7.504 to 6.001 [5.862, 6.138].
The factor $F = 3.86$ of the main text is the value for a 64-sample start checkpoint, as in all main runs.

\paragraph{The whole budget.}
$F$ counts the samples of the scored checkpoints.
Counting the start column as well, a plain estimate with SSF's error needs $19 \times 4F$ samples per item, and SSF uses $m_0 + 19 \times 4$; the ratio is the whole-budget factor.
Of the start budgets tested (4, 16, 32 and 64 samples), it is highest with the 4-sample start: SSF is then as accurate as the plain estimate from 3.185 times as many samples (80 against 255 per item), ahead of WK-F (2.946), BBH-L (2.926) and LCB2F (2.644); on subsample seed 0, SSF has 3.179 and GLMM-AR1 at its best fit 3.126.
The start column is not an SSF-specific cost: GLMM-0, GLMM-AR1, WK-F, BBH-L and LCB2F all read it.
In generated tokens, a start-checkpoint sample is 1.099 times as long as a scored one on average (0.979--1.41 over runs), and the token version of SSF's factor at $m_0 = 4$ is 3.170.
With the 64-sample start of the main runs, the whole-budget factor is 2.097 (2.009 in tokens), ahead of WK-F (1.902), BBH-L (1.733) and LCB2F (1.659); on subsample seed 0, SSF has 2.094 and GLMM-AR1 at its best fit 2.055.
At equal per-cell budgets from 2 to 8 samples, with the 64- or the 4-sample start, uniform SSF beats the best of WK-F, BBH-L and LCB2F in all 26 runs (1.078--1.107 with the 64-sample start, 1.046 and 1.072 at 2 and 4 samples with the 4-sample start); adaptive allocation (Appendix~\ref{app:adaptive}) adds to this.

\subsection{Joint bootstrap}
\label{app:boot}

The main intervals resample items only and average over the 4 subsample seeds.
Here we draw $B = 2000$ replicates and add two more sources of variation.
Items are drawn as in the main protocol; the first 300 of the 2000 item draws are the main ones.
For ``+ seed'', each run also draws its 4 subsample seeds with replacement, with the same draw for every method.
For ``+ run'', each replicate also draws the 26 runs with replacement before pooling.
``Run only'' resamples only the 26 per-run point estimates.
Table~\ref{tab:boot} gives the pooled intervals.

\begin{table*}[t]
\centering
\footnotesize
\begin{tabular}{lcccc}
\hline
 & Item & + seed & + seed + run & Run only \\
\hline
$F_{\mathrm{SSF}}$ & [3.740, 3.994] & [3.737, 3.997] & [3.374, 4.491] & [3.398, 4.447] \\
SSF/best & [1.084, 1.105] & [1.083, 1.105] & [1.076, 1.113] & [1.079, 1.109] \\
SSF/SSF-T0 & [1.040, 1.047] & [1.040, 1.047] & [1.029, 1.058] & [1.031, 1.058] \\
SSF/GLMM-AR1 & [1.012, 1.024] & [1.012, 1.024] & [1.009, 1.027] & [1.013, 1.023] \\
\hline
\end{tabular}
\caption{Pooled 95\% intervals under four bootstrap schemes ($B = 2000$). Point estimates: $F_{\mathrm{SSF}} = 3.863$, SSF/best 1.094, SSF/SSF-T0 1.044, SSF/GLMM-AR1 1.018.}
\label{tab:boot}
\end{table*}

Resampling the subsample seeds moves the pooled interval endpoints by at most 0.003 (Table~\ref{tab:boot}).
It widens the per-run intervals by about 14--30\%: the median per-run width grows from 0.4529 to 0.5161 for $F_{\mathrm{SSF}}$, from 0.0546 to 0.0632 for SSF/best, from 0.0235 to 0.0285 for SSF/SSF-T0 and from 0.0241 to 0.0314 for SSF/GLMM-AR1.
Per run, SSF/GLMM-AR1 exceeds 1 in all 26 runs (Appendix~\ref{app:perrun}); its interval lies above 1 in 17 of 26 runs with items only and in 14 of 26 once seeds are resampled.
For SSF/SSF-T0 the count goes from 21 to 20 of 26.
For SSF/best it stays at 26 of 26, but the smallest per-run lower bound is 1.0004, so the margin is thin in at least one run.
Adding run-level resampling gives SSF/GLMM-AR1 1.018 [1.009, 1.027].
This interval describes these 26 runs, resampled; it is not an interval for new runs.

\subsection{Runs with fresh seeds}
\label{app:seeds}

To evaluate SSF on runs that played no part in choosing its constants, we trained nine runs.
Each repeats a constant-LR main-pool configuration of the learning-rate group with a new data-order seed: seeds 5 and 6 at $\eta = 10^{-5}$ and seed 5 at $\eta = 2\times10^{-6}$, for each of the three families.
We scored them with the unchanged code and protocol of \S\ref{sec:protocol} and every comparator of Table~\ref{tab:main_full}.
Pooled over the nine runs, SSF/GLMM-AR1 is 1.009 [1.003, 1.015], and its point estimate is above 1 in all nine runs.
Per run, it is 1.006--1.013 at $\eta = 10^{-5}$, with the interval above 1 in four of the six, and 1.003--1.015 at $\eta = 2\times10^{-6}$, where the nugget share is lower (see below) and every interval includes 1 (for example 1.003 [0.990, 1.018] for Llama).
Against the best of WK-F, LCB2F and BBH-L, SSF/best is 1.072 [1.058, 1.084] pooled and 1.022--1.102 per run, with the interval above 1 in 8 of 9 runs (OLMo at $2\times10^{-6}$: 1.040 [0.988, 1.086]).
SSF is more accurate than each published online tracker in all nine runs (pooled SSF/FAQ-pred 1.917 [1.880, 1.955], SSF/MoPPS (decay 1.0) 2.022 [1.912, 2.106], SSF/KGPS-pub-lr 2.025 [1.943, 2.120]).
Its 90\% PIT coverage is 0.896--0.903, and SSF/SSF-T0 is 1.032 [1.027, 1.036].
The jitter readout replicates: at $\eta = 10^{-5}$ the line-based nugget share is 0.934--1.013 across these six runs, against 0.382--0.514 at $2\times10^{-6}$, matching the learning-rate dependence of \S\ref{sec:jitter}.
These runs share configurations with runs used in development, so they test new seeds, not new settings.

Six further runs repeat the 5k-pool, cosine-decay configuration of the main runs (seeds 5 and 6 for each family; trained after SSF's constants were fixed) and are scored the same way, with GLMM-AR1 at its best fit.
SSF/GLMM-AR1 is 1.029 [1.022, 1.037] pooled and 1.026--1.031 per run, with every interval above 1; SSF/best of WK-F, LCB2F and BBH-L is 1.072 [1.059, 1.085], and SSF/SSF-T0 is 1.037 [1.032, 1.042].
Against the published online trackers, SSF/FAQ-pred is 1.910 [1.866, 1.954], SSF/MoPPS (decay 1.0) 2.465 [2.322, 2.590] and SSF/KGPS-pub-lr 2.267 [2.168, 2.398].
Table~\ref{tab:main} pools these six runs with the three main 5k-pool cosine runs in its 5k+cos. column (nine runs, SSF/GLMM-AR1 1.034).
Like the nine runs above, they test new seeds of a development configuration, not a new setting.

\section{Additional Analyses}
\label{app:analyses}

This appendix collects analyses that support the main text.
Tracking results (\S\ref{app:ablations}, \S\ref{app:largek}) use the protocol of \S\ref{sec:protocol} with 95\% item-bootstrap intervals.
Practice and mechanism analyses (\S\ref{app:practice}, \S\ref{app:mechanism}, \S\ref{app:dense}) use 90\% intervals unless stated otherwise.

\subsection{Ablations of SSF}
\label{app:ablations}

Table~\ref{tab:ablations} removes one part of SSF at a time and compares it with five further baselines.
Removing the jitter or the walk lowers accuracy.

\paragraph{Jitter.}
Fixing $\tau_t$ at a floor of 0.01 (SSF-T0) lowers the factor from 3.863 to 3.702.
SSF gains 1.044 [1.040, 1.047] over SSF-T0, and is ahead in 25 of 26 runs (per-run range 0.9988--1.1275).
The gain differs by family: 1.026 [1.022, 1.029] for OLMo-2, 1.049 [1.045, 1.053] for Qwen2.5 and 1.055 [1.048, 1.062] for Llama-3.2.
OLMo-2, with the smallest gain, also has the lowest $\tau^2_{\mathrm{eff}}$ at constant $\eta = 10^{-5}$ (0.219, against 0.333 for Qwen2.5 and 0.327 for Llama-3.2; 20k-pool main runs).
A single learned jitter shared by all scored checkpoints (SSF-T1) recovers most of the gain: it reaches 3.854 [3.734, 3.993], and SSF-T1/SSF-T0 is 1.041 [1.038, 1.044] (25 of 26 runs).
SSF/SSF-T1 is 1.0024 [1.0014, 1.0034] (above 1 in 11 of 26 runs): 0.9999 [0.9987, 1.0013] under a constant rate, where one shared jitter suffices, and 1.0108 [1.0092, 1.0125] under cosine decay.
The cosine gain comes from the three small-pool cosine runs (1.0230, 1.0101 and 1.0282 for Llama-3.2, OLMo-2 and Qwen2.5; runs 26, 18 and 22); the main-pool cosine runs give 1.0020, 0.9984 and 1.0032.
So the per-checkpoint variation of $\tau_t$ helps accuracy only where the schedule makes jitter non-stationary, and the evidence for that rests on three runs.
In 16 of the 104 run-seeds the shared jitter ends at the floor 0.01 (13 in four of the five runs at $\eta = 2\times10^{-6}$, and three cosine run-seeds).
SSF-T1's 90\% PIT coverage lies between 0.8945 and 0.9071.

\paragraph{Walk.}
Setting $q = 0$ costs SSF 1.060 [1.052, 1.069] and the offline smoother SS 1.112 [1.100, 1.124].
The persistent walk carries information that both estimators use.

\paragraph{Lift and tilt.}
Adding the online lift to the walk-only filter (WK-F+L) raises its factor from 3.504 to 3.612.
SSF still gains 1.069 [1.063, 1.075] over WK-F+L, in all 26 runs.
WK-F+L applies the lift after filtering and has no tilt or jitter, so this gap reflects the tilt, the jitter and the joint fit together; we do not split it further.

\paragraph{History pooling.}
Pooling earlier counts with a beta-binomial prior and no lift (BBH) reaches 2.691.
SSF gains 1.435 [1.387, 1.482] over it in all 26 runs.
A MoPPS-style discounted Beta--Bernoulli filter (EXPF) and a KGPS-style Kalman filter on a Gaussian logit state (KG-F, look-ahead noise variance) trail SSF by 1.463 [1.426, 1.503] and 2.202 [2.123, 2.298].
Offline, SS gains 1.365 [1.331, 1.399] over the two-sided beta-binomial BBH-S, in all 26 runs.

\begin{table*}[t]
\centering
\footnotesize
\begin{tabular}{llcc}
\hline
Variant & What changes & $F$ [95\%] & SSF (or SS) / variant [95\%] \\
\hline
\multicolumn{4}{l}{\emph{Online}} \\
SSF & full model & 3.863 [3.746, 3.999] & -- \\
SSF-T0 & jitter fixed at $\tau_t = 0.01$ & 3.702 [3.586, 3.840] & 1.044 [1.040, 1.047] \\
SSF-T1 & one shared $\tau$ for all checkpoints & 3.854 [3.734, 3.993] & 1.002 [1.001, 1.003] \\
SSF0 & no walk ($q = 0$) & 3.645 [3.515, 3.790] & 1.060 [1.052, 1.069] \\
WK-F+L & walk + online lift; no tilt, no jitter & 3.612 [3.498, 3.755] & 1.069 [1.063, 1.075] \\
BBH & history-pooled beta-binomial, no lift & 2.691 [2.545, 2.865] & 1.435 [1.387, 1.482] \\
EXPF & discounted Beta--Bernoulli (MoPPS-style) & -- & 1.463 [1.426, 1.503] \\
KG-F & Kalman filter, Gaussian logit state (KGPS-style) & -- & 2.202 [2.123, 2.298] \\
\hline
\multicolumn{4}{l}{\emph{Offline (uses future checkpoints)}} \\
SS & offline smoother, full model & 5.093 [4.919, 5.311] & -- \\
SS0 & SS with no walk ($q = 0$) & 4.580 [4.401, 4.798] & 1.112 [1.100, 1.124] \\
BBH-S & two-sided history beta-binomial & 3.730 [3.547, 3.949] & 1.365 [1.331, 1.399] \\
\hline
\end{tabular}
\caption{Ablations and further baselines, 26 runs, pass@1. $F$ is the sample-equivalent factor over the plain 4-sample estimate; the last column is SSF/variant for online rows and SS/variant for offline rows ($>1$: SSF or SS more accurate). -- : not reported. SSF/SSF-T0 is above 1 in 25 of 26 runs, SSF/SSF-T1 in 11 of 26; WK-F+L, BBH and BBH-S trail in all 26.}
\label{tab:ablations}
\end{table*}

\subsection{\texorpdfstring{Large $k$}{Large k}}
\label{app:largek}

In 12 runs, 300 items have 256 fresh samples each at steps 1250, 1875 and 2500 (Appendix~\ref{app:setup-eval}).
There we estimate the mean pass@16 and pass@64 over these items and compare them with the fresh samples (Table~\ref{tab:largek}).
We report the squared error of this mean in points$^2$, corrected for the noise of the reference and summed over the 12 runs.
The model-based estimators use 4 samples per cell.

SS has the lowest error of the 4-sample estimators at both $k$.
Online SSF is next; SS beats it by 10.30 [3.78, 18.11] at pass@16 and 16.79 [4.02, 33.00] at pass@64.
Both are far ahead of the per-checkpoint beta-binomial BB \citep{Kazdan:2025:passk} and of BBH-S.
With four samples per cell, SS has 1.531 times the pass@16 error of the plain estimate from 16 real samples (U16; U16 $-$ SS: $-$15.75 [$-$32.15, $-$3.30]), but only 45.43 points$^2$ against 314.33 for the per-checkpoint BB, and it also estimates pass@64, which U16 cannot.
Tracking thus closes most of the gap between BB and a fourfold sampling budget; where that budget is available, the extra real samples still give lower error.

\begin{table}[t]
\centering
\footnotesize
\resizebox{\columnwidth}{!}{%
\begin{tabular}{lcc}
\toprule
 & pass@16 & pass@64 \\
\midrule
\multicolumn{3}{l}{\emph{Summed squared error (points$^2$)}} \\
SS & 45.43 & 57.22 \\
SSF & 55.72 & 74.02 \\
BBH-S & 132.89 & 255.49 \\
BB & 314.33 & 917.19 \\
U16 (16 samples) & 29.68 & -- \\
\midrule
\multicolumn{3}{l}{\emph{Difference to SS [95\%]}} \\
SSF $-$ SS & 10.30 [3.78, 18.11] & 16.79 [4.02, 33.00] \\
BBH-S $-$ SS & 87.46 [35.22, 151.50] & 198.27 [66.80, 370.63] \\
BB $-$ SS & 268.90 [109.59, 495.49] & 859.97 [470.72, 1420.68] \\
U16 $-$ SS & $-$15.75 [$-$32.15, $-$3.30] & -- \\
\bottomrule
\end{tabular}}
\caption{Large-$k$ error of the item-mean pass@$k$ (300 items, steps 1250, 1875, 2500), summed over 12 runs. All estimators except U16 use 4 samples per cell. U16 cannot estimate pass@64.}
\label{tab:largek}
\end{table}

\subsection{Details of the practice analyses}
\label{app:practice}

Table~\ref{tab:practice} gives details behind \S\ref{sec:practice}, and Figure~\ref{fig:practice} shows three results of that section run by run.

\paragraph{Details of Figure~\ref{fig:practice}.}
Panel (a) estimates pass@16 without resampling, from the 16 observed samples per cell of 900 items in 20 runs with 20 checkpoints each. Its intervals use 300 item-bootstrap replicates; the mean holds the runs fixed.
Panel (b) uses strict grading and pairs among the last 10 checkpoints within each of the three benchmark slices; a pair is close if the runs' mean difference is at most 1 point (14 runs at $\eta = 10^{-5}$, 26 run pairs, 2741 close pairs). The null is the mean over 100 random splits of the samples, and the grey bars span 5--95\% of 1000 further splits ($p = 0.001$ in each family). Per-item verdicts flip $1.57\times$ $[1.53, 1.61]$ as often as under the null (90\% interval).
Panel (c) uses lenient grading, 6 runs and the same 300 items with 256 samples each. The mean pass@1 gains are $+1.39$ $[1.01, 1.77]$ (last 4) and $+1.86$ $[1.47, 2.26]$ (last 8) points, with 90\% item-bootstrap intervals.

\paragraph{Selection details.}
The seed groups are the constant-LR main-pool runs at $\eta = 10^{-5}$: five OLMo-2-1B and five Qwen2.5-1.5B runs (seeds 1, 2, 3, 5, 6) and four Llama-3.2-1B runs (seeds 1, 3, 5, 6); seeds 5 and 6 are the fresh-seed runs of Appendix~\ref{app:seeds}.
Every pair of runs in a family enters, cells with 32 samples are thinned to 16 by a hypergeometric draw, and the null splits the pooled samples of each cell at random across the runs.
Close-pair ranking flips are 0.554, 0.631 and 0.632 (OLMo, Qwen, Llama) against 0.484, 0.459 and 0.496 under the null, item verdicts flip 1.47$\times$, 1.60$\times$ and 1.64$\times$ as often, and the regret of using one seed's best step on another seed (points below that seed's own best) is 0.94, 1.43 and 1.12 points against 0.62, 0.55 and 0.59 (pooled 1.17 against 0.59).
Between seeds 5 and 6 alone the flip rate is 0.640 against 0.463 ($p = 0.001$) and the regret 1.03 against 0.42 points.
Every three-run subset of the five OLMo runs shows the flip excess ($p \le 0.025$); in three further OLMo runs from a separate batch whose scores sit about 2 points higher, not pooled here, it is 0.469 against 0.408 ($p = 0.045$).
Pooled, paired significance tests between seeds reject in 8.7\% of cases against 5.1\% under the null ($p = 0.001$), and the best checkpoint differs across seeds in 0.885 of cells against 0.788 ($p = 0.018$).
Paired tests reject more often between runs from different versions of our code (9.3\%) than between runs that share one (6.7\%), and between seeds 5 and 6 they are not inflated (4.4\% vs 4.7\%), although the close-pair flip rate is (0.640 against 0.463); the argmax excess comes mainly from Qwen (0.933 vs 0.680).
At $\eta = 2\times10^{-6}$ (eight runs) the flip excess is not detectable (0.487 vs 0.464, $p = 0.14$), item verdicts flip 1.14$\times$ [1.11, 1.17] as often as under the null, and the regret is 0.63 against 0.59 points.
Pooled results are similar under lenient grading and other thinning draws; the tests are not corrected for multiplicity.

\paragraph{Selection gains only at constant LR.}
We pick the checkpoint with the best score on one half of the items (16 samples) and score it on the other half.
In the eight constant $\eta = 10^{-5}$ main runs, the pick beats the final checkpoint by $+0.62$ [0.24, 1.09] points.
In the six cosine runs the gain is $+0.01$ [$-$0.17, 0.21], and picking from one sample hurts ($-$0.21 [$-$0.37, $-$0.04]).
This fits the learning-rate dependence: after decay, jitter is small and the last checkpoint is about as good as any.
We do not pool over all runs: in small-data runs the score declines late, so any argmax gains from early stopping, not from jitter.

\paragraph{Averaging removes more than jitter.}
Let $D_K$ be the gain of the weight average of the last $K$ checkpoints over the final one.
If averaging only removed independent jitter, $D_8/D_4$ would be $7/6$.
Over six constant-LR runs it is 1.34 [1.164, 1.603].
The point estimate says longer windows keep paying, but the lower bound sits just below $7/6$, so this ratio alone does not exclude pure jitter.
The change between the two averages (last 4 vs last 8), relative to the change between adjacent raw checkpoints, is 0.251 [0.212, 0.289], about four times the 0.0625 of pure jitter.
Together, and mainly through the churn ratio, they suggest a slow, wandering component on top of the jitter.

\paragraph{Weight averaging against a cooldown.}
The weight average of the last 8 checkpoints of a constant-LR run roughly matches the final checkpoint after a WSD cooldown ($+0.26$ $[-0.05, 0.58]$ points; the three main-pool runs that have a WSD branch, on the same 900 items).
Picking the best of the same 8 checkpoints on one half of the 900 items gains $+0.60$ $[0.26, 0.93]$ points on the other half over the mean of the 8.
The weight average beats the picked checkpoint on identical items.
Picking on the 600 items outside the 300-item set of the weight-average evaluation and scoring both on those 300 items (256 samples per item for the average, 16 or 32 for the checkpoints), it is ahead by $+1.06$ $[0.48, 1.64]$ points (90\% item-bootstrap interval over both item sets; strict grading $+0.82$ $[0.29, 1.47]$).
In a two-fold cross-fit over all 900 items (50 random splits, 32 samples per item for the average), it is ahead by $+0.93$ (90\% basic bootstrap interval [0.44, 1.08]) and in all six runs, and it stays ahead even of the best of the 8 chosen on the scoring half itself ($+0.59$, all six runs).

\paragraph{Weight averaging is not only jitter removal.}
We compare the weight average of the last 8 checkpoints with SSF's jitter-free level of the same checkpoints. A diagnostic statistic, which would be clearly positive if the average only recovered that level, is $+1.5\times10^{-5}$ $[-6.3\times10^{-5}, 8.6\times10^{-5}]$ (pass-rate units), positive in 2 of 6 runs.
In every run the weight average also scores above that jitter-free level.
In these six runs, weight averaging appears to raise the level of the model, not just cancel the jitter.

\paragraph{Recipe verdicts survive.}
Judging each recipe by its best checkpoint or by its final checkpoint gives the same winner in all 6 constant-versus-cosine pairs (0/6 flips); cosine wins every pair.
Among 27 within-family pairs, 3 flip, and all three are near-ties with gaps of at most 0.35 points.
Jitter matters for single checkpoints and single items, not for recipe-level conclusions with clear gaps.

\paragraph{Spreading the evaluation.}
We spend a fixed budget of $16 \times 900$ samples on the last $W$ checkpoints and measure the variance of the score across seeds.
We use 25 runs in 7 groups that share a training recipe and differ in seed.
Six groups hold 15 runs: the constant-LR main-pool runs at $10^{-5}$ (OLMo, Qwen, Llama) and $2\times10^{-6}$ (OLMo, Qwen) that have two or more seeds among the 26 runs, and the three OLMo runs from a separate batch.
Eight of the nine fresh-seed runs of Appendix~\ref{app:seeds} join these groups, and the ninth (Llama, $2\times10^{-6}$) forms a seventh group with run 14.
Spreading the budget lowers the estimated seed variance by about 30\%: $V(1)/V(4)$ is 1.42 [0.91, 2.01] (90\% intervals), and 1.54 [1.01, 2.18] on the 23 runs of those six groups.
Beyond $W = 2$ the variance is flat, so the exact window matters little: choosing $W$ per run adds nothing over $W = 4$ ($V(4)/\min_W V(W) = 1.01$ [1.00, 1.60]).

\begin{table}[t]
\centering
\footnotesize
\resizebox{\columnwidth}{!}{%
\begin{tabular}{lc}
\hline
Quantity & Value [90\%] \\
\hline
\multicolumn{2}{l}{\emph{Pick on item half A, score on half B (gain over final, points)}} \\
Constant $\eta = 10^{-5}$, 8 runs & $+0.62$ [0.24, 1.09] \\
Cosine, 6 runs & $+0.01$ [$-$0.17, 0.21] \\
Cosine, pick from 1 sample & $-0.21$ [$-$0.37, $-$0.04] \\
\hline
\multicolumn{2}{l}{\emph{Weight averaging, 6 constant-LR runs}} \\
$D_8/D_4$ (pure jitter: $7/6$) & 1.34 [1.164, 1.603] \\
Churn WA4 vs WA8 / adjacent (pure jitter: 0.0625) & 0.251 [0.212, 0.289] \\
\hline
\multicolumn{2}{l}{\emph{Seed variance $V(W)$ ($\times 10^{-6}$), 25 runs}} \\
$W = 1$ / 2 / 4 / 8 & 8.9 / 6.2 / 6.2 / 6.7 \\
$V(1)/V(4)$ & 1.42 [0.91, 2.01] \\
$V(4)/\min_W V(W)$ & 1.01 [1.00, 1.60] \\
\hline
\end{tabular}}
\caption{Details of the practice analyses. $W$: number of final checkpoints sharing a fixed evaluation budget.}
\label{tab:practice}
\end{table}

\subsection{Mechanism details}
\label{app:mechanism}

These analyses extend \S\ref{sec:jitter-mechanism}.
The fork analyses use one parent run per family with the main setup (20k pool, $\eta = 10^{-5}$ constant, 2500 steps), branched at steps 1500 and 2250: 20 forks for OLMo-2 (five kinds) and 16 each for Qwen2.5 and Llama-3.2 (no swap fork).
The other analyses use a small set of additional OLMo-2-1B runs with the same setup: a run with a different data order, a branch of the parent with a modified optimiser, and one further pair for replication.
Table~\ref{tab:mechanism} lists the fork and precision results.

\begin{table*}[t]
\centering
\footnotesize
\resizebox{\textwidth}{!}{%
\begin{tabular}{@{}lcccc@{}}
\toprule
Intervention & OLMo-2-1B & Qwen2.5-1.5B & Llama-3.2-1B & OLMo-2-7B \\
\midrule
\multicolumn{5}{@{}l}{\emph{Numerics (same weights)}} \\
Two bf16 roundings of one state & 0.021 [$-$0.002, 0.047] & 0.001 [$-$0.015, 0.018] & $-$0.005 [$-$0.023, 0.013] & 0.014 [$-$0.005, 0.035] \\
fp32 instead of bf16 (lag-1 jitter) & 0.988 [0.818, 1.177] & -- & -- & -- \\
\midrule
\multicolumn{5}{@{}l}{\emph{Forks, same data order}} \\
Replay & 0.063 [$-$0.008, 0.143] & 0.136 [0.062, 0.222] & 0.078 [0.026, 0.129] & 0.028 [$-$0.020, 0.075] \\
Weight perturbation ($10^{-7}$) & 0.054 [$-$0.019, 0.127] & 0.081 [0.021, 0.149] & 0.116 [0.057, 0.177] & 0.092 [0.035, 0.152] \\
Swap one example & 0.009 [$-$0.054, 0.069] & -- & -- & -- \\
\midrule
\multicolumn{5}{@{}l}{\emph{Forks, new data}} \\
New order, same examples & 0.826 [0.652, 1.031] & 0.662 [0.557, 0.779] & 0.845 [0.693, 1.026] & 0.770 [0.598, 0.958] \\
\quad branched at 1500 / 2250 & 0.604 / 1.043 & 0.732 / 0.589 & 0.726 / 0.964 & -- \\
\quad reference without slope & 0.855 [0.672, 1.087] & 0.733 [0.612, 0.867] & 0.878 [0.714, 1.076] & 0.810 [0.625, 1.019] \\
New examples & 0.810 [0.631, 1.025] & 0.837 [0.710, 0.976] & 1.016 [0.825, 1.273] & -- \\
\midrule
\multicolumn{5}{@{}l}{\emph{Reference}} \\
Items used (of 900) & 384 & 570 & 378 & 507 \\
Lag-1 semivariance plus slope (units of $\tau^2_{\mathrm{eff}}$) & 0.286 [0.241, 0.324] & 0.397 [0.349, 0.443] & 0.441 [0.378, 0.493] & 0.546 [0.485, 0.601] \\
\bottomrule
\end{tabular}}
\caption{What regenerates checkpoint jitter (one parent run per family, $\eta = 10^{-5}$ constant). Fork rows: divergence between the two replicate forks of each kind after 125 steps (branched at steps 1500 and 2250, pooled), relative to the parent's change between adjacent checkpoints (lag-1 semivariance plus the variogram slope, last row; ``without slope'': lag-1 only). Items used: items whose parent pass rate over checks 10--20 lies in (0.05, 0.95). Rounding row: half the divergence between two stochastic bf16 roundings of the same fp32 state (halved because stochastic rounding has twice the error variance of round-to-nearest), relative to the parent's lag-1 change (OLMo-2: states at steps 1500--1875; Qwen2.5 and Llama-3.2: states at steps 1500 and 2250); a separate OLMo-2 estimate with a different lag-1 reference gives 0.021 [$-$0.0004, 0.044]. fp32 row: ratio of lag-1 jitter under fp32 and bf16 (OLMo-2 only). OLMo-2-7B: forks of the constant-LR seed-3 run (Appendix~\ref{app:7b}) from its step-2000 state only, one replicate pair per kind; its rounding row is relative to the lag-1 change between the round-to-nearest states at steps 2000 and 2125. --: not run.}
\label{tab:mechanism}
\end{table*}

\paragraph{Three families.}
The fork result holds in direction in all three families, and its size varies.
A new order regenerates 0.66--0.85 of the jitter (pooled over the two branch points), and the per-point values range from 0.589 to 1.043; which branch point gives the larger value differs between families, and the per-point intervals overlap widely.
Replay and weight-perturbation forks give 0.054--0.136.
Replay is not zero: its interval excludes zero for Qwen2.5 (0.136) and Llama-3.2 (0.078), so nondeterministic GPU kernels alone regenerate up to about 14\% of the lag-1 jitter within 125 steps.
On Llama-3.2 the weight perturbation (0.116) is slightly above replay (0.078), with overlapping intervals.
Part of Qwen2.5's reference is slow drift (variogram slope 0.038 on the same scale, against 0.010 for OLMo-2 and 0.017 for Llama-3.2); with the lag-1 semivariance alone as reference, its new-order ratio is 0.733.
Measured against the parent's own lag-1 change across exactly the two fork windows (one parent pair per branch point, so a noisy reference), the new-order ratio is 0.651 [0.53, 0.80] for Qwen2.5 and 0.660 [0.517, 0.851] for Llama-3.2.
On Qwen2.5 and Llama-3.2, new examples give about 0.17 more than a new order; both come from the same parent and items, and we do not test this difference.

\paragraph{At 7B.}
On OLMo-2-7B we fork the constant-LR seed-3 run (Appendix~\ref{app:7b}) from its step-2000 state: a replay pair, a pair with a relative weight perturbation of $10^{-7}$, and a pair that sees the parent's examples of steps 2001--2125 in a new order, each scored after 125 steps (last column of Table~\ref{tab:mechanism}).
This is one parent run, one branch point and one replicate pair per kind.
The contrast of the 1B forks holds: a new order regenerates 0.770 [0.598, 0.958] of the jitter (0.810 [0.625, 1.019] against the lag-1 semivariance alone), the weight perturbation 0.092 [0.035, 0.152] and replay 0.028 [$-$0.020, 0.075]; with strict grading the three are 0.759, 0.086 and 0.028.
Two stochastic bf16 roundings of the step-2000 state give a rounding share of 0.014 [$-$0.005, 0.035] of the lag-1 change (0.017 [$-$0.006, 0.042] with the parent's lag-1 semivariance as reference), within the 1B range of $-$0.005 to 0.021.

\paragraph{Longer horizon at 7B.}
The replay and perturbation pairs continue to step 2500, and the two constant branches with a new order of steps 2001--2500 (Appendix~\ref{app:cooldown}) add a third pair; all are evaluated at the eight checkpoints 62.5 steps apart.
Relative to the parent's adjacent-checkpoint change, the replay pair is 0.008 [$-$0.046, 0.059] apart at step 2063 and 0.045 [$-$0.001, 0.091] at 2125, then 0.134 [0.061, 0.209] at 2188, 0.371 [0.236, 0.519] at 2250 and 1.055 [0.827, 1.301] at 2500.
The perturbation pair follows a similar course (0.210 [0.096, 0.335] at 2188, 1.149 [0.904, 1.429] at 2500), while the new-order pair is already 0.879 [0.679, 1.110] apart at step 2063 and 1.252 [0.995, 1.540] at 2500.
Each replay is, however, already 0.168 [0.095, 0.243] of the reference apart from the parent's own continuation at step 2125, in line with the failed continuity check of Appendix~\ref{app:dense}.
Same-order forks thus stay close to each other for about 125 steps and then drift apart; by step 2500 kernel noise alone has separated them by about one adjacent-checkpoint change, in line with reruns being independent trajectories (Appendix~\ref{app:dense}).
At 7B, as at 1B, the fork result holds for the 125-step horizon only.
These divergences use the window evaluations, so at step 2125 they need not equal the fork-end values of Table~\ref{tab:mechanism}.

\paragraph{Not batch content.}
The order does not act through which related questions were just seen.
An item's change between checkpoints does not track its exposure to its 50 nearest training questions in that window ($r = 0.001$ [$-$0.013, 0.016] over two uninterrupted runs).
The test has power: a planted correlation of 0.25 was found in 100\% of simulations.

\paragraph{Short memory.}
A run with the same data order but a different optimiser state (Adam's second moment frozen from step 500) shares part of the jitter.
Its item jitter correlates with the parent's by 0.152 [0.117, 0.186] more than a run with a different order does.
A fresh pair replicates this (0.120 [0.090, 0.150]).
The shared part shrinks as the optimisers diverge: the correlation falls from 0.32 to 0.23 to 0.175 over checkpoint intervals 6--10, 11--15 and 16--20, while for a different order it stays flat (0.12, 0.08 and 0.08).
The order-locked jitter also does not carry over to the next checkpoint.
Its persistence $\lambda$, the lag-1 cross-covariance of item changes relative to the lag-0 one, is $-$0.59 [$-$0.68, $-$0.48], near the value $-$0.5 of a component that is independent between evaluated checkpoints.

\paragraph{Open questions.}
Under a constant rate, jitter rises late in training: in the parent run, the effective jitter over steps 1750--2500 is 1.84 times that over steps 250--1000.
With Adam's second moment frozen the rise is 1.60, but that run's training loss is 1.31 times the parent's, so the comparison is not clean; the cause of the rise remains open.
Which items are fragile also does not look like a stable trait: per-item jitter has a rank correlation of only 0.114 [$-$0.005, 0.209] across two runs with different orders, after controlling for item type and pass rate.

\paragraph{The shared part decays in the replication.}
The replication pair is a fresh-seed run and a branch of it from step 500 that keeps the data order but freezes Adam's second-moment estimate; the two also share the step-500 state.
Their excess correlation over runs with a different order is 0.204, 0.095 and 0.070 over checkpoints 6--10, 11--15 and 16--20.
The pair's own correlation drops by 0.173 [0.119, 0.228] (0.351 to 0.178).
This repeats the decay of the original pair.

\paragraph{Item changes alternate.}
The lag-1 correlation of successive item changes, corrected for sampling, is $-$0.49 [$-$0.53, $-$0.45] on a separate OLMo-2-1B run and $-$0.40 to $-$0.44 on the six OLMo-2 runs at $\eta = 10^{-5}$.
A component that is independent between evaluated checkpoints gives $-$0.5.
This agrees with the persistence $\lambda = -0.59$ above.

\paragraph{Verdict flips in forks.}
On per-item verdicts (solved or not), OLMo-2 forks with a new order or new examples flip 1.79 and 1.56 times as often as the sampling null ($p = 0.001$).
Among same-order forks, the one-example swap also exceeds the null (1.29, $p = 0.003$), while replay (1.15) and the weight perturbation (1.09) do not resolve from it.

\paragraph{Order, not content.}
On OLMo-2, forks that reorder the same examples diverge almost as much as forks that see new examples.
The share of fork jitter fixed by the example content alone is $f = 0.140$ [$-$0.061, 0.300].
Under an exponential memory kernel, this implies a memory of about 10 optimiser steps; the kernel is a model assumption.

\paragraph{Reversed order does not cancel jitter.}
In a simulation with an exponential order memory, averaging two branches trained in mirrored order removes little more than averaging two independent orders.
The variance ratio (mirrored over independent) is 0.77 [0.72, 0.82] at a memory decay of 0.01 per step and 0.92 [0.88, 0.97] at 0.024 per step, the rate implied by the persistence $\lambda$ (95\% simulation intervals).
Both rates imply a longer memory than the roughly 10 steps above, which favours cancellation, and the ratio stays at 0.77--0.92.

\paragraph{Run-to-run divergence.}
At late checkpoints, two runs with different data orders diverge by 1.307 [1.163, 1.489] times the late jitter of one run.
One run pair cannot separate checkpoint jitter from run-to-run variation; we draw no conclusion from this ratio.

\subsection{Persistence within the evaluation spacing}
\label{app:dense}

The nugget share is measured at the 125-step spacing of the evaluated checkpoints.
It says how much of the change does not persist to the next evaluated checkpoint; it does not say how fast that change builds up within 125 steps.
All intervals in this subsection are 90\% item-bootstrap intervals ($B = 300$); they cover item sampling only, not variation between training runs.

\paragraph{The 62.5-step window.}
The three constant-LR main-pool runs of the schedule group (runs 15, 19 and 23) also save four extra checkpoints in their last 500 steps, so that checkpoints from step 2000 to 2500 lie 62.5 steps apart (Appendix~\ref{app:setup-ckpt}).
On this window we compare the noise-corrected semivariance at lag 62.5 with the one at lag 125, on all 900 items with lenient grading.
If the non-persistent part were independent between any two distinct checkpoints, it would appear in full at any lag, and the walk would add half its 125-step increment at lag 62.5.
The ratio $\gamma(62.5)/\gamma(125)$ would then be $0.5 + s/2$, about 0.97 for the line-based shares $s$ of these runs (0.947, 0.929 and 0.939 for OLMo-2, Qwen2.5 and Llama-3.2) and about 0.93 for their families' two-lag shares (Appendix~\ref{app:share}), which the pooled interval below includes.
The observed ratio is lower: 0.898 [0.844, 0.950] pooled over the three runs, and 0.914 [0.826, 1.023] for OLMo-2, 0.906 [0.825, 0.988] for Qwen2.5 and 0.870 [0.765, 0.980] for Llama-3.2.
Relative to $\gamma(125)$, the semivariance at lag 62.5 lies 0.105 [0.020, 0.183] below the line fitted to the lags of at least 125 steps in the window; this line is less reliable for Llama-3.2, so we read the ratio first.
So part of the change that does not persist to the next evaluated checkpoint builds up over tens of steps.
Two lags cannot separate the size of this part from its time scale; the densely saved checkpoints below measure both, and agree with this window.

\paragraph{Densely saved checkpoints.}
All dense windows use the main setup (20k pool, $\eta = 10^{-5}$ constant, 64 examples per step) and lie in the second half of training, with one training run per family.
For OLMo-2 we replay the fork parent run of \S\ref{sec:jitter-mechanism} from its saved training states at steps 1500 (window W1) and 2250 (window W2).
For Qwen2.5 and Llama-3.2 we rerun runs 19 and 23 from scratch with identical configuration, seed and data order, and use the window from step 2000 to 2250.
Each window saves checkpoints at offsets 0, 1, 2, 4, 6, 10, 20, 30, \dots, 250 steps, plus 125 (the reruns: also 63, 188), and we evaluate each on all 900 items with 32 samples per item and lenient grading.
A second evaluation of the first and last checkpoint of each window, with new samples, gives a same-checkpoint control.

\paragraph{Estimates.}
Here the lag $h$ is in optimiser steps.
For each lag we average the noise-corrected semivariance of \S\ref{sec:jitter-def} over all checkpoint pairs at that lag and over items. At $h > 10$ the summaries pool pairs within five steps of $h$; fits use exact lags.
A line $g_0 + g_1' h$ fitted to the lags of at least 120 steps gives the window's nugget $g_0$ and walk slope $g_1'$; $\gamma(125) = g_0 + 125\,g_1'$ is the reference.
The share of the nugget that two checkpoints $h$ steps apart still share is $\kappa(h) = 1 - (\gamma(h) - g_1' h)/g_0$; it is 1 if they share all of it and 0 if they share none.
Because the line is fitted on lags of at least 120 steps, $\kappa$ is near zero there by construction, so we read $\kappa(100)$ as the last lag below that range.
We also fit $\gamma(h) = N + A(1 - e^{-h/t_c}) + g_b h$ on all lags: $N$ is a component that is new at every step, $A$ one that decorrelates with time constant $t_c$.
The decorrelation lag $h_{90}$ is the lag at which this fitted curve, read like $\kappa$, falls below 0.1, i.e.\ 90\% of the nugget has decorrelated.
Families are pooled as the mean of OLMo-2 (the mean of its two windows), Qwen2.5 and Llama-3.2.

\paragraph{Results.}
The same-checkpoint control is 0.010 [$-$0.014, 0.035] of $\gamma(125)$ pooled, so the evaluation adds no detectable change.
Checkpoints 10 steps apart still share $\kappa(10) = 0.606$ [0.548, 0.642] of the nugget pooled (OLMo-2 0.606, Qwen2.5 0.673, Llama-3.2 0.539); at 20 steps the share is 0.397 [0.325, 0.454], and at 100 steps it is $-$0.002 [$-$0.063, 0.041].
The decorrelation lag $h_{90}$ is 55.1 [43.2, 71.8] steps pooled (OLMo-2 62.3, Qwen2.5 58.5, Llama-3.2 44.5), and the exponential time constant is $t_c = 22.5$ [19.0, 30.0] steps.
We detect no component that is new at every step: $N/\gamma(125) = -0.004$ [$-$0.051, 0.041].
The jitter is therefore short-lived (tens of steps), not renewed at every update.
At the 125-step spacing the dense windows give the picture of \S\ref{sec:jitter-size}: $\gamma(100)/\gamma(125)$ is already 0.950--0.993 across the four windows.
At lags of 1--2 steps the semivariance is at or below the bf16 rounding floor (about 2\% of $\gamma(125)$; \S\ref{sec:jitter-mechanism}), and pooled $\kappa(1) = 1.005$ [0.980, 1.033]; we do not interpret these lags.
We call an item active if its pass rate, pooled over all samples in that window under lenient grading, lies strictly between 5\% and 95\%.
Dropping lags of at most 2 steps, using strict grading, or restricting to active items changes $\kappa(10)$ by less than 0.007, and $h_{90}$ and $t_c$ by at most 3.5 steps, in every window.

For SSF, the jitter of evaluated checkpoints 125 steps apart is thus uncorrelated, as the model assumes.
At spacings of about 60 steps the jitter is still partly shared: $\kappa(60)$ is 0.084, 0.154, 0.134 and 0.090 in W1, W2, Qwen2.5 and Llama-3.2 (the intervals of W1 and Llama-3.2 include zero), and at 40 steps pooled $\kappa(40) = 0.218$ [0.135, 0.273].
A denser evaluation grid needs a correlated jitter term, which SSF2 adds (Appendix~\ref{app:ssf2}).

\paragraph{Replay and rerun checks.}
Every sample seed is unique per item across all dense windows and their comparison runs.
W1 stays close to the parent run: at three shared steps, the cross-run semivariance is between $-$0.090 and 0.134 of the parent's 125-step semivariance.
W2 departs further from the parent: at its last two shared steps the ratio is 0.254 and 0.218 (0.108 against a 64-sample evaluation of the parent at step 2500), and at step 2500 its weights lie 0.275 of the parent's 2250--2500 move away from the parent's.
W2 is a valid trajectory with the parent's configuration and data order, but not a close replay.
With W1 alone, $\kappa(10) = 0.579$ [0.467, 0.650] and $h_{90} = 57.5$ [31.5, 83.5] steps, the same conclusion; W1 and W2 differ in $h_{90}$ (57.5 against 67.0), a sign of variation between windows that the item intervals do not capture.

The Qwen2.5 and Llama-3.2 reruns have the same training loss as runs 19 and 23 at step 1, but nondeterministic GPU kernels make the losses differ from step 2 on, by a mean relative 9.6\% (Qwen2.5) and 7.0\% (Llama-3.2) over steps 2001--2250.
At the item level, the reruns are independent trajectories: from step 2000 on, the semivariance between rerun and original at the same step is 1.20--2.32 times the original's 125-step semivariance, while mean accuracy matches (Qwen2.5 at step 2000: 0.374 against 0.378).
Each rerun is a valid run of the same setup, not a replica; its own $\gamma(62.5)/\gamma(125)$ is 0.767 against 0.906 for the original Qwen2.5 run and 0.875 against 0.870 for Llama-3.2.
The two horizons fit together: within 125 steps, forks that keep the data order diverge little (replay and weight-perturbation forks 0.054--0.136, against 0.66--0.85 for a new order; \S\ref{sec:jitter-mechanism}), while over 2000 steps nondeterministic kernels alone separate same-order runs by 1.20--2.32 times one 125-step jitter.
The fork result is thus limited to its 125-step horizon; fixing seed and data order does not make item-level outcomes reproducible over a full run.

\paragraph{Dense window at 7B.}
On OLMo-2-7B we save the same checkpoint grid in the replay of the constant-LR seed-3 run from its step-2000 state (Appendix~\ref{app:mechanism}; steps 2000--2250, 33 checkpoints, 900 items, 32 samples per item, lenient grading), one window of one run.
The same-checkpoint control is 0.011 [$-$0.012, 0.035] of $\gamma(125)$, and $\kappa(1) = 0.981$ [0.943, 1.014].
In this window the jitter persists longer than in the 1B windows: $\kappa(10) = 0.741$ [0.674, 0.787], $\kappa(20) = 0.545$ [0.436, 0.616], $\kappa(40) = 0.334$ [0.206, 0.414] and $\kappa(100) = 0.110$ [0.039, 0.159] (OLMo-2-1B: 0.606 at 10 steps, 0.005 at 100 steps), $h_{90} = 95.0$ [64.5, 107.0] steps (OLMo-2-1B 62.3) and $t_c = 31.6$ [17.8, 100.0] steps (W1 25.1, W2 28.2).
We again detect no component that is new at every step: $N/\gamma(125) = 0.013$ [$-$0.068, 0.097].
Dropping lags of at most 2 steps, using strict grading, or restricting to active items changes $\kappa(10)$ by at most 0.011, $h_{90}$ by at most 2.5 steps and $t_c$ by at most 3.9 steps.
So at 7B the jitter of checkpoints 100 steps apart is still partly shared, and the 125-step spacing lies closer to the decorrelation lag than at 1B; how much is shared at 125 steps cannot be read from the window, where $\kappa$ is near zero by construction.
The window is not a close replay of the parent: relative to the parent's lag-1 semivariance, the cross-run semivariance between replay and parent is 0.127, $-$0.011, 0.174, 0.240 and 0.609 at steps 2000, 2063, 2125, 2188 and 2250, above our continuity bound of 0.15 from step 2125 on, so the window fails that check.
Like W2, it is a valid trajectory with the parent's configuration and data order, and its estimates describe that trajectory, not a replica of the parent.

\subsection{Grading and truncation}
\label{app:grading}

\paragraph{Strict grading.}
We recompute the nugget $g_0$ with strict answer extraction.
In the 21 runs with $\eta \ge 10^{-5}$, strict $g_0$ is within 3.3\% of lenient $g_0$.
In the five runs with $\eta = 2\times10^{-6}$, $g_0$ is at most 0.00078 and the two differ by at most 0.00008.

\paragraph{Truncation.}
Outputs that hit the 1024-token limit count as failures.
We measure the share of $g_0$ that the truncation rate can explain, $(g_0[p,\mathrm{trunc}]^2 / g_0[\mathrm{trunc}]) / g_0[p]$, where $g_0[p,\mathrm{trunc}]$ is the nugget of the cross-variogram of pass rate and truncation rate.
It ranges from 0.0006 to 0.198 and is largest in low-LR runs (0.1978 and 0.1629).
In every run with $\eta \ge 10^{-5}$ it is at most 0.0173.
In one low-LR run it is undefined.
Truncation therefore does not drive the jitter at the learning rates where jitter is large.

\section{Downstream Decisions, Code and RL}
\label{app:scope}

This appendix collects exploratory analyses beyond the tracking benchmark.
It opens with the details behind the Limitations section (\S\ref{app:scopesum}).
The first analysis asks whether SSF's per-item estimates change decisions that use them (\S\ref{app:downstream}).
The others look for checkpoint jitter beyond our main runs: in code SFT (\S\ref{app:code}), in math SFT at 3B (\S\ref{app:3b}) and 7B (\S\ref{app:7b}), in single-epoch math SFT and on new tasks (\S\ref{app:single}), with LoRA, from a DPO-tuned start and in EMA weights (\S\ref{app:c3}), without gradient clipping and under a short multi-epoch linear decay (\S\ref{app:r4}), and in released and our own RL trajectories (\S\ref{app:rl}).

\subsection{Scope and limitations in detail}
\label{app:scopesum}

This subsection gives the details behind the Limitations section. Where an appendix already reports a result, we point to it.

\paragraph{Scope.}
The settings beyond the main runs are reported in \S\ref{app:code} (code SFT), \S\ref{app:3b} and \S\ref{app:7b} (3B and 7B), \S\ref{app:single} (single-epoch training and new tasks), \S\ref{app:c3} (LoRA, a DPO start and EMA weights), \S\ref{app:r4} (gradient clipping and a short linear decay), \S\ref{app:rl} (released RL trajectories and our own GRPO run) and Appendix~\ref{app:rlreplay} (prompt-revisit replay).
Models larger than 7B remain untested; at 7B we test two families (OLMo-2 with nine runs, Qwen2.5 with three).
Checkpoint jitter is present at every size we test, from 1B to 7B, and SSF leads GLMM-AR1 in all 26 main runs, all ten 3B runs and all twelve 7B runs; at the usual start of tracking, how large the lead is varies more with the pipeline than with model size (\S\ref{app:7b}).
We do not run preference tuning itself, and instruction-following and dialogue tasks remain untested.
The batch-size test uses two families, only two cells for Qwen2.5-1.5B and one seed per cell, and holds Adam's $\beta$ and $\epsilon$ fixed except in one $B = 256$ check (Appendix~\ref{app:batch}).
The cooldown forks use one parent per family, one window of 500 steps and few order draws (five and three branches; at 7B four and three, with no constant-$\eta$ replay) and one same-order replay pair per kind; their intervals do not include the variability of the draws (Appendix~\ref{app:cooldown}).
The learning-rate dependence rests on four or five learning rates per family, with one to five runs per rate, and is unknown above $6\times10^{-5}$ (Appendix~\ref{app:lrext}); at 3B it rests on three learning rates with one or two runs each (\S\ref{app:3b}), and at 7B on three learning rates for OLMo-2-7B with one to four runs each (\S\ref{app:7b}).
Strict answer extraction and output truncation change the jitter estimates little at $\eta \ge 10^{-5}$ (Appendix~\ref{app:grading}).

\paragraph{Mechanism.}
The fork analyses and their per-family values are in Appendix~\ref{app:mechanism}.
The share regenerated by a new order varies across families (0.662--0.845 pooled) and between branch points (0.589--1.043), and the rounding share for Qwen2.5 and Llama-3.2 rests on two rounded states per run.
They also leave a confound open: the run with Adam's second moment frozen shares both the data order and the parent's state at the branch point, and our data do not separate the two.
Replay is not bit-identical, and over 2000 steps nondeterministic GPU kernels alone separate same-configuration reruns (Appendix~\ref{app:dense}); at 7B the forks come from one branch point with one replicate pair per kind, and same-order forks drift apart within 500 steps (Appendix~\ref{app:mechanism}).

\paragraph{Cause of the late rise.}
At constant learning rate, jitter grows late in training.
In the run with Adam's second-moment estimate frozen, the rise remains: the ratio $R_D$ of $\tau^2_{\mathrm{eff}}$ late in training to early in training is 1.84 with the normal optimiser and 1.60 with $v$ frozen.
This comparison is not clean, because the frozen run's training loss differs from the parent's.
An exploratory split into sharpening and memorisation leaves both shares unresolved.
We report the rise as an open observation.

\paragraph{Time scale of jitter.}
The dense-checkpoint time scale comes from one run per family, in late windows at constant $\eta = 10^{-5}$ with 64 examples per step (at 7B one window, which fails our continuity check; Appendix~\ref{app:dense}); its intervals cover item sampling only, and we did not measure how the time scale depends on the learning rate.
The dependence of the jitter share on the model of persistent change is in Appendix~\ref{app:share}, the shared jitter fraction at each spacing in Appendix~\ref{app:dense}, and SSF2, which adds a correlated jitter term for denser grids, in Appendix~\ref{app:ssf2}.

\paragraph{Accuracy edge over GLMM-AR1.}
The run-level analysis and the prediction intervals for a new run are in Appendix~\ref{app:units}, the bootstrap schemes in Appendix~\ref{app:boot}, the runs with fresh seeds in Appendix~\ref{app:seeds}, the start budget in Appendix~\ref{app:startbudget} and the downstream decisions in \S\ref{app:downstream}.
As the edge is modest, the choice between SSF and GLMM-AR1 also weighs cost, fitting without R, and the online per-checkpoint jitter readout.

\paragraph{Cost.}
SSF refits on all checkpoints seen so far, so its per-update cost is not $O(1)$.
Warm starts keep it nearly flat in our six-run cost benchmark, and at late checkpoints it is about 3.9--7.1$\times$ cheaper than GLMM-AR1.
Only at the first checkpoint is GLMM-AR1 cheaper in every run, and much longer histories may change the picture (Appendix~\ref{app:cost}).

\paragraph{Comparators.}
GLMM-AR1-TV needed a non-default warm start; glmmTMB's as-specified warm start was scored on only 7 of 26 runs (seed 0; Appendix~\ref{app:comparators}).

\paragraph{Practice analyses.}
The selection and seed-variance analyses of Section~\ref{sec:practice} include the nine fresh-seed runs (Appendix~\ref{app:seeds}), and the flip excess holds between the fresh seeds alone; the other practice analyses reuse our main runs.

\paragraph{More samples can beat filtering.}
For large $k$, real samples remain valuable.
In an exploratory analysis at pass@16, the plain estimate from 16 real samples per checkpoint has lower summed squared error than the offline smoother SS with 4 samples (difference $-15.75$ points$^2$, 95\% interval $[-32.15, -3.30]$, 12 runs; Appendix~\ref{app:largek}).

\subsection{Downstream decisions}
\label{app:downstream}

\paragraph{Setup.}
On the 26 runs and 4 subsample seeds of the main protocol, each method makes decisions online at every scored checkpoint from its 4-sample estimates; the decisions are scored offline, and no RL training run used them.
The truth comes from the held-out samples of the same cell, so a forgetting or learning event below is a crossing by the pass rate of the evaluated checkpoint (local3: of three neighbouring checkpoints), jitter included, not a change in persistent ability.
We use three readings of the truth: \emph{decisive} cells, where the held-out Jeffreys posterior gives the true label a probability of at least 0.9; \emph{soft} truth, which weights every cell by that posterior probability; and \emph{local3}, which pools the held-out samples of checkpoints $t-1$, $t$ and $t+1$ before applying the decisive rule.
Intervals are 95\% item-bootstrap intervals ($B = 300$) on counts summed over runs, seeds and checkpoints.

\paragraph{Prompt filtering.}
History pooling halves the share of kept prompts with zero advantage: 0.220 [0.213, 0.229] for the plain estimate $c/n$ and 0.108 [0.105, 0.112] for SSF (Table~\ref{tab:downstream}).
The RL-style filter keeps a prompt if its estimated pass rate lies in $[0.2, 0.8]$.
A kept prompt is wasted if all samples of a group of $G = 8$ are correct or all are wrong, since its advantage is then zero; we estimate this share without bias from the held-out samples.
SSF is among the best pooling methods; GLMM-AR1 is close (0.111 [0.108, 0.115]).
SSF and GLMM-AR1 make nearly the same decisions: they differ in 0.0135 [0.0128, 0.0144] of cells.
Their filter F1 differs by at most 0.003 under every truth and filter we try (SSF minus GLMM-AR1: 0.001 [0.000, 0.002] on decisive cells, $-0.002$ under soft truth, $-0.003$ under local3 truth and $-0.002$ with a $[0.1, 0.9]$ filter).
For filtering, the gain thus comes from pooling over the history, which both share; we claim no filtering edge of SSF over GLMM-AR1.

\paragraph{Forgetting and learning events.}
A forgetting event is an estimate at or above 0.5 at checkpoint $t-1$ and below 0.5 at $t$; a learning event is the reverse.
On cells where the held-out evidence is decisive at both checkpoints, SSF has the highest event F1 of all methods (Table~\ref{tab:downstream}) and exceeds GLMM-AR1's by $+0.027$ [0.020, 0.035] for forgetting and $+0.033$ [0.025, 0.041] for learning.
Under soft truth, however, SSF's forgetting F1 is below that of the plain estimate ($-0.043$ [$-0.047$, $-0.038$]), and so is its learning F1 ($-0.038$ [$-0.042$, $-0.033$]); with the held-out mean as truth, the differences are $-0.019$ [$-0.025$, $-0.012$] and $-0.022$ [$-0.029$, $-0.016$].
Flagging single-item events from 4 samples per checkpoint stays hard for every method.

\paragraph{Hardest items.}
Selecting the 10\% of items with the lowest estimate at each checkpoint, every history-pooling method picks items with a mean true pass rate of 0.0041, against 0.0464 for $c/n$; the mean over all items is 0.221.

\paragraph{Summary.}
The analysis shows that pooling over the history changes filtering decisions substantially, and that SSF and GLMM-AR1 make nearly the same ones.

\begin{table*}[t]
\centering
\footnotesize
\begin{tabular}{lccccc}
\hline
Method & Kept & Zero adv.\ [95\%] & F1 filter & F1 forget & F1 learn \\
\hline
$c/n$ (plain) & 0.279 & 0.220 [0.213, 0.229] & 0.669 & 0.136 & 0.139 \\
BB & 0.273 & 0.216 [0.208, 0.226] & 0.675 & 0.225 & 0.229 \\
SSF & 0.224 & 0.108 [0.105, 0.112] & 0.860 & 0.369 & 0.368 \\
GLMM-AR1 & 0.227 & 0.111 [0.108, 0.115] & 0.859 & 0.342 & 0.335 \\
WK-F & 0.227 & 0.115 [0.111, 0.118] & 0.851 & 0.240 & 0.221 \\
LCB2F & 0.233 & 0.124 [0.120, 0.129] & 0.837 & 0.314 & 0.312 \\
BBH-L & 0.245 & 0.129 [0.124, 0.133] & 0.843 & 0.145 & 0.133 \\
\hline
\end{tabular}
\caption{Downstream decisions from online 4-sample estimates (26 runs, 4 seeds). Kept: share of cells the $[0.2, 0.8]$ filter keeps. Zero adv.: share of kept prompts whose group of 8 samples has zero advantage. F1 filter: F1 of the keep decision on decisive cells. F1 forget/learn: F1 of forgetting and learning events on decisive cells.}
\label{tab:downstream}
\end{table*}

\subsection{Code SFT}
\label{app:code}

\paragraph{Runs.}
We fine-tuned Llama-3.2-1B-Instruct, OLMo-2-0425-1B-Instruct and Qwen2.5-1.5B-Instruct on Magicoder-OSS-Instruct-75K \citep{Wei:2024:magicoder} for one epoch: 1174 steps, $\eta = 10^{-5}$ constant after a 3\% warm-up, batch 64, one seed.
There are 21 checks, about 59 steps apart (58 or 59).
The evaluation set has 542 code items, 164 from HumanEval+ and 378 from MBPP+, both from EvalPlus \citep{Liu:2023:evalplus}, graded by execution.
MBPP+ items are graded on the base (MBPP) tests; strict grading adds the EvalPlus tests.
We re-sampled checks 1--20 with $n = 32$ samples per item, and drew a second, independent set of 32 samples at checks 5, 10 and 15 as a same-checkpoint control.
Over checks 1--20, mean pass@1 is 0.221 for Llama, 0.436 for Qwen and 0.092 for OLMo.
Check 1 is the start column; checks 2--20 are scored.
Tracking follows the main protocol: each method sees 4 of the 32 samples per cell (4 subsample seeds), the other 28 are the held-out truth, and intervals are 95\% item-bootstrap intervals ($B = 300$ unless stated).

\paragraph{Jitter.}
We apply the noise-corrected variogram of \S\ref{sec:jitter-def} unchanged (8 lags).
Change between adjacent checks is detectable in all three runs: the nugget $g_0$ is 0.00215 [0.00183, 0.00251] for Llama, 0.00170 [0.00141, 0.00202] for Qwen and 0.00074 [0.00057, 0.00095] for OLMo.
The line-based nugget share is 0.956 [0.874, 1.024], 1.022 [0.941, 1.111] and 0.947 [0.859, 1.051], and 0.978 [0.922, 1.034] pooled; strict grading gives 0.947, 1.009 and 0.950.
The jitter is smaller than in math SFT: $\tau^2_{\mathrm{eff}}$ is 0.1297, 0.0706 and 0.0870 (mean 0.0958 [0.0856, 0.1061]), against 0.3494, 0.3325 and 0.2137 for the matched math runs at $\eta = 10^{-5}$ (20k pool; seeds 1 and 2, Llama seed 1), a ratio of about 0.32 (0.37, 0.21 and 0.41 per family; point values).
Evaluating the same checkpoints with $n = 4$ gives a similar pooled share, 0.98 [0.70, 1.26], but does not resolve the change in the OLMo run ($g_0 = 0.000095$ [$-0.000617$, 0.000808]); $n = 32$ resolves it.

\paragraph{Same-checkpoint control.}
Unlike in math, the control is not near zero.
The semivariance between the two draws of one checkpoint is 0.070, 0.169 and 0.144 of the adjacent-checkpoint semivariance (each per-run interval includes 0), and 0.121 [0.02, 0.22] pooled ($B = 5000$), against 0.018 [$-0.005$, 0.042] in math (\S\ref{sec:jitter-size}).
So about 12\% of the adjacent change in code may be evaluation noise beyond binomial sampling rather than checkpoint jitter.
A direct test agrees: given the total of the two draws of a cell, a binomial with a shared rate makes the split hypergeometric, and the observed dispersion is 1.066 [1.011, 1.122] times that (pooled over the three runs; 1.007 [0.984, 1.030] in math), an intra-cell correlation of 0.002.
This is small against sampling noise (0.6\% more variance at 4 samples) but not against the small code jitter; no subset of items drives it.
A possible source is flaky execution grading, such as time-outs under varying load; answer matching in math cannot vary this way.
The checkpoint-specific part of the line-based share is then roughly $0.98 - 0.12 \approx 0.86$ of the adjacent change.

\paragraph{Tracking.}
SSF reaches $F = 5.517$ [5.278, 5.831] pooled (4.894, 5.764 and 5.952 per run), higher than in math (3.863), consistent with less jitter letting pooling over checkpoints replace more samples.
SSF stays ahead of the best of our own online baselines, by a small margin: SSF/best is 1.021 [1.004, 1.036] pooled (1.040, 1.028 and 0.997, the last a tie with WK-F), and SSF/WK-F is 1.030 [1.011, 1.047], SSF/LCB2F 1.140 [1.104, 1.176] and SSF/BBH-L 1.026 [1.016, 1.037].
SSF's 90\% PIT coverage is 0.895, 0.898 and 0.899.
GLMM-AR1 is more accurate than SSF here: SSF/GLMM-AR1 is 0.987 [0.980, 0.993] pooled and below 1 in all three runs (0.9968, 0.9918 and 0.9716), whereas in math it is 1.018 and above 1 in all 26 runs.
This ranking is not due to the extra evaluation noise above, which is far too small at 4 samples, nor to SSF's prior grid (a finer or wider grid changes $F$ by under 0.1\%).

\paragraph{Confounds.}
These runs differ from the math runs in initialisation (Instruct instead of base models), training length (one epoch of Magicoder), check spacing (about 59 instead of 125 steps), benchmarks and grading (execution), accuracy level (OLMo is near the floor) and number of runs (one seed per family, three runs against 26).
The same-checkpoint control uses three checks per run.
We read the results as follows: on these three runs checkpoint jitter is present but smaller than in math SFT; SSF stays ahead of our own baselines, and GLMM-AR1 is slightly more accurate than SSF.

\subsection{Replication at 3B}
\label{app:3b}

We repeat the main constant-LR and cosine runs with two 3B base models, Qwen2.5-3B and Llama-3.2-3B: 20k pool, $\eta = 10^{-5}$, 2500 steps, batch 64, data-order seed 3, with every other training setting (pool, steps, batch, warm-up, schedule, check grid, data order) as in the matched 1--1.5B runs; to fit in memory, the 3B runs use a trainer that keeps the AdamW moments in host memory, with the same update.
Six further constant-LR runs follow the same recipe and change one setting each: $\eta = 2\times10^{-6}$ or $3\times10^{-5}$ (seed 3), or data-order seed 5 at $10^{-5}$, for each of the two models; their configurations differ from the seed-3 constant runs only in $\eta$ or the seed.
They are scored with the unchanged scoring code and protocol of \S\ref{sec:protocol}, including the 32 fresh samples per item at steps 1250, 1875 and 2500 for the same-checkpoint control.
Tables~\ref{tab:3b} and~\ref{tab:3bext} give the results.
SSF is compared with every method of Table~\ref{tab:main} (KGPS-pub-g needs a training log and was not run here); GLMM-AR1 is the strongest of them in every run, and Tables~\ref{tab:3b} and~\ref{tab:3bext} give SSF against it and against the best of our own online baselines (WK-F, LCB2F, BBH-L; WK-F in eight of the ten runs). Per-run $F$ of GLMM-AR1 and of the best online tracker: Table~\ref{tab:perrun_other}.

\begin{table*}[t]
\centering
\footnotesize
\begin{tabular}{@{}lcccc@{}}
\toprule
 & \multicolumn{2}{c}{Qwen2.5-3B} & \multicolumn{2}{c}{Llama-3.2-3B} \\
 & constant & cosine & constant & cosine \\
\midrule
Nugget share & 0.975 [0.941, 1.015] & 0.698 [0.616, 0.776] & 0.980 [0.938, 1.014] & 0.656 [0.572, 0.727] \\
$\tau^2_{\mathrm{eff}}$ & 0.362 [0.327, 0.401] & 0.119 [0.096, 0.141] & 0.438 [0.388, 0.486] & 0.156 [0.126, 0.191] \\
Same / adjacent & 0.003 [$-$0.040, 0.052] & 0.075 [$-$0.088, 0.252] & $-$0.014 [$-$0.053, 0.026] & $-$0.018 [$-$0.090, 0.070] \\
\midrule
$F_{\mathrm{SSF}}$ & 3.097 [2.931, 3.257] & 3.938 [3.716, 4.175] & 2.914 [2.761, 3.073] & 3.361 [3.191, 3.539] \\
SSF/GLMM-AR1 & 1.009 [1.000, 1.017] & 1.011 [1.003, 1.019] & 1.020 [1.011, 1.027] & 1.017 [1.004, 1.030] \\
SSF/best own & 1.106 [1.083, 1.128] & 1.087 [1.065, 1.109] & 1.126 [1.109, 1.143] & 1.105 [1.081, 1.132] \\
SSF/SSF-T0 & 1.067 [1.054, 1.080] & 1.018 [1.010, 1.025] & 1.079 [1.065, 1.090] & 1.022 [1.010, 1.032] \\
SSF 90\% coverage & 0.903 & 0.903 & 0.899 & 0.902 \\
\bottomrule
\end{tabular}
\caption{Replication at 3B, one run per family and schedule ($\eta = 10^{-5}$, 20k pool). Nugget share (line-based) and $\tau^2_{\mathrm{eff}}$: variogram of \S\ref{sec:jitter-def}. Same / adjacent: semivariance between two reads of one checkpoint over that between adjacent checkpoints (steps 1250, 1875, 2500). Best own: best of WK-F, LCB2F and BBH-L. Coverage: mean over 4 subsample seeds.}
\label{tab:3b}
\end{table*}

\begin{table*}[t]
\centering
\footnotesize
\resizebox{\textwidth}{!}{%
\begin{tabular}{@{}llccccccc@{}}
\toprule
Model & $\eta$, seed & Share & $\tau^2_{\mathrm{eff}}$ & Same / adj. & $F_{\mathrm{SSF}}$ & SSF/GLMM-AR1 & SSF/best own & PIT90 \\
\midrule
Qwen2.5-3B & $2\times10^{-6}$, 3 & 0.622 & 0.0534 [0.0355, 0.0721] & 0.019 & 5.686 & 1.011 [1.000, 1.021] & 1.043 (BBH-L) & 0.903 \\
Qwen2.5-3B & $3\times10^{-5}$, 3 & 1.026 & 0.640 [0.586, 0.686] & 0.016 & 2.478 & 1.016 [1.007, 1.026] & 1.144 (LCB2F) & 0.899 \\
Qwen2.5-3B & $10^{-5}$, 5 & 1.007 & 0.369 [0.327, 0.417] & 0.020 & 3.097 & 1.019 [1.009, 1.028] & 1.118 (WK-F) & 0.899 \\
Llama-3.2-3B & $2\times10^{-6}$, 3 & 0.825 & 0.139 [0.112, 0.162] & 0.030 & 4.075 & 1.018 [1.008, 1.028] & 1.111 (WK-F) & 0.900 \\
Llama-3.2-3B & $3\times10^{-5}$, 3 & 0.971 & 0.537 [0.491, 0.597] & $-$0.006 & 2.627 & 1.010 [1.002, 1.017] & 1.116 (WK-F) & 0.897 \\
Llama-3.2-3B & $10^{-5}$, 5 & 0.960 & 0.450 [0.407, 0.498] & $-$0.004 & 2.842 & 1.010 [1.004, 1.017] & 1.130 (WK-F) & 0.897 \\
\midrule
\multicolumn{6}{@{}l}{All ten 3B runs (Tables~\ref{tab:3b} and~\ref{tab:3bext}), pooled} & 1.014 [1.009, 1.019] & 1.043--1.144 & 0.897--0.903 \\
\bottomrule
\end{tabular}}
\caption{The six further 3B runs (constant $\eta$ after warm-up, 20k pool, otherwise as in Table~\ref{tab:3b}). Share: line-based nugget share; Same / adj.: same-checkpoint over adjacent semivariance (point; every interval includes 0); SSF/best own: best of WK-F, LCB2F and BBH-L in that run (all intervals above 1). Pooled SSF/GLMM-AR1: geometric mean of the per-run ratios, 95\% item bootstrap (run-cluster bootstrap [1.010, 1.018]; random effects 1.013 [1.010, 1.016]); last row, other columns: range over the ten runs.}
\label{tab:3bext}
\end{table*}

\paragraph{Jitter.}
At a constant rate the line-based nugget share is 0.975 and 0.980, at least as large as in the matched 1--1.5B runs (point estimates; the intervals overlap; 0.929 for Qwen2.5-1.5B, 0.939 for Llama-3.2-1B), and $\tau^2_{\mathrm{eff}}$ is 0.362 and 0.438 (0.336 and 0.304 at 1--1.5B).
The semivariance between two reads of one checkpoint is $-0.018$ to $0.075$ of that between adjacent checkpoints, and every interval includes 0, so we detect no evaluation noise beyond binomial sampling.
Cosine decay reduces $\tau^2_{\mathrm{eff}}$ to 0.328 (Qwen) and 0.355 (Llama) of the constant-LR value, at or slightly above the upper end of the 0.246--0.332 of the 1--1.5B cosine runs.
A second data order reproduces the jitter: at seed 5 the share is 1.007 and 0.960 and $\tau^2_{\mathrm{eff}}$ is 1.021 [0.914, 1.141] and 1.027 [0.935, 1.160] times the seed-3 value (Qwen, Llama; paired item bootstrap), and all ten same-checkpoint intervals include 0 ($-0.018$ to $0.075$).

\paragraph{Learning rate.}
$\tau^2_{\mathrm{eff}}$ rises with each higher $\eta$ in both 3B models, in every item-bootstrap replicate: 0.0534, 0.366 and 0.640 for Qwen2.5-3B and 0.139, 0.444 and 0.537 for Llama-3.2-3B at $2\times10^{-6}$, $10^{-5}$ (mean of two seeds) and $3\times10^{-5}$.
The line-based share is 0.622 and 0.825 at $2\times10^{-6}$ and 1.026 and 0.971 at $3\times10^{-5}$.
The rise is concave in log-log, as at 1--1.5B: the local slope is 1.20 [1.01, 1.44] (Qwen) and 0.72 [0.62, 0.84] (Llama) from $2\times10^{-6}$ to $10^{-5}$ and 0.51 [0.41, 0.60] and 0.17 [0.09, 0.27] from $10^{-5}$ to $3\times10^{-5}$, against 1.54 and 1.44, and 0.49 and 0.30, for Qwen2.5-1.5B and Llama-3.2-1B (the same estimator on the 1--1.5B constant-LR runs at these three rates; Table~\ref{tab:lrslopes} steps through $5\times10^{-6}$ and gives only the second pair, so the first is computed here).
The 3B curve is flatter mainly because jitter at $2\times10^{-6}$ is larger (1.9 and 4.2 times the matched 1--1.5B level, against 1.07 and 1.33 at $10^{-5}$); the common slope with model intercepts is 0.736 [0.670, 0.824], against 1.366 [1.264, 1.672] over the 24 1--1.5B runs at the three main rates of Appendix~\ref{app:lrext}; adding the OLMo-2 run at $3\times10^{-5}$ of Table~\ref{tab:lrext} (25 runs) gives 1.316 [1.216, 1.615].
With the batch size fixed at 64, these runs do not identify the batch exponent $c$ of \S\ref{sec:jitter-batch}.

\paragraph{Tracking.}
SSF is more accurate than GLMM-AR1 in all ten 3B runs (1.009 to 1.020): pooled, SSF/GLMM-AR1 is 1.014 [1.009, 1.019] (run-cluster bootstrap [1.010, 1.018]; random effects 1.013 [1.010, 1.016]), and the per-run interval is above 1 in nine runs (the lower bound for Qwen2.5-3B at $2\times10^{-6}$ is 0.99999).
The edge holds at every learning rate (pooled over the two models 1.014 at $2\times10^{-6}$, 1.014 at $10^{-5}$ constant with two seeds, 1.013 at $3\times10^{-5}$, 1.014 under cosine decay) and varies between the two seeds of one configuration (1.009 and 1.019 for Qwen2.5-3B, 1.020 and 1.010 for Llama-3.2-3B).
SSF is also more accurate than the best of our own baselines in every run, by 1.043 to 1.144, and its 90\% PIT coverage is 0.897 to 0.903.
Modelling the jitter gains more where it is larger: SSF/SSF-T0 is 1.059 to 1.114 at constant rates of $10^{-5}$ and above, 0.999 [0.995, 1.003] (Qwen2.5-3B) and 1.016 (Llama-3.2-3B) at $2\times10^{-6}$, and 1.018 and 1.022 under cosine decay.
These runs cover two models, three learning rates and two seeds at one batch size, so they check the direction of the 1--1.5B results at 3B, not their size across settings.

\subsection{Replication at 7B}
\label{app:7b}

\paragraph{Design.}
We train twelve runs with 7B base models of two families on the 1--1.5B recipe (2500 steps, batch 64, every other training setting as in the 1--1.5B runs), nine on the 20k pool and three on the 5k pool; ten of them repeat a 1--1.5B run and change only the model.
Seven 20k-pool runs use OLMo-2-7B: four at a constant $\eta = 10^{-5}$ with data-order seeds 3, 5, 6 and 7, one each at a constant $3\times10^{-5}$ and $2\times10^{-6}$, and one with cosine decay from $10^{-5}$ (seed 3).
Their 1B partners are runs 15 and 16 of Table~\ref{tab:runs}, the seed-5 and seed-6 runs of Appendix~\ref{app:seeds} and the $3\times10^{-5}$ run of Appendix~\ref{app:lrext}; the seed-7 run has no 1B partner, and the $2\times10^{-6}$ run is compared with the seed-5 1B run at that rate (Appendix~\ref{app:seeds}).
Two 20k-pool runs use Qwen2.5-7B (\texttt{Qwen/Qwen2.5-7B}), constant and cosine at $10^{-5}$ with seed 3, and repeat runs 19 and 20 of Qwen2.5-1.5B; both models tokenize the pool identically, and the 7B model has an untied output layer.
The three 5k-pool runs use cosine decay from $10^{-5}$: OLMo-2-7B with data-order seeds 3 and 5 and Qwen2.5-7B with seed 3. They repeat run 18 of Table~\ref{tab:runs}, the seed-5 OLMo-2-1B 5k-pool cosine run of Appendix~\ref{app:seeds} and run 22, and see the same data stream as these partners.
From the constant-LR OLMo-2-7B runs with seeds 3 and 5 we branch a WSD run that restarts at step 2000 and decays $\eta$ linearly to zero, as in \S\ref{sec:jitter-setup}.
From the step-2000 state of the seed-3 run we also train the cooldown forks of Appendix~\ref{app:cooldown} (three more WSD cooldowns and two constant-$\eta$ branches with new data orders, and a same-order replay of the WSD branch) and the mechanism forks of \S\ref{sec:jitter-mechanism}.
The 7B model is the 1124 release of OLMo-2 and our 1B model the 0425 release, so scale and release change together.
The 7B runs were trained on two A100 GPUs with fully sharded data parallelism, with the same global batch and the same examples in the same order.
Over 130 steps of the 1B recipe, this setup differs from our single-GPU trainer by at most 0.0022 (relative) in training loss and 0.0044 in gradient norm, against 0.0022 and 0.0040 between two runs on our own hardware, and sampling one checkpoint on either setup gives mean pass rates that differ by 0.0010 [$-$0.0017, 0.0038].
The runs are scored with the unchanged scoring code and protocol of \S\ref{sec:protocol}, including the dense WSD window of \S\ref{sec:jitter-schedule}; eleven runs include the same-checkpoint control of 32 fresh samples per item at steps 1250, 1875 and 2500 (the 5k-pool OLMo-2 seed-5 run has no fresh draws).
SSF is compared with all 15 online baselines; KGPS-pub-g, whose stand-in needs the model's parameter count, was scored in a second pass that reproduced the 1B reference bit for bit, and for Qwen2.5-7B, whose training recorded no count, it uses the nominal $7.6156\times10^{9}$.
GLMM-AR1 keeps the better of a warm-start and a default-start fit at every checkpoint, as everywhere in the paper (Appendix~\ref{app:comparators}); at 7B this changes its factor by at most 0.02\%.
The 7B runs were scored on a different machine from ours; there, rescoring our stored OLMo-2-1B seed-3 run reproduces its SSF/GLMM-AR1 (1.019) to a relative $5\times10^{-7}$ and the scores of SSF and the other baselines to $2.3\times10^{-5}$, except warm-start-only GLMM-AR1 fits, which the paper does not use and which differ by up to 0.53\%.
Table~\ref{tab:7b} gives the per-run results next to the matched 1--1.5B runs.

\begin{table*}[t]
\centering
\footnotesize
\setlength{\tabcolsep}{3pt}
\resizebox{\textwidth}{!}{%
\begin{tabular}{@{}lccccccccc@{}}
\toprule
$\eta$, schedule, seed & Share & $\tau^2_{\mathrm{eff}}$ & \shortstack{Same\\/ adj.} & $F_{\mathrm{SSF}}$ & SSF/GLMM-AR1 & \shortstack{SSF/\\best own} & \shortstack{SSF/\\SSF-T0} & \shortstack{1B: SSF/\\GLMM-AR1} & \shortstack{7B/1B\\$\tau^2_{\mathrm{eff}}$} \\
\midrule
\multicolumn{10}{@{}l}{\emph{OLMo-2-7B, 20k pool (1B: OLMo-2-1B)}} \\
$10^{-5}$, constant, 3 & 0.972 & 0.453 [0.403, 0.507] & $-$0.031 & 2.868 & 1.014 [1.004, 1.025] & 1.120 & 1.080 & 1.019 & 1.97 \\
$10^{-5}$, constant, 5 & 0.993 & 0.451 [0.405, 0.500] & $-$0.003 & 2.889 & 1.002 [0.996, 1.008] & 1.125 & 1.084 & 1.013 & 1.70 \\
$10^{-5}$, constant, 6 & 0.992 & 0.426 [0.379, 0.476] & 0.061 & 2.819 & 1.003 [0.996, 1.010] & 1.122 & 1.062 & 1.009 & 1.83 \\
$10^{-5}$, constant, 7 & 0.995 & 0.410 [0.360, 0.457] & 0.012 & 2.900 & 1.004 [0.995, 1.012] & 1.099 & 1.055 & -- & -- \\
$3\times10^{-5}$, constant, 3 & 1.032 & 0.656 [0.597, 0.713] & $-$0.016 & 2.465 & 1.005 [0.998, 1.011] & 1.160 & 1.104 & 1.012 & 1.51 \\
$2\times10^{-6}$, constant, 3 & 0.818 & 0.126 [0.102, 0.147] & 0.047 & 4.616 & 1.011 [1.001, 1.020] & 1.053 & 1.008 & 1.015$^{*}$ & 6.02$^{*}$ \\
$10^{-5}$, cosine, 3 & 0.687 & 0.137 [0.110, 0.168] & 0.150 & 3.637 & 1.017 [1.010, 1.026] & 1.067 & 1.019 & 1.007 & 2.21 \\
\multicolumn{10}{@{}l}{\emph{Qwen2.5-7B, 20k pool (1B: Qwen2.5-1.5B)}} \\
$10^{-5}$, constant, 3 & 1.003 & 0.399 [0.355, 0.439] & $-$0.037 & 2.863 & 1.007 [1.000, 1.013] & 1.111 & 1.065 & 1.011 & 1.19 \\
$10^{-5}$, cosine, 3 & 0.718 & 0.135 [0.110, 0.157] & $-$0.027 & 3.537 & 1.017 [1.009, 1.024] & 1.071 & 1.022 & 1.010 & 1.44 \\
\multicolumn{10}{@{}l}{\emph{5k pool (1B: OLMo-2-1B, Qwen2.5-1.5B)}} \\
OLMo-2-7B: $10^{-5}$, cosine, 3 & 0.796 & 0.211 [0.177, 0.253] & 0.008 & 3.229 & 1.046 [1.038, 1.055] & 1.126 & 1.074 & 1.047 & 1.84 \\
OLMo-2-7B: $10^{-5}$, cosine, 5 & 0.777 & 0.217 [0.174, 0.253] & -- & 3.191 & 1.041 [1.031, 1.049] & 1.118 & 1.057 & 1.028 & 2.26 \\
Qwen2.5-7B: $10^{-5}$, cosine, 3 & 0.809 & 0.159 [0.129, 0.185] & 0.070 & 3.323 & 1.038 [1.029, 1.046] & 1.083 & 1.059 & 1.048 & 0.95 \\
\midrule
\multicolumn{10}{@{}l}{\emph{Pooled}} \\
OLMo-2-7B, 20k pool (7 runs) & -- & -- & 0.013 & 3.108 & 1.008 [1.003, 1.013] & 1.106 & 1.058 & 1.013 [1.003, 1.022] & -- \\
Qwen2.5-7B, 20k pool (2 runs) & -- & -- & -- & 3.182 & 1.012 [1.006, 1.017] & 1.091 & 1.043 & 1.011 [1.004, 1.017] & -- \\
20k pool (9 runs) & -- & -- & -- & 3.125 & 1.009 [1.005, 1.013] & 1.103 & 1.055 & -- & -- \\
5k pool (3 runs) & -- & -- & -- & 3.247 & 1.042 [1.036, 1.047] & 1.109 & 1.063 & 1.041 [1.032, 1.051] & -- \\
\bottomrule
\end{tabular}}
\caption{Replication at 7B: twelve runs of two families (nine on the 20k pool, three on the 5k pool; batch 64; seed: data order). Share: line-based nugget share; $\tau^2_{\mathrm{eff}}$ with 95\% item-bootstrap interval; Same / adj.: semivariance between two reads of one checkpoint over that between adjacent checkpoints (steps 1250, 1875, 2500; point; only the intervals of OLMo-2 seed 6 and Qwen2.5 constant exclude 0); SSF/GLMM-AR1: best-of GLMM-AR1 fit, 95\% item bootstrap; SSF/best own: best of WK-F, LCB2F and BBH-L in that run (WK-F, except BBH-L at $2\times10^{-6}$; every interval above 1). 1B: the 1--1.5B run with the same recipe and data order ($^{*}$the 1B run at $2\times10^{-6}$ has seed 5); 7B/1B $\tau^2_{\mathrm{eff}}$: ratio of the whole-run values of the 7B run and its 1B partner on the same items and checks. SSF's 90\% coverage is 0.896--0.910 in every run. Pooled: geometric mean over runs, 95\% item bootstrap for SSF/GLMM-AR1 (random effects: 1.0074 [1.0018, 1.0131] for OLMo-2-7B on the 20k pool, 1.0085 [1.0038, 1.0133] for the nine 20k-pool runs, 1.0418 [1.0308, 1.0529] for the three 5k-pool runs); in the 1B column the pooled rows pool the six OLMo-2-1B and the two Qwen2.5-1.5B partners on the 20k pool and the three partners on the 5k pool. --: not measured (no fresh draws), no 1B partner (seed 7) or not pooled.}
\label{tab:7b}
\end{table*}

\paragraph{Jitter.}
At a constant $\eta = 10^{-5}$ the line-based nugget share is 0.972--0.995 for OLMo-2-7B (pooled over the four seeds 0.988 [0.968, 1.007]) and 1.003 for Qwen2.5-7B (Qwen2.5-1.5B: 0.929; Qwen2.5-3B: 0.975).
The semivariance between two reads of one checkpoint is 0.013 [$-$0.005, 0.030] of that between adjacent checkpoints pooled over the seven 20k-pool OLMo-2-7B runs, $-$0.037 and $-$0.027 for the two 20k-pool Qwen2.5-7B runs, and 0.008 and 0.070 for the OLMo-2-7B seed-3 and Qwen2.5-7B 5k-pool runs; only two of the eleven per-run intervals exclude 0, one on each side (OLMo-2 seed 6, 0.061 [0.018, 0.106]; Qwen2.5 constant, $-$0.037 [$-$0.075, $-$0.004]), so the change between neighbours again belongs to the checkpoint.
On the 5k pool under cosine decay the line-based share is 0.777--0.809 at 7B (1--1.5B partners: 0.694--0.837), and $\tau^2_{\mathrm{eff}}$ is larger at 7B for OLMo-2 (1.84 and 2.26 times that of the 1B partner) and about equal for Qwen2.5 (0.95).
On the 20k pool, jitter is larger at 7B in both families, more so for OLMo-2, whose 7B and 1B models also come from different releases (1124 and 0425).
On the same items and checks, $\tau^2_{\mathrm{eff}}$ at $10^{-5}$ is 1.97 [1.71, 2.32], 1.70 [1.46, 1.96] and 1.83 [1.55, 2.24] times that of the matched OLMo-2-1B run (seeds 3, 5 and 6; geometric mean 1.83), and 2.33, 1.98 and 2.06 times on the 206, 204 and 203 items whose mean pass rate is between 0.1 and 0.9 in both models, away from the floor and ceiling.
For Qwen2.5 the constant-LR ratio is 1.19 [1.06, 1.33] (1.28 [1.11, 1.50] on 396 such items), so $\tau^2_{\mathrm{eff}}$ grows from 0.336 at 1.5B and 0.362 at 3B to 0.399 at 7B.
Across the four OLMo-2-7B seeds at $10^{-5}$, $\tau^2_{\mathrm{eff}}$ varies little (0.410--0.453; standard deviation of its log 0.047).
Greedy verdicts flip between adjacent checkpoints for 16.8\% and 16.6\% of items at 7B (OLMo-2 seeds 3 and 5), against 12.4\% and 11.5\% at 1B.

\paragraph{Learning rate and schedule.}
For OLMo-2-7B, $\tau^2_{\mathrm{eff}}$ is 0.126, 0.435 (geometric mean of the four seeds) and 0.656 at $\eta = 2\times10^{-6}$, $10^{-5}$ and $3\times10^{-5}$, and the line-based share is 0.818, 0.972--0.995 and 1.032.
The point estimates rise concavely in log-log, as at 1--3B: the local slope is 0.77 [0.68, 0.89] from $2\times10^{-6}$ to $10^{-5}$ and 0.37 [0.27, 0.46] from $10^{-5}$ to $3\times10^{-5}$ (item bootstrap; [0.50, 1.03] and [$-$0.01, 0.76] when the 1B between-seed spread is added, so with one run each at $2\times10^{-6}$ and $3\times10^{-5}$ the curvature is uncertain).
The least-squares slope over the six constant-LR runs is 0.632 [0.571, 0.716], below the common slope at 3B, 0.736 [0.670, 0.824], and over the 24 1--1.5B runs, 1.366 [1.264, 1.672] (\S\ref{app:3b}).
As at 3B, the curve is flatter in part because jitter at the lowest rate is relatively larger: on the same items and checks the 7B run at $2\times10^{-6}$ has 6.02 [2.89, 25.5] times the $\tau^2_{\mathrm{eff}}$ of the 1B run at that rate (different seeds), against 1.83 at $10^{-5}$ and 1.51 [1.33, 1.70] at $3\times10^{-5}$; at $2\times10^{-6}$ the 7B run also fits its training data far better (mean training loss over steps 2000--2500 0.015, against 0.117).
With the batch size fixed at 64, these runs do not identify the batch exponent $c$ of \S\ref{sec:jitter-batch}.
Under cosine decay on the 20k pool the share is 0.687 (OLMo-2-7B) and 0.718 (Qwen2.5-7B), against 0.548 and 0.652 for the 1--1.5B partners, and in the last quarter the nugget is 0.038 of the constant-LR run's for OLMo-2-7B (OLMo-2-1B: 0.065) and $-$0.037 for Qwen2.5-7B (Qwen2.5-1.5B: $-$0.002).
In the last part of the WSD cooldown the nugget falls to 0.031 [$-$0.046, 0.112] of the constant-LR parent's (pooled over the branches of the seed-3 and seed-5 runs; 1B seed 3: 0.079), and to 0.008 [$-$0.045, 0.074] pooled over the four cooldowns with different data orders from the seed-3 state; the two constant-$\eta$ branches keep 0.97 [0.68, 1.50] of it.
In this window greedy verdicts flip at 0.43--0.51 of the parent's rate in the six cooldown branches (1B seed 3: 0.62) and at 0.98 and 1.04 in the two constant branches.

\paragraph{Forks.}
From the step-2000 state of the seed-3 run, the cooldown forks end apart by 0.45 [0.38, 0.54] of the spread between the constant-$\eta$ branches (1--1.5B: 0.30--0.45), and data order sets about 0.86 of the cooldown spread (1--1.5B: about nine tenths; Appendix~\ref{app:cooldown}, last column of Table~\ref{tab:cooldown}).
The 125-step mechanism forks show the same contrast as at 1B (Appendix~\ref{app:mechanism}, last column of Table~\ref{tab:mechanism}; 90\% intervals): a same-order replay regenerates 0.028 [$-$0.020, 0.075] of the jitter, a $10^{-7}$ weight perturbation 0.092 [0.035, 0.152] and a new order of the same examples 0.770 [0.598, 0.958], and two bf16 roundings of one state differ by 0.014 [$-$0.005, 0.035].
Over 500 steps the same-order forks drift apart (replay pair 1.055 [0.827, 1.301] of the reference at step 2500).
A dense window on the replay (Appendix~\ref{app:dense}) shows jitter that decorrelates more slowly than at 1B ($\kappa(100) = 0.110$, 90\% interval [0.039, 0.159]; $h_{90} = 95.0$ steps, OLMo-2-1B 62.3), so at 7B evaluated checkpoints 125 steps apart may still share a small part of their jitter; this rests on one window, which fails our continuity check.
All fork results at 7B rest on one parent, one branch point and one replicate pair per kind.

\paragraph{Tracking.}
SSF is more accurate than each of the 15 online baselines in all twelve runs, and GLMM-AR1 is the strongest of them in every run.
$F_{\mathrm{SSF}}$ is 3.125 [3.013, 3.247] pooled over the nine 20k-pool runs; SSF beats the best of our own baselines by 1.103 [1.090, 1.114] (1.053--1.160 per run), and its 90\% coverage is 0.896--0.903.
Over the three 5k-pool runs $F_{\mathrm{SSF}}$ is 3.247 [3.137, 3.360], SSF beats the best of our own baselines by 1.109 [1.088, 1.129], and its coverage is 0.903--0.910.
Modelling the jitter gains more than at 1B where the jitter is large: SSF/SSF-T0 is 1.055--1.104 at constant rates of $10^{-5}$ and above, and 1.008--1.022 at $2\times10^{-6}$ and under cosine decay on the 20k pool (1.055 [1.050, 1.060] over the nine 20k-pool runs; 1.031 and 1.036 over the OLMo-2-1B and Qwen2.5-1.5B partners, 1.044 over the 26 main runs); on the 5k pool, where cosine runs keep a share of 0.777--0.809, it is 1.057--1.074 (1.063 [1.055, 1.070]; 1B partners 1.044 [1.037, 1.052]).
SSF stays ahead of GLMM-AR1 in all nine 20k-pool runs, by less than at 1B for OLMo-2 and by about as much as at 1.5B for Qwen2.5: 1.008 [1.003, 1.013] for OLMo-2-7B and 1.012 [1.006, 1.017] for Qwen2.5-7B, and 1.002--1.017 per run.
The per-run interval lies above 1 in four runs (OLMo-2 seed 3 and $2\times10^{-6}$, both cosine runs) and has lower bound 1.000 in one (Qwen2.5 constant); it includes 1 in the other four, all constant-LR OLMo-2 runs, and over the four OLMo-2 seeds at $10^{-5}$ the edge is 1.006 [1.000, 1.012] (random effects [0.997, 1.013]).
The ten 3B runs give 1.014 [1.009, 1.019]; the 7B ratio is below its 1--1.5B partner's in six of the eight 20k-pool pairs and above it in both cosine pairs.
On the 5k pool SSF is the most accurate of all 16 methods in each run (SSF/GLMM-AR1 1.038--1.046 per run, every interval above 1).
Pooled, SSF/GLMM-AR1 is 1.009 [1.005, 1.013] on the 20k pool (nine runs; random effects 1.0085 [1.0038, 1.0133]; 1--1.5B partners 1.013 [1.003, 1.022] for the six OLMo-2-1B runs and 1.011 [1.004, 1.017] for the two Qwen2.5-1.5B runs) and 1.042 [1.036, 1.047] on the 5k pool (three runs; random effects 1.0418 [1.0308, 1.0529]; 1--1.5B partners 1.041 [1.032, 1.051]).
Eleven of the twelve runs can also be tracked from the base model, as in the From-base column of Table~\ref{tab:main} (Appendix~\ref{app:robust}); the Qwen2.5-7B constant run has no base-model samples on the evaluation set.
Tracked this way, SSF leads GLMM-AR1 over the eight 20k-pool runs by 1.0155 [1.0119, 1.0195] on the same checkpoints as at the usual start (above 1 in all eight, with every interval above 1), and by 1.0145 [1.0105, 1.0186] with step 125 included (above 1 in all eight; random effects 1.0139 [1.0089, 1.0189]); with step 125 included, SSF is the most accurate of the 16 methods ($F$ 2.727, GLMM-AR1 2.688).
Over all eleven runs, with the three 5k-pool runs added, SSF leads by 1.0234 [1.0201, 1.0271] on the same checkpoints, with all eleven intervals above 1, and by 1.0215 [1.0179, 1.0254] with step 125 included, above 1 in all eleven.
$F_{\mathrm{SSF}}$ is lower than at 1B; the plain estimate it is measured against depends on accuracy (mean pass rate 0.28 at 7B and 0.15 at 1B for OLMo-2, 0.50 and 0.38 for Qwen2.5) and the jitter is larger, so $F$ is not comparable across model sizes.

\paragraph{Accuracy.}
At step 2500 the OLMo-2-7B runs at a constant $10^{-5}$ reach a mean pass@1 of 0.271--0.280 on the 900 items (0.196 at $3\times10^{-5}$, 0.326 at $2\times10^{-6}$ and 0.325 under cosine decay), and the WSD branches 0.293 and 0.297.
The weight average of the last 8 checkpoints beats the final checkpoint in all six constant-LR OLMo-2-7B runs: by $+2.36$ [1.56, 3.26], $+3.97$ [3.11, 4.90], $+2.50$ [1.63, 3.30] and $+2.95$ [2.14, 3.92] points at $10^{-5}$ (seeds 3, 5, 6 and 7), $+5.10$ [4.12, 6.25] at $3\times10^{-5}$ and $+1.52$ [0.81, 2.12] at $2\times10^{-6}$ (95\% intervals; 1B seed 3: $+1.20$ [0.59, 1.84]).
Training loss over steps 2000--2500 is 0.018--0.019 at $10^{-5}$, against 0.026--0.027 for the matched 1B runs.

Across these twelve runs of two families, the picture from 1--3B holds at 7B: checkpoint jitter is clearly present (line-based nugget share 0.687--1.032 in every run), and SSF leads GLMM-AR1 in all twelve.
How large the lead is depends on the pipeline: at the usual start, under cosine decay from $10^{-5}$ with seed 3, moving from the 20k to the 5k pool raises SSF/GLMM-AR1 from 1.017 to 1.046 for OLMo-2-7B and from 1.017 to 1.038 for Qwen2.5-7B, and from 1.007 to 1.047 and from 1.010 to 1.048 for their 1--1.5B partners, while changing the model size within a pool changes it by 0.001--0.010.
In these matched runs, SSF's lead varies more across data pools than across model sizes in both families.

\subsection{Single-epoch training and new tasks}
\label{app:single}

\paragraph{Design.}
The main runs see their pool 8 times (20k) or 32 times (5k).
To test whether jitter and SSF's gains need repeated data, five further runs see each example once.
Their pool has 160k MetaMathQA examples, built with the recipe of Appendix~\ref{app:setup-data} (it contains the 20k and 5k pools); dropped and unusable records make one to three examples recur at the last step, and every other example is seen once.
Three runs hold $\eta = 10^{-5}$ constant after the 75-step warm-up for 2500 steps of 64 examples, as the main constant-LR runs do (base Qwen2.5-1.5B with data-order seeds 5 and 6, base Llama-3.2-1B with seed 5); each has a WSD branch from its step-2000 state, as in Appendix~\ref{app:setup-train}.
Two follow a standard single-epoch recipe: batch 128, peak $\eta = 2\times10^{-5}$ after a 38-step warm-up, cosine decay to 0 at step 1250 (Qwen2.5-1.5B and Llama-3.2-1B, seed 5, the same example order as the seed-5 constant runs).
Every run saves a checkpoint every 8000 examples (125 steps at batch 64, 62.5 at batch 128), so all have the 19 scored checkpoints of the main runs, and a cosine and a constant run with the same seed have seen the same examples at each checkpoint.
On the 900 items of the main evaluation set, sampling, grading, the 64-sample start checkpoint and the same-checkpoint control (32 fresh samples at the 10th, 15th and 20th checkpoint) are as in the main runs.
Each checkpoint is also evaluated on R300, 300 Reasoning Gym items, 30 from each of 10 generators that the main set does not use (base conversion, calendar arithmetic, complex arithmetic, bit counting, decimal arithmetic, leg counting, letter counting, number sorting, power function, time intervals), with no item duplicated from the main set; R300 has 16 samples per item at every checkpoint, including the start one.
The models never solve 21--22\% (Qwen2.5) and 46\% (Llama-3.2) of the R300 items at any checkpoint.
Scoring uses the unchanged code and protocol of \S\ref{sec:protocol}.
SSF is compared with every method of Table~\ref{tab:main} (per run: Tables~\ref{tab:perrun_other} and~\ref{tab:perrun_second}).

\begin{table*}[t]
\centering
\footnotesize
\resizebox{\textwidth}{!}{%
\begin{tabular}{@{}lccccc@{}}
\toprule
 & \multicolumn{3}{c}{constant $10^{-5}$, batch 64} & \multicolumn{2}{c}{cosine $2{\times}10^{-5}$, batch 128} \\
 & Qwen s5 & Qwen s6 & Llama s5 & Qwen s5 & Llama s5 \\
\midrule
$\tau^2_{\mathrm{eff}}$ & 0.190 [0.166, 0.213] & 0.184 [0.152, 0.211] & 0.157 [0.129, 0.185] & 0.100 [0.079, 0.124] & 0.042 [0.019, 0.066] \\
\quad 8-epoch run & 0.336 & 0.336 & 0.304 & 0.094 & 0.101 \\
Nugget share & 1.026 & 0.992 & 0.811 & 0.932 & 0.336 \\
$\tau^2_{\mathrm{eff}}$ on R300 & 0.082 [0.048, 0.119] & 0.072 [0.037, 0.112] & 0.073 [0.016, 0.125] & 0.044 [0.008, 0.084] & 0.131 [0.065, 0.198] \\
\midrule
$F_{\mathrm{SSF}}$ & 4.433 & 4.509 & 4.268 & 5.200 & 4.442 \\
SSF/GLMM-AR1 & 0.993 & 0.991 & 1.016 & 1.016 & 1.021 \\
SSF/best own & 1.078 & 1.079 & 1.116 & 1.112 & 1.115 \\
R300: SSF/GLMM-AR1 & 1.005 & 0.975 & 1.130 & 1.008 & 1.066 \\
R300: SSF/best own & 1.086 & 0.937 & 1.009 & 1.090 & 0.975 \\
SSF 90\% coverage & 0.898 & 0.903 & 0.900 & 0.903 & 0.902 \\
\midrule
final pass@1 & 0.348 & 0.349 & 0.138 & 0.378 & 0.162 \\
final pass@1, R300 & 0.144 & 0.153 & 0.038 & 0.162 & 0.043 \\
\bottomrule
\end{tabular}}
\caption{Single-epoch runs (160k examples, each seen once). $\tau^2_{\mathrm{eff}}$ (95\% item-bootstrap intervals) and nugget share: line-based variogram of \S\ref{sec:jitter-def}, on the main 900-item set unless marked R300. 8-epoch run: the 20k-pool run of the same family and schedule type at $10^{-5}$, batch 64, seed 3 (Table~\ref{tab:runs}); for the cosine columns this is a different recipe. Best own: the best of WK-F, LCB2F and BBH-L. Ratios: sample-equivalent factors as in Table~\ref{tab:main}. Coverage: mean over 4 subsample seeds. Final pass@1: lenient, at the last checkpoint.}
\label{tab:single}
\end{table*}

\paragraph{Jitter without repeated data.}
Two reads of one checkpoint differ by 0.007 [$-0.052$, 0.059] of the adjacent-checkpoint change (five runs), as in the main runs, so the nugget is again a property of the checkpoints.
At a constant $10^{-5}$, $\tau^2_{\mathrm{eff}}$ is 0.157--0.190 (Table~\ref{tab:single}), 0.52--0.57 of the 8-epoch run of the same family; the noise of a log ratio of two single runs, about $\sqrt2 \cdot 0.165 = 0.23$ (OLMo-2-1B seed replicates, Appendix~\ref{app:batch}), is well below this factor of about two ($\log 0.55 = -0.60$).
The line-based share is 0.992 and 1.026 for Qwen2.5 and 0.811 for Llama-3.2, against a median of 0.975 in the 15 main runs at constant $\eta \ge 10^{-5}$.
So jitter does not need repeated examples; with 8 epochs it is about twice as large in these runs (the pools and seeds also differ).
On R300 every run also has a nugget whose interval excludes 0 ($\tau^2_{\mathrm{eff}}$ 0.044--0.131); R300's intervals are wide, as the items are few and mostly near the floor.

\paragraph{Decay.}
In the WSD branches, the nugget over steps 2313--2500 is 0.006 and 0.086 (Qwen2.5) and 0.406 [0.029, 1.077] (Llama-3.2) of the constant parent's over the same steps, 0.142 [$-0.101$, 0.408] pooled (0.046 in the main runs, \S\ref{sec:jitter-schedule}).
In the last quarter of the cosine recipe (steps 937--1250), the nugget is 0.042 [$-0.132$, 0.238] (Qwen2.5) and 0.052 [$-0.056$, 0.176] (Llama-3.2) of that of the constant run over the same examples (steps 1875--2500).
Over the whole run the cosine recipe has 0.100 and 0.042 in $\tau^2_{\mathrm{eff}}$, 0.53 and 0.27 of the seed-5 constant run (at a different learning rate and batch size).

\paragraph{Tracking on the main set.}
SSF reaches $F = 4.559$ [4.377, 4.783] and is more accurate than the best of our own baselines in all five runs (1.100 [1.081, 1.117]).
Against GLMM-AR1, the best published method in every run, the ratio is 1.007 [1.003, 1.012] (item bootstrap; a run-level random-effects model as in Appendix~\ref{app:units} gives 1.007 [0.989, 1.025] over these five runs): above 1 in three of the five runs (1.016--1.021) and 0.993 and 0.991 in the Qwen2.5 seed-5 and seed-6 constant runs; 1.000 [0.996, 1.005] at a constant rate and 1.018 [1.011, 1.025] under the cosine recipe.
This is smaller than the 1.018 [1.012, 1.024] of the 26 main runs, and modelling jitter gains less (SSF/SSF-T0 1.030 [1.024, 1.035], against 1.044); within these five runs, however, the ratio does not fall with jitter: the two cosine runs, with the least jitter, have the larger ratio (1.018 against 1.000).
SSF's 90\% intervals cover 0.898--0.903 of held-out counts.

\paragraph{Tracking on new tasks.}
On R300, SSF reaches $F = 5.546$ [5.231, 5.937] and SSF/GLMM-AR1 is 1.035 [1.011, 1.059] (run-level random effects: 1.028 [0.959, 1.102]; four of five runs above 1).
On these near-floor tasks the gain comes from pooling item history, which our own baselines share, and they are as accurate as SSF: SSF/best own is 1.018 [0.990, 1.045] (per run: Table~\ref{tab:perrun_second}).
On R300 the jitter term adds no accuracy beyond history pooling (SSF/SSF-T0 0.997 [0.990, 1.004]), although every run has a nugget whose interval excludes 0 (above).
R300 differs from the main set in its tasks, its many items at or near zero and its 16-sample start checkpoint; we did not test which of these matters. Coverage is 0.895--0.900.

\paragraph{Weight averaging.}
In the three constant-LR runs, the uniform weight average of the last 8 checkpoints beats the final one by 2.27--2.97 pass@1 points on the main set (95\% item-bootstrap intervals from 1.66 to 3.78), and the average of the last 4 by 1.64--2.52, as in the main runs (\S\ref{sec:practice}).
The last-8 average is within 0.34 points of the end of the matching WSD branch (0.377 vs 0.377, 0.376 vs 0.374, 0.161 vs 0.164).

These five runs come from two families with one or two seeds each.
They suggest that jitter, its near-removal on the main set late in cosine decay and SSF's calibration do not depend on repeated data (under WSD the pooled reduction is less certain, and Llama-3.2 keeps 0.406), and that SSF's edge over GLMM-AR1 is smaller and less certain without it (run-level interval [0.989, 1.025]); on the new tasks, near the floor, SSF's accuracy comes from history pooling, not from the jitter term.

\subsection{LoRA, a DPO start and EMA weights}
\label{app:c3}

\paragraph{Design.}
Three designs depart from the main constant-LR recipe (20k pool, 2500 steps of 64 examples, constant $\eta$ after a 3\% warm-up): in the adapter, with the learning rates usual for LoRA; in the start model; and in the evaluated weights.
All runs use data-order seed 5, the order of the fresh-seed full fine-tuning runs at $10^{-5}$ of Appendix~\ref{app:seeds} (also the $B = 64$ cells of Appendix~\ref{app:batch}); these two runs and their same-order repeats of Appendix~\ref{app:batch} are the four full fine-tuning references below.
Four LoRA \citep{Hu:2022:lora} runs train adapters on the attention and MLP projections of OLMo-2-1B and Qwen2.5-1.5B with the base weights frozen: rank 16 ($\alpha = 32$) at $\eta = 2\times10^{-4}$ and rank 64 ($\alpha = 128$) at $10^{-4}$.
Two runs fully fine-tune OLMo-2-0425-1B-DPO, the instruction- and preference-tuned (SFT, then DPO; \citealp{Rafailov:2023:dpo}) release of our OLMo-2 base model and the start model of our GRPO run (Appendix~\ref{app:rlreplay}), at $10^{-5}$ and $10^{-6}$; their same-order base-start partners are the seed-5 runs of Appendix~\ref{app:seeds} at $10^{-5}$ and $2\times10^{-6}$ (we have no base-start run at $10^{-6}$).
The two same-order repeats also keep a bias-corrected exponential moving average (EMA) of the weights from the end of warm-up (step 75), with decays 0.99 and 0.999 per step.
Scoring uses the unchanged code and protocol of \S\ref{sec:protocol}, every method of Table~\ref{tab:main} (KGPS-pub-g was not run on the DPO-start runs) and, except in the original seed-5 runs, the same-checkpoint control (32 fresh samples at the 10th, 15th and 20th checkpoint).
Table~\ref{tab:c3} gives the results.

\begin{table*}[t]
\centering
\footnotesize
\def\cc#1#2{\begin{tabular}[c]{@{}c@{}}#1\\\relax#2\end{tabular}}%
\resizebox{\textwidth}{!}{%
\begin{tabular}{@{}lcccccc@{}}
\toprule
 & \multicolumn{4}{c}{LoRA} & \multicolumn{2}{c}{DPO start (full FT)} \\
 & OLMo r16 & OLMo r64 & Qwen r16 & Qwen r64 & $10^{-5}$ & $10^{-6}$ \\
\midrule
Nugget share & \cc{0.880}{[0.795, 0.973]} & \cc{0.832}{[0.758, 0.895]} & \cc{0.982}{[0.921, 1.047]} & \cc{0.948}{[0.900, 0.995]} & \cc{1.020}{[0.966, 1.077]} & -- \\
$\tau^2_{\mathrm{eff}}$ & \cc{0.123}{[0.096, 0.151]} & \cc{0.137}{[0.113, 0.162]} & \cc{0.199}{[0.173, 0.226]} & \cc{0.217}{[0.185, 0.244]} & \cc{0.287}{[0.249, 0.322]} & \cc{$-$0.0056}{[$-$0.0193, 0.0084]} \\
\quad / full FT & \cc{0.489}{[0.391, 0.594]} & \cc{0.547}{[0.459, 0.653]} & \cc{0.603}{[0.521, 0.688]} & \cc{0.658}{[0.577, 0.736]} & \cc{1.084}{[0.909, 1.300]} & -- \\
Same / adjacent & \cc{0.086}{[$-$0.073, 0.252]} & \cc{0.006}{[$-$0.102, 0.122]} & \cc{0.020}{[$-$0.042, 0.099]} & \cc{$-$0.039}{[$-$0.095, 0.028]} & \cc{$-$0.059}{[$-$0.122, $-$0.002]} & -- \\
\midrule
$F_{\mathrm{SSF}}$ & \cc{5.616}{[5.091, 6.285]} & \cc{4.943}{[4.556, 5.400]} & \cc{4.208}{[3.949, 4.521]} & \cc{4.101}{[3.844, 4.429]} & \cc{3.631}{[3.381, 3.886]} & \cc{7.271}{[6.772, 7.899]} \\
SSF/GLMM-AR1 & \cc{1.004}{[0.992, 1.015]} & \cc{1.015}{[1.005, 1.025]} & \cc{1.043}{[1.030, 1.057]} & \cc{1.041}{[1.026, 1.052]} & \cc{1.005}{[0.997, 1.013]} & \cc{1.003}{[0.988, 1.021]} \\
SSF/best own & \cc{1.018}{[0.992, 1.042]} & \cc{1.042}{[1.019, 1.066]} & \cc{1.060}{[1.044, 1.077]} & \cc{1.077}{[1.054, 1.095]} & \cc{1.089}{[1.065, 1.110]} & \cc{1.062}{[1.035, 1.091]} \\
SSF/SSF-T0 & \cc{1.006}{[0.998, 1.013]} & \cc{1.014}{[1.008, 1.021]} & \cc{1.044}{[1.033, 1.057]} & \cc{1.040}{[1.029, 1.050]} & \cc{1.039}{[1.027, 1.052]} & \cc{1.007}{[1.001, 1.012]} \\
SSF 90\% coverage & 0.897 & 0.895 & 0.898 & 0.897 & 0.900 & 0.901 \\
\bottomrule
\end{tabular}}
\caption{LoRA runs and full fine-tuning from OLMo-2-0425-1B-DPO (DPO start; 20k pool, 2500 steps, batch 64, constant $\eta$, seed 5). r16: rank 16 at $\eta = 2\times10^{-4}$; r64: rank 64 at $10^{-4}$. Nugget share (line-based) and $\tau^2_{\mathrm{eff}}$: variogram of \S\ref{sec:jitter-def}. / full FT: ratio of $\tau^2_{\mathrm{eff}}$ (paired replicates) to the mean of the family's two full fine-tuning references at $10^{-5}$ (LoRA) or to the same-order base-start run (DPO, $10^{-5}$). Same / adjacent: semivariance between two reads of one checkpoint over that between adjacent checkpoints. --: interval uninformative, as the run has no detectable nugget (see text). Best own: best of WK-F, LCB2F and BBH-L. Intervals: 95\% item bootstrap. Coverage: mean over 4 subsample seeds.}
\label{tab:c3}
\end{table*}

\paragraph{LoRA: jitter.}
All four LoRA runs jitter: every $\tau^2_{\mathrm{eff}}$ interval excludes 0, and the line-based share is 0.880 and 0.832 for OLMo-2 and 0.982 and 0.948 for Qwen2.5 (rank 16, rank 64).
Two reads of one checkpoint differ by $-0.039$ to 0.086 of the adjacent change, and every interval includes 0, so the nugget again belongs to the checkpoints.
The jitter is smaller than with full fine-tuning at $10^{-5}$: $\tau^2_{\mathrm{eff}}$ is 0.571 [0.522, 0.621] times the mean of the family's two references (geometric mean over the four runs; 0.517 for OLMo-2, 0.630 for Qwen2.5).
This exceeds the run-to-run noise: the two references differ by a ratio of 0.89 (OLMo-2) and 0.97 (Qwen2.5), and the noise of a log ratio of two single runs, about $\sqrt2 \cdot 0.165 = 0.23$ (Appendix~\ref{app:batch}), is well below $|\log 0.571| = 0.56$.
The two LoRA settings (rank 16 at $2\times10^{-4}$, rank 64 at $10^{-4}$) differ little.
The nugget $g_0$ falls by about the same factor (0.580 [0.528, 0.635]), while the mean $p^2(1-p)^2$ changes little (1.016 [0.995, 1.041]; Qwen2.5 1.042 [1.018, 1.068]), so the drop is not an effect of accuracy.
The learning rates are the usual ones for each method, not matched, so this compares recipes, not update sizes.

\paragraph{LoRA: tracking.}
SSF reaches $F = 4.678$ [4.476, 4.934] pooled, against 3.641 [3.495, 3.801] for the four full fine-tuning references, consistent with less jitter letting pooling over checkpoints replace more samples (as in \S\ref{app:code}); the runs may also differ in accuracy and persistent change, which we do not compare.
It is more accurate than the best of our own baselines by 1.049 [1.034, 1.061] (references: 1.092 [1.076, 1.105]); the interval excludes 1 in three runs and includes it in the OLMo-2 rank-16 run.
GLMM-AR1 is the best published method in every run.
SSF/GLMM-AR1 is 1.026 [1.019, 1.033] pooled (item bootstrap; a run-level random-effects model as in Appendix~\ref{app:units} gives 1.025 [0.995, 1.056] over these four runs; references: 1.013 [1.006, 1.020]), above 1 in all four runs and with an interval above 1 in three.
Modelling jitter gains less than with full fine-tuning (SSF/SSF-T0 1.026 [1.021, 1.032] against 1.045 [1.037, 1.052]); SSF's 90\% coverage is 0.895--0.898.

\paragraph{DPO start.}
At $10^{-5}$, SFT from the DPO model jitters about as much as from the base model: $\tau^2_{\mathrm{eff}}$ is 0.287 [0.249, 0.322] against 0.265 [0.229, 0.306] for the same-order base-start run, a ratio of 1.084 [0.909, 1.300], and the line-based share is 1.020 [0.966, 1.077].
Its nugget $g_0$ is 1.355 [1.121, 1.662] times larger, mostly because more of its pass rates lie away from 0 and 1 (mean $p^2(1-p)^2$ 1.249 [1.159, 1.340] times; $\tau^2_{\mathrm{eff}}$ 1.084 times).
Two reads of one checkpoint differ by $-0.059$ [$-0.122$, $-0.002$] of the adjacent change, an interval just below 0; evaluation noise beyond binomial sampling would make it positive, so we detect none.
Pooled over all eight runs of this appendix with a control (the four LoRA runs, the two DPO-start runs and the two same-order repeats), this ratio is 0.006 [$-0.024$, 0.033], as in the main runs (0.018, \S\ref{sec:jitter-size}).
At $10^{-6}$ we detect no nugget: $\tau^2_{\mathrm{eff}} = -0.0056$ [$-0.0193$, 0.0084].
Its share ($-0.248$ [$-1.606$, 0.234]) and same-checkpoint ratio (1.006 [$-7.542$, 15.163]) have uninformative intervals, as the nugget is near 0, and we do not interpret them.
The base-start partner at $2\times10^{-6}$ has 0.0210 [0.0049, 0.0386] (the 0.0017 of Appendix~\ref{app:rl} is the mean of five other runs in a 14-column design); with no base-start run at $10^{-6}$, these runs cannot tell whether the start model matters at that rate.
So the DPO start does not remove jitter at $10^{-5}$, and SFT from the start model of our GRPO run, at that run's learning rate, shows no detectable nugget, like our held-out GRPO run over its first 650 steps (Appendix~\ref{app:rl}) and the replayed run's rollouts (Appendix~\ref{app:rlreplay}).
From the DPO start, SSF stays ahead of our own baselines (1.089 [1.065, 1.110] and 1.062 [1.035, 1.091]), and its coverage is 0.900 and 0.901.
It is level with GLMM-AR1, the best published method in both runs: 1.005 [0.997, 1.013] and 1.003 [0.988, 1.021], pooled 1.004 [0.996, 1.013] (run-level random effects: 1.005 [0.963, 1.049]; base-start run at $10^{-5}$: 1.013 [1.003, 1.022]).

\paragraph{EMA weights: jitter.}
The EMA weights were evaluated at the last 8 regular checkpoints only (steps 1625--2500), with the main sampling and the same items; the raw weights of the same steps are the paired reference.
On this window the variogram uses lags 1--7 and includes the first checkpoint (main protocol: lags 1--8, start column left out); the raw $\tau^2_{\mathrm{eff}}$ is 0.280 (OLMo-2) and 0.338 (Qwen2.5) here.
Decay 0.99 has a time constant of about 100 steps, longer than the about 55 steps in which 90\% of the jitter decorrelates at $10^{-5}$ (\S\ref{sec:jitter-size}).
It cuts the semivariance between adjacent checkpoints, $\gamma(1)$, to 0.193 [0.093, 0.304] (OLMo-2) and 0.257 [0.194, 0.331] (Qwen2.5) of the raw weights' (pooled as the ratio of the two runs' means, 0.237 [0.184, 0.288]).
The line-based $\tau^2_{\mathrm{eff}}$ falls to 0.158 [0.015, 0.303] and 0.256 [0.156, 0.378] of raw (pooled 0.211 [0.126, 0.318]), but the intercept of a quadratic variogram fit is indistinguishable from 0 on both EMA series at this decay (it is not on the raw ones), so $\gamma(1)$ is the primary number for both decays.
Decay 0.999 has a time constant of about 1000 steps, longer than the 875-step window, and leaves the adjacent-checkpoint semivariance indistinguishable from 0: $\gamma(1)$ is 0.009 [$-0.072$, 0.094] and 0.019 [$-0.033$, 0.067] of the raw value (pooled 0.016 [$-0.031$, 0.062]).
The line fit is unreliable for this smooth, trending series (absolute $\tau^2_{\mathrm{eff}}$ $-0.025$ and 0.009 with decay 0.999, both intervals include 0).
Per adjacent pair of checkpoints, greedy verdicts flip for 11.9\% and 19.5\% of items on average with the raw weights, 9.1\% and 13.9\% with decay 0.99 and 3.8\% and 6.0\% with 0.999.
The EMA weights also score higher (point values, means over the 8 checkpoints, no intervals): lenient pass@1 is 0.155, 0.161 and 0.166 for OLMo-2 (raw, 0.99, 0.999) and 0.376, 0.392 and 0.412 for Qwen2.5, greedy accuracy 0.164, 0.173 and 0.181, and 0.400, 0.417 and 0.437, in line with weight averaging (\S\ref{sec:practice}).

\paragraph{EMA weights: tracking.}
We score each 8-checkpoint series with the unchanged code: the step-1625 checkpoint is the start column with all its samples (not 64) and the other 7 are scored; the raw series of the same steps is scored the same way, and GLMM-AR1 was not run.
$F$ is therefore comparable between these series, not with the main tables.
SSF's $F$ rises from 3.332 [3.046, 3.690] for the raw weights to 5.279 [4.643, 5.963] with decay 0.99 and 7.086 [6.177, 8.100] with 0.999 for OLMo-2, and from 2.734 [2.562, 2.955] to 3.766 [3.441, 4.225] and 6.832 [6.092, 7.698] for Qwen2.5 (paired ratios to raw 1.584 [1.375, 1.815], 2.127 [1.810, 2.507], 1.378 [1.248, 1.529] and 2.499 [2.194, 2.881]), consistent with less jitter letting pooling over checkpoints replace more samples.
SSF's edge over our own baselines holds on the raw weights and not on the EMA weights: SSF/best own is 1.066 [1.034, 1.105] (OLMo-2) and 1.064 [1.044, 1.083] (Qwen2.5; both WK-F) for the raw weights, 0.977 [0.960, 0.996] (OLMo-2; best WK-F) and 0.992 [0.976, 1.007] (Qwen2.5; BBH-L) with decay 0.99, and 1.021 [0.983, 1.061] (BBH-L) and 0.991 [0.975, 1.007] (WK-F) with 0.999.
The jitter term follows suit: SSF/SSF-T0 is 1.022 [1.006, 1.038] and 1.025 [1.013, 1.038] for the raw weights; it costs a little with decay 0.99 (0.992 [0.983, 0.998] and 0.993 [0.988, 0.998]) and gains nothing with 0.999 (1.007 [0.997, 1.017] and 0.998 [0.994, 1.002]).
So in these two runs SSF's edge over our own baselines goes with the jitter: once averaging removes most of it, the jitter term has little left to model, and history-pooled filters without it are as accurate as SSF or slightly more so.

Each setting has one seed per family, and the DPO start covers one family; these runs check whether jitter and SSF's gains carry over, not their size across settings.

\subsection{Gradient clipping and a short linear decay}
\label{app:r4}

\paragraph{Clipping: design.}
All our SFT runs clip the gradient at norm 1 (Appendix~\ref{app:setup-train}), and at $B = 16$ clipping is active on almost every step (Appendix~\ref{app:batch}).
We therefore reran the OLMo-2-1B cell at $B = 16$, $\eta = 5\times10^{-6}$ (constant, seed 5, 10000 steps) with clipping disabled (maximum norm $10^9$), the same data order and an otherwise identical configuration.
The gradient norm before clipping exceeds 1 on 99.3\% of steps in both runs (median 1.756; 90th percentile 2.113 without and 2.11 with clipping); the largest norm is 16.86 without clipping and 5.012 with it, and no step is non-finite.
The mean training loss is 0.111 without and 0.109 with clipping (last 500 steps 0.0292 and 0.0289).
We repeated the pair with a second data order (seed 6) and once for Qwen2.5-1.5B (seed 5; its clipped partner is the $B = 16$, $5\times10^{-6}$ cell of Appendix~\ref{app:batch}); there the norm before clipping exceeds 1 on 99.1\% and 99.4\% (OLMo-2) and 97.9\% and 97.8\% (Qwen2.5) of steps, the largest norm without clipping is 116.5 and 14.6 (with clipping 7.364 and 8.994), and the mean training loss differs by at most 0.0013.

\paragraph{Clipping: results.}
Without clipping, $\tau^2_{\mathrm{eff}}$ is 0.217 [0.184, 0.251], against 0.236 [0.206, 0.266] with it, a ratio of 0.919 [0.790, 1.085] (paired item bootstrap); the nugget $g_0$ ratio is 0.924 [0.788, 1.09] and the mean $p^2(1-p)^2$ ratio 1.005 [0.983, 1.027].
The line-based share is 0.990 [0.927, 1.053] without and 0.938 [0.885, 0.995] with clipping, and two reads of one checkpoint differ by 0.0170 [$-0.0528$, 0.0942] and $-0.0365$ [$-0.147$, 0.0358] of the adjacent change.
Same-order reruns of the seed-5 $B = 64$, $10^{-5}$ runs differ by ratios of 0.89 (OLMo-2) and 0.97 (Qwen2.5) (Appendix~\ref{app:c3}), so we detect no change in jitter from disabling clipping in this cell.
The two repeats agree: the ratio is 0.993 [0.838, 1.163] for OLMo-2 with seed 6 ($\tau^2_{\mathrm{eff}}$ 0.245 against 0.247) and 0.942 [0.842, 1.048] for Qwen2.5 (0.331 against 0.352), and 0.951 [0.878, 1.032] pooled over the three pairs (ratio of run means of bootstrap replicates); changing only the data order moves $\tau^2_{\mathrm{eff}}$ of one arm by 1.128 [0.952, 1.331] (no clipping) and 1.045 [0.894, 1.227] (clipping), a change comparable to or larger than that from disabling clipping (0.951 pooled).
SSF reaches $F = 4.23$ [3.887, 4.573] without and 3.964 [3.712, 4.252] with clipping, beats the best of our own baselines (WK-F in both) by 1.087 [1.053, 1.115] and 1.069 [1.048, 1.089], and covers 0.900 and 0.901 of held-out counts with its 90\% intervals; in the other four runs it beats them by 1.072--1.105, with coverage 0.895--0.897.
Against GLMM-AR1, the best published method in all six runs, SSF is level in the first clipped run (SSF/GLMM-AR1 0.996 [0.985, 1.005]) and ahead in the other five: 1.008 [0.996, 1.020] without clipping, and 1.014 and 1.012 (OLMo-2, seed 6) and 1.022 and 1.017 (Qwen2.5) without and with clipping, with the interval above 1 in three of the five; pooled over the six runs SSF/GLMM-AR1 is 1.011 [1.004, 1.018].
Only the first clipped run is below 1, and we attribute no part of SSF's edge to clipping (paired no-clip / clip ratios 1.013, 1.002 and 1.005).

\paragraph{Linear decay: design.}
The main cosine runs decay over 2500 steps, 8 epochs of the 20k pool or 32 of the 5k pool.
Three further runs (base OLMo-2-1B, Qwen2.5-1.5B and Llama-3.2-1B, data-order seed 5) train for 3 epochs of the 20k pool, 937 steps of 64 examples, with $\eta$ decaying linearly from $10^{-5}$ after a 3\% warm-up (28 steps) to 0 at step 937.
Each saves 20 checkpoints, 46 or 47 steps apart.
Their constant-LR twins are the seed-5 runs at $10^{-5}$ of Appendix~\ref{app:seeds} (2500 steps, checkpoints 125 steps apart).
We repeated all three with data-order seed 6, twinned with the seed-6 runs of Appendix~\ref{app:seeds} (Table~\ref{tab:r4s6}).
Scoring uses the unchanged code and protocol of \S\ref{sec:protocol}, including the same-checkpoint control at the 10th, 15th and 20th checkpoint; pooled over the three checks, two reads of one checkpoint differ by 0.0314 [$-0.130$, 0.195] of the adjacent change ($-0.0157$ [$-0.124$, 0.089] over all six runs), so the nugget again belongs to the checkpoints (at the 20th, where the adjacent change is near 0, the per-check ratio is unstable: 21.8 in the Qwen2.5 run).
Table~\ref{tab:r4} gives the results.

\paragraph{Check spacing.}
At $B = 64$, 90\% of the jitter decorrelates within about 55 steps (Appendix~\ref{app:dense}), so adjacent checkpoints of the decay runs, 46--47 steps apart, may share part of their jitter, which can bias their line-based nugget low against the 125-step twins.
We therefore compare decay runs with twins over the whole run only on lags of at least 120 steps (lags 3--8 of the decay runs, all lags of the twins), as in Appendix~\ref{app:batch}.
In the Qwen2.5 run lags 1--3 lie below the line through lags 4--8 (lag-1 excess $-0.445$ [$-0.540$, $-0.308$] of its intercept, against $-0.129$ [$-0.219$, $-0.0337$] in its twin) and the decorrelated $\tau^2_{\mathrm{eff}}$ is 1.339 [1.167, 1.501] times the standard one; in OLMo-2 it is 0.997 and in Llama-3.2 0.655 [0.108, 0.980] times, so the bias is clear in Qwen2.5 only and not uniform in direction; the seed-6 runs repeat this pattern (Qwen2.5 1.246 [1.126, 1.376], lag-1 excess $-0.331$ [$-0.447$, $-0.174$]; OLMo-2 1.132, Llama-3.2 0.400).

\begin{table*}[t]
\centering
\footnotesize
\setlength{\tabcolsep}{4pt}
\resizebox{\textwidth}{!}{%
\begin{tabular}{@{}lcccc@{}}
\toprule
 & OLMo-2-1B & Qwen2.5-1.5B & Llama-3.2-1B & pooled, seed 5 \\
\midrule
Nugget share & 0.765 [0.603, 0.887] & 0.987 [0.856, 1.093] & 0.569 [0.396, 0.704] & -- \\
$\tau^2_{\mathrm{eff}}$, all lags & 0.0610 [0.0386, 0.0854] & 0.0953 [0.0739, 0.1145] & 0.0568 [0.0351, 0.0778] & -- \\
$\tau^2_{\mathrm{eff}}$, lags $\ge 120$ steps & 0.0608 [0.0307, 0.0916] & 0.128 [0.0947, 0.155] & 0.0372 [0.00422, 0.0689] & -- \\
constant twin $\tau^2_{\mathrm{eff}}$ & 0.265 [0.229, 0.306] & 0.335 [0.294, 0.375] & 0.323 [0.282, 0.360] & -- \\
\midrule
$\tau^2_{\mathrm{eff}}$ / twin, lags $\ge 120$ steps & 0.230 [0.118, 0.357] & 0.381 [0.279, 0.474] & 0.115 [0.0136, 0.225] & 0.2445 [0.1833, 0.3024] \\
$g_0$ / twin, every 2nd ckpt. & 0.210 [0.0481, 0.407] & 0.350 [0.219, 0.496] & 0.238 [0.0335, 0.499] & 0.299 [0.208, 0.418] \\
late / middle $\tau^2_{\mathrm{eff}}$ & $-$0.0373 [$-$0.368, 0.321] & 0.0353 [$-$0.239, 0.380] & 0.125 [$-$0.0672, 0.418] & 0.0547 [$-$0.0840, 0.225] \\
\quad constant twin (own late / middle) & 1.20 [0.661, 1.94] & 1.10 [0.718, 1.78] & 0.684 [0.250, 1.465] & 0.988 [0.724, 1.30] \\
\midrule
$F_{\mathrm{SSF}}$ & 6.766 [6.106, 7.514] & 4.914 [4.607, 5.261] & 5.001 [4.717, 5.385] & 5.499 [5.272, 5.774] \\
SSF/GLMM-AR1 & 1.012 [0.996, 1.029] & 1.011 [1.004, 1.018] & 1.007 [0.996, 1.017] & 1.010 [1.002, 1.018] \\
SSF/best own & 1.077 [1.047, 1.110] & 1.080 [1.048, 1.109] & 1.084 [1.063, 1.104] & 1.080 [1.066, 1.097] \\
SSF/SSF-T0 & 1.006 [0.996, 1.015] & 1.012 [1.007, 1.018] & 1.008 [1.004, 1.012] & 1.009 [1.005, 1.012] \\
SSF 90\% coverage & 0.898 & 0.903 & 0.900 & -- \\
\bottomrule
\end{tabular}}
\caption{Short multi-epoch linear decay (3 epochs of the 20k pool, 937 steps, batch 64, $\eta$ from $10^{-5}$ linearly to 0, seed 5; checkpoints 46--47 steps apart) against the seed-5 constant-LR twins at $10^{-5}$ (2500 steps, checkpoints 125 steps apart). Nugget share and $\tau^2_{\mathrm{eff}}$: line-based variogram of \S\ref{sec:jitter-def}; lags $\ge 120$ steps: lags 3--8 of the decay run, all lags of the twin (whole runs). Every 2nd checkpoint: window nugget $g_0$ (as in \S\ref{sec:jitter-schedule}) of decay checkpoints 94--937 against twin checkpoints 125--1000. Only the rows ``$\tau^2_{\mathrm{eff}}$ / twin'' and ``$g_0$ / twin'' compare decay runs with twins. Late / middle: window nuggets over steps 703--937 against 328--562 in the decay runs, 625--1000 against 250--625 in the twins. Best own: best of WK-F, LCB2F and BBH-L. Pooled jitter ratios: ratio of run means of bootstrap replicates; pooled tracking rows: pooled over the three runs as in Table~\ref{tab:main}. Intervals: 95\% item bootstrap. Coverage: mean over 4 subsample seeds.}
\label{tab:r4}
\end{table*}

\begin{table*}[t]
\centering
\footnotesize
\setlength{\tabcolsep}{4pt}
\begin{tabular}{@{}lccc@{}}
\toprule
 & OLMo-2-1B & Qwen2.5-1.5B & Llama-3.2-1B \\
\midrule
Nugget share & 0.780 [0.557, 0.956] & 0.931 [0.845, 1.036] & 0.377 [0.184, 0.510] \\
$\tau^2_{\mathrm{eff}}$, all lags & 0.0474 [0.0284, 0.0641] & 0.0950 [0.0747, 0.1187] & 0.0333 [0.0138, 0.0527] \\
$\tau^2_{\mathrm{eff}}$, lags $\ge 120$ steps & 0.0537 [0.0212, 0.0857] & 0.118 [0.0893, 0.150] & 0.0133 [$-$0.0161, 0.0433] \\
constant twin $\tau^2_{\mathrm{eff}}$ & 0.233 [0.196, 0.272] & 0.366 [0.318, 0.415] & 0.360 [0.311, 0.406] \\
\midrule
$\tau^2_{\mathrm{eff}}$ / twin, lags $\ge 120$ steps & 0.231 [0.0919, 0.375] & 0.323 [0.245, 0.417] & 0.0370 [$-$0.0448, 0.123] \\
$g_0$ / twin, every 2nd ckpt. & 0.363 [0.134, 0.700] & 0.276 [0.186, 0.383] & $-$0.0656 [$-$0.232, 0.102] \\
late / middle $\tau^2_{\mathrm{eff}}$ & 0.336 [$-$0.603, 4.06] & 0.325 [0.0421, 0.733] & $-$0.122 [$-$0.623, 0.506] \\
\quad constant twin (own late / middle) & 1.04 [0.280, 5.71] & 0.693 [0.416, 1.12] & 1.54 [0.856, 2.98] \\
\midrule
$F_{\mathrm{SSF}}$ & 6.742 [6.175, 7.327] & 5.132 [4.753, 5.533] & 5.123 [4.774, 5.499] \\
SSF/GLMM-AR1 & 1.015 [0.999, 1.031] & 1.009 [1.001, 1.019] & 1.010 [0.999, 1.024] \\
SSF/best own & 1.093 [1.068, 1.126] & 1.102 [1.070, 1.131] & 1.089 [1.064, 1.113] \\
SSF/SSF-T0 & 1.008 [1.000, 1.015] & 1.012 [1.003, 1.022] & 1.012 [1.005, 1.020] \\
SSF 90\% coverage & 0.899 & 0.903 & 0.902 \\
\bottomrule
\end{tabular}

\vspace{6pt}
\begin{tabular}{@{}lcc@{}}
\toprule
 & pooled, seed 6 & pooled, seeds 5 and 6 \\
\midrule
$\tau^2_{\mathrm{eff}}$ / twin, lags $\ge 120$ steps & 0.193 [0.146, 0.246] & 0.2185 [0.1799, 0.2617] \\
$g_0$ / twin, every 2nd ckpt. & 0.225 [0.148, 0.319] & 0.262 [0.201, 0.331] \\
late / middle $\tau^2_{\mathrm{eff}}$ & 0.192 [$-$0.101, 0.521] & 0.106 [$-$0.0148, 0.266] \\
\quad constant twin (own late / middle) & 1.02 [0.700, 1.47] & 1.00 [0.775, 1.25] \\
\midrule
$F_{\mathrm{SSF}}$ & 5.617 [5.322, 5.906] & 5.558 [5.356, 5.784] \\
SSF/GLMM-AR1 & 1.011 [1.004, 1.019] & 1.011 [1.004, 1.018] \\
SSF/best own & 1.094 [1.079, 1.113] & 1.087 [1.076, 1.101] \\
SSF/SSF-T0 & 1.011 [1.006, 1.016] & 1.010 [1.007, 1.013] \\
\bottomrule
\end{tabular}
\caption{Repeat of Table~\ref{tab:r4} with data-order seed 6 (decay runs and constant-LR twins), and both seeds pooled (six runs). Rows and pooling as in Table~\ref{tab:r4}; the lower panel lists only the pooled rows.}
\label{tab:r4s6}
\end{table*}

\paragraph{Linear decay: jitter.}
Over the whole run, the decay runs have 0.2445 [0.1833, 0.3024] of their twins' $\tau^2_{\mathrm{eff}}$ on the decorrelated lags (0.115--0.381 per run), and 0.2185 [0.1799, 0.2617] over all six runs with the seed-6 repeats (0.037--0.381 per run), close to the 0.246--0.332 of the main cosine runs (standard line-based fit).
The decay runs cover 937 steps and the twins 2500, so this ratio mixes the schedule with run length.
Against the twins' first 1000 steps only, the window nugget $g_0$ on every second checkpoint of the decay runs (about 94 steps apart) is 0.299 [0.208, 0.418] of the twins' (six runs: 0.262 [0.201, 0.331]).
Within each decay run we compare the last six checkpoints (steps 703--937, $\eta$ at 0.257 to 0 of its peak) with six in the middle (steps 328--562, 0.670 to 0.413), at the same spacing.
The late nugget is indistinguishable from 0 in all three runs, while every middle nugget excludes 0; pooled, the late $\tau^2_{\mathrm{eff}}$ is 0.0547 [$-0.0840$, 0.225] of the middle one and the late $g_0$ 0.0526 [$-0.0936$, 0.235].
With the seed-6 repeats, the late nugget is indistinguishable from 0 in five of the six runs; in the Qwen2.5 seed-6 run it is 0.00069 [0.00009, 0.00133] ($g_0$), and its late $\tau^2_{\mathrm{eff}}$ is 0.325 [0.042, 0.733] of the middle one, and pooled over the six runs the late / middle ratio is 0.106 [$-0.015$, 0.266] ($g_0$: 0.127 [0.001, 0.282]).
The within-run comparison is biased if jitter decorrelates over more steps as $\eta$ falls; on every second checkpoint (two lags, low power) the pooled late/middle nugget ratio is 0.0576 [$-0.365$, 0.752].
Restricting the late window to $\eta$ at most 25\% of the peak (steps 750--937, against 375--562, same spacing) gives 0.0150 [$-0.198$, 0.274] (six runs: 0.0249 [$-0.132$, 0.228]).
In the twins, checkpoints 625--1000 against 250--625 give 0.988 [0.724, 1.30] (six twins: 1.003 [0.775, 1.254]), so the drop is not explained by training time alone.
On every second checkpoint, the late nugget is also 0.0213 [$-0.139$, 0.221] of the twin's over steps 625--1000 (six runs: 0.0845 [$-0.0276$, 0.230]), an interval that includes both 0 and the main cosine runs' last-quarter value (at most 0.066, \S\ref{sec:jitter-schedule}).

\paragraph{Linear decay: tracking.}
SSF reaches $F = 5.499$ [5.272, 5.774] pooled and beats the best of our own baselines in every run (1.080 [1.066, 1.097]; BBH-L, BBH-L and WK-F); its 90\% coverage is 0.898--0.903, although its assumption of independent jitter at different checkpoints may not hold at this spacing (Appendix~\ref{app:ssf2}).
GLMM-AR1 is the best published method in every run; SSF/GLMM-AR1 is 1.010 [1.002, 1.018] pooled, above 1 in all three runs, with an interval above 1 in the Qwen2.5 run only.
The seed-6 repeats give the same picture: $F = 5.617$ [5.322, 5.906], SSF/best own 1.094 [1.079, 1.113], SSF/GLMM-AR1 1.011 [1.004, 1.019] (1.009--1.015 per run); over all six decay runs SSF/GLMM-AR1 is 1.011 [1.004, 1.018] and above 1 in every run (interval above 1 in two).
The jitter term gains less than in the main runs (SSF/SSF-T0 1.009 [1.005, 1.012], six runs 1.010 [1.007, 1.013], against 1.044), in line with the smaller jitter.
$F$ depends on the checkpoint grid and is not comparable with the main tables.

The decay runs are two runs per family at one learning rate, and the clipping test covers one cell ($B = 16$, $5\times10^{-6}$) with two data orders for OLMo-2 and one for Qwen2.5; they check that decay removes most checkpoint jitter also in a short multi-epoch run and that disabling clipping leaves jitter within run-to-run noise in that cell, not the size of either effect across settings.
Over all twelve runs of this section, SSF/GLMM-AR1 is 1.011 [1.005, 1.017], above 1 in 11 of 12 (point estimates; interval above 1 in 5).

\subsection{RL trajectories}
\label{app:rl}

\paragraph{Trajectories.}
We evaluated released RLVR checkpoints of OLMo-2 models \citep{OLMo:2025:olmo2}: two OLMo-2-1B RLVR trajectories trained with GRPO \citep{Shao:2024:grpo} (stage 1 and stage 2; $\eta = 5\times10^{-7}$, KL weight 0.01, checkpoints 200 steps apart, 14 columns) on the 900 math items (16 samples per item, 32 for boundary items, 64 at the start column), and one OLMo-2 7B trajectory trained with PPO \citep{Schulman:2017:ppo} ($\eta = 4\times10^{-7}$, KL weight 0.05, checkpoints 60 steps apart, 6 scored columns) on a 300-item subset.
We also trained one held-out GRPO run of our own from OLMo-2-0425-1B-DPO ($\eta = 10^{-6}$, KL weight 0.001, 3,000 math prompts, 32 prompts $\times$ 8 rollouts and 2 Adam updates per step, canonical tokenizer, 1,000 steps), with checkpoints every 50 steps (20 columns after the DPO start column, 900 items, same sampling).
A health rule on its training metrics (reward, response length and clip ratio, entropy, finite loss over 50-step windows) does not fire, and its start column agrees with the released stage-2 start column (same DPO model, independent samples; noise-corrected semivariance 0.00001 [$-0.00016$, 0.00021]).
A second run at $\eta = 10^{-5}$ triggered the health rule from step 200 (train reward 0.15 below its maximum) and was stopped at step 287; it is not scored.
The RL training data are math, so these evaluations are in distribution.

\paragraph{Jitter.}
In both released 1B trajectories the nugget is indistinguishable from zero: $\tau^2_{\mathrm{eff}}$ is $-0.0112$ [$-0.0283$, 0.0043] for stage 1 and 0.0006 [$-0.0146$, 0.0180] for stage 2.
The upper bounds, 0.004 and 0.018, are about 1--5\% of matched SFT at $\eta = 10^{-5}$.
In a matched design (same 900 items, first 14 columns), the released 1B RL mean is $-0.0053$ [$-0.0156$, 0.0070], against 0.3582 [0.3321, 0.3830] for the 13 constant-LR SFT runs at $10^{-5}$ and 0.0017 [$-0.0078$, 0.0104] for the 5 SFT runs at $2\times10^{-6}$; RL minus SFT at $2\times10^{-6}$ is $-0.007$ [$-0.021$, 0.010].
Item changes in the RL trajectories follow a persistent walk, with a variogram slope per check of 0.000208 (stage 2) and 0.000163 (stage 1), against 0.000208 for an OLMo-2 SFT run at $10^{-5}$ (whose checks are 125 steps apart).
Our SFT runs from base models do not go below $2\times10^{-6}$, where jitter already falls steeply as the learning rate decreases (local log-log slope 1.93--2.00 between $2\times10^{-6}$ and $5\times10^{-6}$, Table~\ref{tab:lrslopes}); we do not extrapolate this to $5\times10^{-7}$.
SFT from OLMo-2-0425-1B-DPO at $10^{-6}$ shows no detectable nugget either ($\tau^2_{\mathrm{eff}} = -0.0056$ [$-0.0193$, 0.0084]; \S\ref{app:c3}).
So the near-zero jitter of the released RL trajectories is consistent with the learning-rate dependence and with our low-LR SFT runs.
We cannot attribute it to RL: it is confounded with the learning rate and the KL term, covers one model family, uses a different check spacing and is in distribution.
The 7B PPO trajectory is too short to resolve jitter: 0.0446 [$-0.0144$, 0.1101].
Our held-out GRPO run gives 0.013 [$-0.009$, 0.035] in the matched design (its first 14 columns, steps 0--650) and 0.039 [0.020, 0.062] over all 21 columns (nugget share 0.63 [0.38, 0.86]): a small nugget appears only later in the run, as at a constant rate in SFT (\S\ref{sec:jitter}).

\paragraph{Tracking.}
We score the three released trajectories with the unchanged code and protocol of \S\ref{sec:protocol} and every comparator of Table~\ref{tab:main_full} that can run on them (KGPS-pub-g needs a training log; FAQ was run on the 7B trajectory and on our GRPO run).
SSF is more accurate than each published online tracker in all three, with every interval above 1: SSF/MoPPS (decay 1.0) is 3.330 [2.987, 3.722], 1.661 [1.489, 1.872] and 1.170 [1.030, 1.335] for the stage-2, stage-1 and 7B trajectories, SSF/KGPS-pub-lr is 2.031 [1.880, 2.229], 2.368 [2.124, 2.672] and 1.876 [1.522, 2.466], and SSF/FAQ on the 7B trajectory is 3.404 [2.697, 4.611].
On our held-out GRPO run SSF/MoPPS (decay 1.0) is 2.488 [2.246, 2.769], SSF/KGPS-pub-lr 2.091 [1.964, 2.254] and SSF/FAQ 1.931 [1.866, 2.007]; against GLMM-AR1 at its best fit SSF is 1.017 [1.002, 1.031], against the best of our own baselines (WK-F) 1.079 [1.052, 1.114], and SSF/SSF-T0 is 1.004 [0.997, 1.012], so here the edge does not come from the jitter term.
Table~\ref{tab:main} pools this run with stage 2 in its RL from DPO column.
Against GLMM-AR1, SSF is ahead on stage 2 (1.102 [1.072, 1.136]), the one trajectory where the jitter term helps (below), and level on stage 1 (1.012 [0.984, 1.042]) and on the 7B trajectory (1.028 [0.969, 1.077]).
Against the best of our own baselines (BBH-L in each trajectory), SSF/best is 1.233 [1.153, 1.312], 1.084 [1.035, 1.137] and 1.017 [0.967, 1.066]; its 90\% PIT coverage is 0.895--0.909.
With little jitter, the gain from the jitter term is mixed: the SS jitter readout sits at its floor, 0.020, in all three trajectories, and SSF/SSF-T0 is 1.096 [1.068, 1.130], 0.991 [0.978, 1.006] and 1.002 [0.996, 1.009].
The offline smoother SS, which sees future checkpoints, is more accurate than SSF in all three (SSF/SS 0.584--0.808).
The two released 1B trajectories were among the development runs on which the method constants were fixed; the 7B trajectory and our GRPO run were not.
For stage 2, the start column is the released DPO model, not the trajectory's own starting point; this affects SSF's start but not the variogram, which leaves out the start column.

\section{Size, Structure and Tracking of Jitter: Further Analyses}
\label{app:extra}

\subsection{How large is the jitter share?}
\label{app:share}

\begin{figure}[t]
  \centering
  \includegraphics[width=\columnwidth]{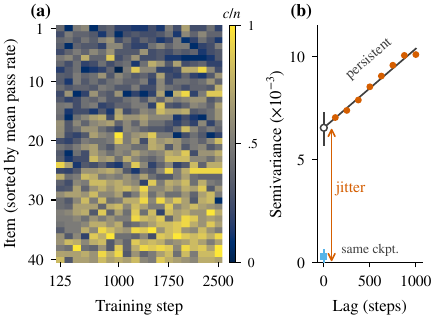}
  \caption{The fitted intercept measures jitter; re-evaluating the same checkpoints (square) gives nearly zero, so jitter is not evaluation noise. Variogram of the run of Figure~\ref{fig:teaser}a (Qwen2.5-1.5B, constant $\eta = 10^{-5}$). (a) Pass rate $c/n$ of 40 items at 20 checkpoints, 125 steps apart: of the 214 items with pooled pass rate in $[0.3, 0.7]$, sorted by that rate, those at 40 evenly spaced ranks.
  (b) Noise-corrected semivariance (half the mean squared change of an item's pass rate over the lag) at lag 0 (square: mean over three re-evaluated checkpoints) and at lags of
  125--1000 steps; line fitted to these lags: intercept (open circle) = jitter, slope = persistent change.}
  \label{fig:vario}
\end{figure}

The share $s = g_0/\gamma(1)$ of Section~\ref{sec:jitter-def} takes the intercept of a line through lags 1--8, i.e.\ it models persistent change as a random walk.
Figure~\ref{fig:vario}b shows this line for one run, over all 900 items; its lag-0 value is the mean over three re-evaluated checkpoints (steps 1250, 1875 and 2500), and its bars are 95\% item-bootstrap intervals.
At constant $\eta \ge 10^{-5}$ persistent change is concave over 125--1000 steps in most runs, so the line overstates the share.
The line's intercept rises with the number of lags fitted (median share 0.865 with 2 lags, 0.931 with 3, 0.975 with 8, 1.001 with 12), the line passes above the lag-1 semivariance in 14 of the 15 runs ($|z| > 2$ in 7), and a GLS lack-of-fit test with the item-bootstrap covariance rejects the linear form at $p < 0.05$ in 10 of 15 runs (median $p$ 0.040).
The estimators below do not assume a line.

The two-lag share $s_2(D) = 2 - \gamma(2D)/\gamma(D)$, approximately minus twice the correlation of successive changes over spacing $D$ (exact form in Appendix~\ref{app:ident}), does not need a model of how persistent change accumulates, only that its increments over adjacent intervals are uncorrelated; under concave persistent change it is biased up (by about $0.59(1-s)$ at true share $s$ for a power law with exponent 0.5), under convex change down.
Pooled over the 15 constant-LR runs with $\eta \ge 10^{-5}$ it is 0.867 [0.846, 0.885] at $D = 125$ steps (95\% item bootstrap), against 0.980 [0.968, 0.989] from the line; the per-run median is 0.873 (0.780--0.946) against 0.975 (0.928--1.032).
Per family (all 20 constant-schedule runs, including $\eta = 2\times10^{-6}$), the share moves from the line's 0.947 to 0.861 [0.810, 0.910] for OLMo, from 0.965 to 0.848 [0.822, 0.873] for Qwen and from 0.961 to 0.897 [0.856, 0.933] for Llama.
Fits with explicit persistent forms give 0.895 (saturating), 0.916 (quadratic) and 0.82 (power law with exponent $\ge 0.5$); none fits best in most runs (best by AIC: line 5, saturating 5, power 3, quadratic 2), and a power law with exponent 0.5 gives 0.72.
The 125-step grid alone therefore does not identify the share; the dense windows of Appendix~\ref{app:dense}, where the short-memory component's share of $\gamma(125)$ is 0.86 [0.80, 0.94] (90\% interval) with a linear persistent term and 0.74--0.80 with power, saturating or quadratic ones, rule out strongly concave forms; Appendix~\ref{app:ident} shows which latent processes the windows admit and how well $s_2$ recovers a known share.
We report the share as about 85\%, 0.72--0.92 across estimators (lowest if persistent change is a power law with exponent fixed at 0.5).
The three runs whose line-based share exceeds 1 (1.014, 1.003, 1.032) have strongly negative lag-1 residuals ($z = -3.3$, $-4.0$, $-2.4$) and two-lag shares of 0.859, 0.792 and 0.873; at $D = 125$ the two-lag share is below 1 in all 26 runs.

\paragraph{Spacing.}
The two-lag share stays at 0.80--0.89 from 60 to 750 steps at constant $\eta \ge 10^{-5}$: 0.80, 0.86 and 0.89 at 60, 80 and 100 steps in the dense windows, and medians of 0.87, 0.86, 0.83, 0.82, 0.85 and 0.82 at 125--750 steps over the 15 runs (at 625 and 750 steps on only 9 and 7 checkpoint triples per run).
It falls to 0.42 at 10 and 0.68 at 20 steps, where neighbouring checkpoints still share their jitter.
In the dense windows jitter decorrelates with an exponential time of 22.8 [20.2, 26.4] steps pooled (90\% interval; 19--23 across persistent forms; 17 for Llama and 27 for Qwen with a linear persistent term), consistent with the 22.5 of Appendix~\ref{app:dense}.

\paragraph{Low learning rate and cosine.}
At $\eta = 2\times10^{-6}$ and under cosine decay the two-lag share (median 0.736 over 5 runs and 0.795 over 6 runs) exceeds the line-based share on the same runs (0.466 and 0.670), and it falls quickly with spacing (at $2\times10^{-6}$ 0.49 at 250 steps): persistent change is convex there, so both estimates likely understate the jitter share.
Per-run two-lag intervals at $2\times10^{-6}$ are wide.
Within each family, jitter at $2\times10^{-6}$ is smaller than at $10^{-5}$ under both estimators.

\paragraph{Ordering and batch exponent do not depend on the line.}
Sections~\ref{sec:jitter-lr} and~\ref{sec:jitter-batch} compare runs by the line-based $\tau^2_{\mathrm{eff}}$.
Two nuggets that assume no line give the same ordering and nearly the same batch exponent: the two-lag nugget $2\gamma(1) - \gamma(2)$ and the intercept of the saturating persistent form, each divided by $\overline{p^2(1-p)^2}$.
Under both, the family mean rises with each higher $\eta$ in every family, and every run at a higher rate exceeds every run at the next lower rate (30 runs; Qwen2.5 0.0398 to 0.5969 with the two-lag nugget, 0.0285 to 0.6929 with the line).
The batch exponent is $c = 0.520$ (two-lag) and 0.525 (saturating) for OLMo-2 and 0.522 under both in the joint fit, against 0.530 and 0.540 with the line; with each nugget taken at spacings of at least 120 steps, as in the decorrelated variant of Appendix~\ref{app:batch}, it is 0.590 and 0.613 for OLMo-2 and 0.570 and 0.595 jointly.
Under each of these nuggets and the line, at matched examples, step size alone ($c = 0$) and $\eta/B$ ($c = 1$) are excluded ($p \le 2.1\times10^{-5}$) and $c$ lies in 0.52--0.61, so at fixed jitter a 4-fold batch allows 2.1--2.3 times the learning rate.

\subsection{What the two-lag share identifies}
\label{app:ident}

\paragraph{What the grid measures.}
Let $D_t$ be an item's true change over the 125 steps from checkpoint $t$ to $t+1$.
After the noise correction, $\mathrm{sv}(t,t+1) + \mathrm{sv}(t+1,t+2) - \mathrm{sv}(t,t+2)$ has expectation $-\mathrm{E}[D_t D_{t+1}]$.
The two-lag share takes numerator and denominator over the same checkpoint triples, so
\[
s_2 = \frac{-2\,\mathrm{E}[D_t D_{t+1}]}{\tfrac12\bigl(\mathrm{E}[D_t^2] + \mathrm{E}[D_{t+1}^2]\bigr)},
\]
which is minus twice the correlation of successive 125-step changes when the two have equal mean squares and zero mean.
Both conditions hold closely over the 15 runs: the later change's mean square is 1.018 [1.011, 1.024] (95\%) times the earlier one's, the common drift is 0.15--1.7\% of the mean square per run, and the item-specific drift moment (the mean product of non-adjacent changes) is $-0.005$ of it.
A drift adds its square to $\mathrm{E}[D_t D_{t+1}]$ and so lowers $s_2$.
Without the equal-moment assumption the correlation is $-0.436$, and with the common drift also removed $-0.437$, against $-s_2/2 = -0.434$; computed over all checkpoint pairs, $2 - \gamma(2)/\gamma(1)$ is 0.868.
This reading is a statement about the 125-step changes alone and needs no latent model.
Its reading as a jitter share does.
Write the logit state as $z = X + J$, with $J$ stationary (variance $\sigma^2$, autocorrelation $\rho_k$ at $k$ checkpoints) and $X$ persistent (125-step increment variance $Q$, correlation $r$ between adjacent increments).
Then
\[
s_2 = \frac{\sigma^2 (1 - 2\rho_1 + \rho_2) - r Q}{\sigma^2 (1 - \rho_1) + Q/2}.
\]
With independent jitter and a random walk ($\rho_k = 0$, $r = 0$), $s_2$ is exactly the jitter share of the 125-step change.
The formula is exact on the logit scale; the probability-scale variogram equals it to first order, with each item weighted by $p^2(1-p)^2$.
On the true pass rates of the nine simulated scenarios below, the probability- and logit-scale two-lag shares agree within 0.02 (within 0.011 in eight), and on the 15 runs a delta-method logit version gives 0.878 [0.856, 0.898] (95\%) against 0.863 [0.840, 0.881] on the probability scale, for the items with mean pass rate in $[0.1, 0.9]$.
If $J$ is an AR(1) (Ornstein--Uhlenbeck) process, $s_2$ is the jitter share times $1 - \rho_1$; at the measured time constant of 22.5 steps, $\rho_1 = e^{-125/22.5} = 0.004$.
A single stationary AR(1) with $\rho_1 = 0.133$ and no persistent part gives $s_2 = 1 - \rho_1 = 0.867$: all of its change is non-persistent at the evaluation spacing, and $s_2$ understates it.
The alternative to jitter is persistent change with negatively correlated increments ($r < 0$), such as fractional Brownian motion with Hurst exponent $H < 1/2$, for which $s_2 = 2 - 2^{2H}$ (0.87 at $H = 0.088$) without any transient part.

\begin{figure*}[t]
\centering
\includegraphics[width=\textwidth]{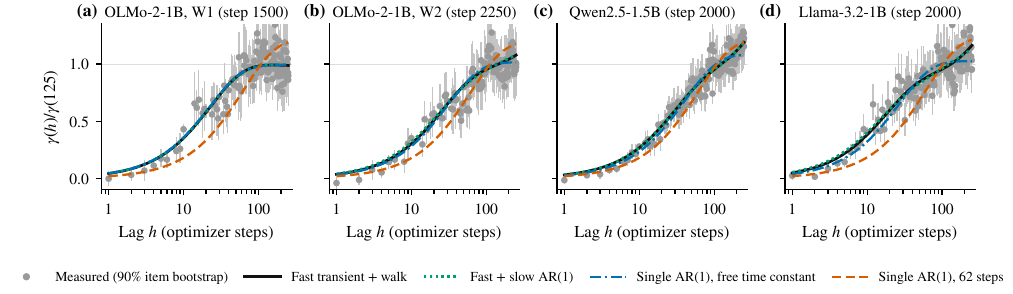}
\caption{A fast transient plus a walk (solid) follows the semivariance in all four dense windows of Appendix~\ref{app:dense}; a single AR(1) at 62 steps (dashed) fits far worse in each. Points: semivariance relative to $\gamma(125)$ with 90\% item-bootstrap intervals ($B = 300$; axis cut at 1.35); lines: four of the fits of Table~\ref{tab:identfit} (every fit except the AR(1) at 62 steps combined with a walk), least squares weighted by the number of checkpoint pairs per lag.}
\label{fig:densefits}
\end{figure*}

\paragraph{Below the spacing the forms differ.}
On the 125-step grid these processes can share $\gamma(1)$, $\gamma(2)$ and nearly all of $\gamma(h)$ up to $h = 8$.
Within 125 steps they do not: independent jitter appears in full at a lag of one step ($N > 0$ in Appendix~\ref{app:dense}), an AR(1) transient rises as $1 - e^{-h/t_c}$, and fractional Brownian motion with $H = 0.088$ already has $125^{-2H} = 0.43$ of $\gamma(125)$ at one step.
The dense windows show the AR(1) form: no component is new at every step ($N/\gamma(125) = -0.004$ [$-0.051$, 0.041]), and the transient decorrelates with $t_c = 22.5$ [19.0, 30.0] steps.
We fit the four windows (300 bootstrap replicates, families pooled as in Appendix~\ref{app:dense}) with a fast transient plus a walk and with alternatives (Table~\ref{tab:identfit}, Figure~\ref{fig:densefits}).
Each model is fitted to the item-mean semivariance at every exact lag of a window up to 250 steps (143 or 176 lags) by least squares weighted by the number of checkpoint pairs per lag, with time constants profiled on grids; AIC is $n \log(\mathrm{WSS}/n) + 2k$ with $n$ the number of lags, which treats lags as independent, whereas the bootstrap percentile refits every replicate and so carries the dependence between lags.
A single AR(1) with $\rho_1 = 0.133$, i.e.\ a time constant of $125/\ln(1/0.133) = 62.0$ steps, fits far worse, with or without a walk, in every window.
It also predicts held-out items worse: fitted on one half of the items and scored on the other (50 random halvings, both ways), its squared error is 1.495 times that of a fast transient plus a walk (1.269 with a walk), and it is better in none of the 100 evaluations; weighting each lag by its inverse bootstrap variance gives $\Delta$AIC 808.2 and 375.5.
A fast transient plus a slow AR(1) fits about as well as a fast transient plus a walk ($\Delta$AIC $-8.5$, $+7.9$ with inverse-variance weights; held-out error 0.991 times; fast time constant 20.5 [17.2, 23.4] steps, 90\%): the slow component is not resolved within 250 steps, and its form barely changes the 125-step share (scenario G below: bias $+0.006$).
The fast time constant is 20.5--25.7 steps across these fits and weightings.
The data thus need two time scales: a fast transient, 90\% decorrelated within about 55 steps, which is the jitter, and a slow or persistent component: a transient alone leaves $s_2$ near 1 on the 125-step grid; the single AR(1) with a free time constant (31.4 steps fitted; Table~\ref{tab:identfit}) gives $s_2 = 1 - e^{-125/31.4} = 0.98$, above the two-lag share of every run (0.780--0.946).

\begin{table}[t]
\centering
\footnotesize
\setlength{\tabcolsep}{2pt}
\begin{tabular}{@{}lrrr@{}}
\toprule
Model (four dense windows) & $\Delta$AIC & 5th pct. & Held-out \\
\midrule
Fast transient + walk & 0 & -- & 1 \\
Single AR(1), 62 steps & $+971.6$ & 521.7 & 1.495 \\
\quad + walk & $+622.7$ & 287.7 & 1.269 \\
Single AR(1), free time constant & $+150.6$ & 26.6 & 1.024 \\
Fast + slow transient & $-8.5$ & $-13.1$ & 0.991 \\
\bottomrule
\end{tabular}
\caption{Fits of the dense-window variograms (\S\ref{app:dense}), by least squares weighted by the number of checkpoint pairs per lag. $\Delta$AIC: summed over the four windows, relative to a fast transient plus a walk (time constant 22.8 [20.2, 26.4] steps, 90\% interval, in this pooled fit; 22.5 with the estimator of App.~\ref{app:dense}); 5th pct.: 5th percentile over 300 item-bootstrap replicates. Held-out: squared error on the held-out half of the items relative to a fast transient plus a walk, mean over 100 fits on random halves.}
\label{tab:identfit}
\end{table}

\paragraph{Synthetic recovery.}
We simulate binomial panels with known dynamics and the design of run 15 (OLMo-2-1B, constant $10^{-5}$): 900 items; a start column with 64 samples per item, start states drawn from the Beta posteriors of the run's start counts; 19 scored columns with the run's per-item sample numbers (16 or 32); lift and tilt smoothed from the run's offline fit; and a dense window at steps $2000 + \{0, 1, 2, 4, 6, 10, 20, 30, \dots, 250\}$ with 32 samples per item.
The transient has logit variance 0.20 and the walk variance 0.04 per 125 steps (except F: transient variance 0.25, no walk; G: a slow AR(1) of variance 0.17 instead of the walk; I: fractional Brownian motion only); each of nine scenarios has 10 replicates (Table~\ref{tab:identsim}).
The truth is the transient's share of the squared 125-step change, weighted as the semivariance weights it.

\begin{table*}[t]
\centering
\footnotesize
\setlength{\tabcolsep}{4pt}
\resizebox{\textwidth}{!}{%
\begin{tabular}{@{}lccccccc@{}}
\toprule
Scenario & $s_2$ & $s_2$, noise-free & transient share & $\kappa(10)$ & $\kappa(100)$ & $h_{90}$ & $N/\gamma(125)$ \\
\midrule
A independent jitter + walk & 0.860 $\pm$ 0.051 & 0.856 & 0.863 & 0.016 & 0.006 & 2.1 & 0.847 \\
B transient 22.5 steps + walk & 0.842 $\pm$ 0.039 & 0.865 & 0.863 & 0.633 & $-0.013$ & 51.3 & 0.013 \\
C transient 62 steps + walk & 0.735 $\pm$ 0.047 & 0.749 & 0.851 & 0.810 & 0.081 & 89.4 & $-0.003$ \\
D transient 125 steps + walk & 0.525 $\pm$ 0.073 & 0.515 & 0.809 & 0.858 & 0.066 & 93.3 & $-0.010$ \\
E transient 250 steps + walk$^\ast$ & 0.301 $\pm$ 0.098 & 0.291 & 0.721 & 0.876 & 0.116 & 104.1 & $-0.012$ \\
F single AR(1), $\rho_1 = 0.133$ & 0.830 $\pm$ 0.071 & 0.868 & 0.996 & 0.818 & 0.060 & 86.1 & $-0.006$ \\
G transient 22.5 + slow AR(1), 1000 steps & 0.874 $\pm$ 0.031 & 0.874 & 0.868 & 0.663 & 0.025 & 61.8 & 0.012 \\
H independent jitter + power law ($H = 0.25$) & 0.913 $\pm$ 0.036 & 0.940 & 0.869 & 0.010 & 0.006 & 6.4 & 0.695 \\
I power law only ($H = 0.088$) & 0.877 $\pm$ 0.035 & 0.866 & 0.000 & 0.274 & 0.023 & 42.4 & 0.471 \\
\midrule
Real runs (15 runs; four dense windows) & 0.867 & -- & -- & 0.606 & $-0.002$ & 55.1 & $-0.004$ \\
\bottomrule
\end{tabular}}
\caption{Synthetic recovery (10 replicates per scenario; mean, $\pm$ replicate SD). $s_2$: two-lag share on the 125-step grid from the simulated counts; noise-free: the same on the true pass rates; transient share: the true share of the squared 125-step change that does not persist. $\kappa(10)$, $\kappa(100)$, $h_{90}$ (steps) and $N/\gamma(125)$: the dense-window statistics of Appendix~\ref{app:dense} on the simulated window. $^\ast$Dense statistics on the true pass rates; the 250-step window cannot resolve this time constant from counts.}
\label{tab:identsim}
\end{table*}

Three results follow.
First, $s_2$ tracks what it measures in all nine scenarios: its mean lies within 0.04 of the noise-free value ($-0.038$ to $+0.011$).
Second, on the grid alone several processes give $s_2$ of 0.83--0.88 (A, B, F, G, I), but only a fast transient plus persistent change (B, G) reproduces the dense windows of the real runs; every other scenario misses at least one dense statistic.
In B and G, $s_2$ recovers the transient share, with mean bias $-0.021 \pm 0.042$ and $+0.006 \pm 0.036$.
Third, where the transient memory reaches the spacing (C--F), $s_2$ is biased down, by 0.12--0.42, so it errs on the side of a smaller jitter share.
The line-based share overstates the transient share in every scenario (by 0.022 in A, 0.028 in B, 0.086 in G), as Appendix~\ref{app:share} notes, and the line-based $\tau^2_{\mathrm{eff}}$ recovers the logit jitter variance (ratio 1.010 $\pm$ 0.069, 0.988 $\pm$ 0.059 and 1.051 $\pm$ 0.060 in A, B and G).
The dense design recovers the time scale of B: $t_c = 24.0 \pm 4.5$ steps against a true 22.5, and $h_{90} = 51.3 \pm 13.5$ against 51.8.

\paragraph{What SSF recovers.}
We run SSF and GLMM-AR1 (single-start glmmTMB fit) with the protocol of \S\ref{sec:protocol} on 20 of these panels (two or three per scenario), with the simulated pass rate as truth.
SSF is more accurate than GLMM-AR1 in 18 of the 20 (mean SSF/GLMM-AR1 1.019), including the single-AR(1) scenario F (1.031, three of three).
With a fast transient and a random walk (A--C), SSF recovers the walk variance (0.033--0.047 against 0.040).
In scenario F it assigns the transient to the jitter ($\tau^2$ 0.15--0.23 against 0.25) and keeps the walk near zero ($q$ 0.0008--0.0041).
Its jitter-free level $a_t + b_t x_{it}$ is recovered with a root-mean-square error of 0.055--0.065 in pass-rate units online (0.044--0.052 smoothed) in scenarios A--E and G, against 0.139--0.142 for the plain 4-sample rate.

\subsection{Common and item-specific jitter}
\label{app:globalitem}

Write $m_t$ for the mean pass rate over items at checkpoint $t$ and $r_{it} = \hat p_{it} - m_t$.
Then $\gamma(h) = \gamma_G(h) + \gamma_I(h)$ exactly, where $\gamma_G$ is the noise-corrected semivariance of $m_t$ and $\gamma_I$ that of $r_{it}$ (cross terms vanish, and the binomial correction splits exactly).
Since $m_t$ also contains the average of independent item jitters, we take as the common part $g_{0,G} - g_{0,I}\,\rho/(1-\rho)$ with $\rho = \sum_k n_k^2/(\sum_k n_k)^2$ over item multiplicities; this form holds in bootstrap replicates that repeat items.

\paragraph{Per item, jitter is almost entirely item-specific.}
Over the 15 constant-LR runs with $\eta \ge 10^{-5}$, the common part is 0.0026 [0.0011, 0.0042] of the nugget (lenient grading, item bootstrap; resampling runs gives $[-0.0005, 0.0058]$).
It is 0.0050 [0.0025, 0.0074] with one mean per benchmark, 0.0044 [0.0009, 0.0093] when it may act as a logit shift and tilt (a per-checkpoint weighted projection on $[1, w, wx]$, the probability-space footprint of the lift $a_t$ and tilt $b_t$ of SSF), 0.0028 under strict grading, 0.0016 in the late window (checks 11--20) and 0.0018 [0.0007, 0.0030] from trend-free cross-seed differences (26 pairs at $10^{-5}$).
Upper 95\% bounds reach about 0.013 (0.017 on one six-run subset).
Without the common part, the line-based share is 0.983 [0.972, 0.994] (with it, 0.980 [0.968, 0.989]).
SSF's own lift and tilt agree: their noise-corrected jitter is 1.0--1.6\% of $\tau^2$ in split-half refits.
At $\eta = 2\times10^{-6}$ the cross-seed common part is 0.0126 [0.0026, 0.0278].
In code SFT it is larger: 0.064 [0.052, 0.079] pooled over three single-seed runs (OLMo 0.014, Llama 0.071, Qwen 0.077), and on MBPP+ it moves with the rate of answers accepted only by lenient grading ($r = 0.86$), so part of it may be format-related.

\paragraph{The benchmark mean is a different quantity.}
Item jitter averages out in a mean over 900 items; the common part does not.
From cross-seed differences at $\eta = 10^{-5}$ (26 pairs of the 14 seed-replicate runs), the 900-item mean jitters with SD 0.35 points per checkpoint, of which the common part has a variance share of 0.62 (per family 0.39--0.79; run-level jackknife SE 0.13).
Same-checkpoint re-reads bound evaluation-level common noise at SD $\le 0.12$ points (36 re-read checkpoints), against 0.28 points of common checkpoint jitter.
In our runs, the checkpoint noise of a benchmark score, which \citet{Heineman:2025:neurips} study in pretraining, is therefore mostly the small common part plus averaged item jitter; the item-level jitter of this paper is a different, much larger quantity per item.

\paragraph{Rank flips.}
In the 14 seed-replicate runs of Section~\ref{sec:practice}, adding the measured benchmark-level jitter (common and averaged item parts) to the split-sampling null reproduces 76--89\% of the excess close-pair rank flips (observed 0.599, null 0.478), and adding the measured seed drift as well reproduces 95--96\% (0.593--0.594); ranges are over the windows used to measure the variances.
This is an in-sample accounting with variances measured on the same runs.

\subsection{Greedy answers and out-of-source items}
\label{app:greedy}

Fifteen constant-LR runs with $\eta \ge 10^{-5}$ store one greedy answer per item and checkpoint (6 schedule-group runs, 6 fresh-seed runs and 3 learning-rate-extension runs).
The greedy verdict of 14.5\% [13.7, 15.3] of items flips between adjacent checkpoints and of 15.3\% [14.4, 16.2] between checkpoints 1000 steps apart ($\gamma(8)/\gamma(1) = 1.06$ [1.05, 1.07]; a thresholded random walk would give about 2.6--2.8).
Successive greedy changes are correlated at $-0.496$ [$-0.500$, $-0.491$], the value for independent per-checkpoint levels ($-0.5$; a random walk gives 0).
Under a threshold model the non-persistent share of the greedy verdict is 0.986 [0.975, 0.999], against 0.984 [0.972, 0.996] for the $T=1$ pass rates of the same runs.
Decoding the base model in 9 separate jobs reproduced every greedy verdict for Qwen2.5-1.5B and Llama-3.2-1B; for OLMo-2-1B the jobs fell into 3 variants differing on at most 18 of 900 items.
Under cosine decay and at $2\times10^{-6}$ greedy verdicts look more non-persistent than $T=1$ pass rates (0.890 vs 0.707 and 0.921 vs 0.451).
At the end of the WSD cooldown (steps 2313--2500), 8.8\% [7.9, 9.5] of greedy verdicts still flip between checkpoints 62.5 steps apart, 0.606 [0.551, 0.664] of the constant parent's rate, falling to 6.0\% at the last pair.
Greedy verdicts amplify tiny weight changes: twin checkpoints whose learning rates differ by at most 0.11\% disagree on 4.5\% [3.9, 5.0] of them, 0.31 of the adjacent-checkpoint flip rate ($T = 1$: 0.10).

\paragraph{The greedy verdict as a second channel.}
SSF can read the greedy verdict as a second observation of the checkpoint: we add a Bernoulli emission whose logit is linear in the item's latent level, with one intercept and slope per checkpoint (SSF+G), and score it with 4 sampled answers and the greedy one per cell against held-out samples, on the 15 runs above (4 subsample seeds).
One greedy answer is worth more than a fifth sample: SSF+G is 1.112 [1.098, 1.124] times better than SSF with 5 sampled answers (9 of 9 runs in which this arm was scored; run-cluster bootstrap [1.090, 1.135]) and level with SSF with 6 (1.015 [1.003, 1.026]; run-cluster [0.993, 1.038]).
GLMM-AR1 gains less from the same verdict.
With the greedy verdict as a fixed effect, SSF+G is ahead by 1.202 [1.187, 1.218] (15 of 15 runs); against the strongest GLMM-AR1 form we built, which also takes the item's mean greedy verdict (a Mundlak term), it is ahead by 1.025 [1.016, 1.033] (run-cluster [0.997, 1.055]; 12 of 15 runs), against 1.010 [1.005, 1.016] for SSF over GLMM-AR1 without the greedy verdict on the same runs.
SSF+G was specified on 9 of the runs; on the other 6 its lead over the Mundlak form is 1.015 [0.996, 1.032].

\paragraph{Benchmark slices.}
Over the 15 main constant-LR runs with $\eta \ge 10^{-5}$, the line-based share is 0.974 [0.951, 0.993] on GSM8K, 0.983 [0.961, 1.004] on MATH-500 and 0.986 [0.956, 1.016] on the 200 Reasoning Gym items, which are not drawn from the GSM8K or MATH sources of MetaMathQA; Reasoning Gym's $\tau^2_{\mathrm{eff}}$ (0.296 [0.266, 0.340]) is 0.920 [0.776, 1.093] of MATH-500's.

\subsection{Run-level inference for SSF versus GLMM-AR1}
\label{app:units}

The item bootstrap of Section~\ref{sec:protocol} conditions on the runs.
Treating the per-run log ratios as a random-effects meta-analysis (DerSimonian--Laird with Hartung--Knapp), SSF/GLMM-AR1 is 1.017 [1.012, 1.023] over the 26 runs (between-run SD 0.012, $I^2 = 0.81$); with the full cross-run item covariance (REML) it is 1.016 [1.009, 1.024].
Runs with the same seed and pool share their data order across families (5 data orders, 3 families); a crossed random-effects model puts the effective number of independent runs at about 8 (8.5 at the REML estimates, roughly 6--14 over plausible family and order variances).
Resampling the five data orders gives [1.009, 1.029], resampling families and orders jointly [1.007, 1.032]; the mean of the three family means is 1.018 [1.007, 1.029] ($t_2$); leaving out one family gives 1.016--1.021 and one data order 1.014--1.021.
The 95\% prediction interval for a new run is 0.992--1.042 (0.992--1.043 under other estimators of the between-run variance), so a new run is above 1 with probability about 0.91--0.92; 17 of the 26 per-run item-bootstrap intervals exclude 1.
Under the same random-effects model the nine fresh-seed runs give 1.009 [1.005, 1.013] (item bootstrap: [1.003, 1.015], Appendix~\ref{app:seeds}), and all lie inside the 26-run prediction interval.
The edge is larger on the 5k pool (32 epochs; 8 runs on 2 data orders), 1.030 [1.013, 1.047], than on the 20k pool, 1.011 [1.008, 1.014] (18 runs); among the 21 runs on the 20k pool at $\eta = 10^{-5}$ (main, fresh seeds and the four 3B runs of Table~\ref{tab:3b}) the prediction interval is 1.009--1.014.
Against the best of our own baselines, SSF/best is 1.093 [1.076, 1.111], with a prediction interval of 1.012--1.181.

\subsection{Is the edge a tuning dividend?}
\label{app:tuning}

SSF's constants were set on three development runs of the main configuration and on the two released OLMo-2-1B RL trajectories (Appendix~\ref{app:ssf}).
We vary them on subsample seed 0, with GLMM-AR1 held fixed; there, the default gives SSF/GLMM-AR1 = 1.019 [1.013, 1.025] (24 of 26 runs).
Scaling both smoothing penalties by $\frac14$ or 4, or the prior-smoothing width by 4, gives 1.017 [1.011, 1.024], 1.019 [1.013, 1.025] and 1.017 [1.011, 1.023] on all 26 runs, and changes SSF's own accuracy by at most 0.16\%.
On a stratified half of 13 runs, a single EM start, a 4$\times$ floor on $q$ or on $\tau$, or a $\frac14$ prior-smoothing width change SSF's accuracy by at most 0.10\% (1.016--1.017 against 1.017 for the default on the same runs).
Constants chosen on the three code-SFT runs instead (penalties 80, $\tau$ floor 0.04, smoothing width 1.2) leave the math edge intact, 1.017 [1.011, 1.023] on the 26 math runs (24 of 26).
On code, where GLMM-AR1 is ahead with the default constants (0.987 [0.980, 0.993]; Appendix~\ref{app:code}), these in-sample constants give 0.991 [0.985, 0.997] (4 subsample seeds): they narrow the code gap but do not close it, and the penalty moves SSF by up to 0.66\%.
One design choice does matter: the fresh restarts of the online fit, part of SSF as specified (Appendix~\ref{app:ssf}).
Without them SSF loses 1.2\% (0.988 [0.987, 0.990]; worse in 19 of 26 runs, by up to 8.7\% in one), and SSF/GLMM-AR1 falls to 1.007 [1.001, 1.013] (19 of 26): the edge shrinks but remains.

For GLMM-AR1 we screened six single-change specifications on the same development runs.
The best, an AR(1) with one item-effect variance per checkpoint (+1.6\% on the development runs), improves on GLMM-AR1 by 0.1\% on the 26 runs (1.001 [0.995, 1.008], better in 15 of 26), and SSF stays ahead of it, 1.017 [1.015, 1.020], in all 26 runs.
Even choosing per run, with the held-out truth, the better of the two GLMM specifications leaves SSF ahead, 1.013 [1.009, 1.016] (24 of 26).
The screen was a single pass over single changes, without combinations.

\subsection{Tracking real RL rollouts}
\label{app:rlreplay}

MoPPS and KGPS were designed to track training prompts from sparse, irregular revisits during RL.
We replay the rollouts of our own GRPO run on OLMo-2-0425-1B-DPO ($\eta = 10^{-6}$; steps 1--227; 32 prompts $\times$ 8 rollouts per step) and forecast each prompt's success rate at its next visit from all earlier rollouts, online: 4,277 revisits of 2,972 prompts.
The squared error of the forecast against the visit's success rate is noise-corrected for its 8 rollouts.
SSF is adapted to irregular visits: each prompt is a chain over its own visits, the walk variance grows with the gap, and lift, tilt and jitter are held constant within 14-step blocks. Relative to SSF, the error is 1.496 [1.406, 1.586] for MoPPS, 1.302 [1.241, 1.372] for KGPS with learning-rate noise, 1.286 [1.227, 1.350] for KGPS with gradient-scale noise and 1.311 [1.248, 1.379] for the last-visit rate.
The gain comes from pooling the drift shared by all prompts and from per-prompt shrinkage, which per-prompt trackers lack by design: a last-visit rate shifted by the global drift already reaches 1.183 [1.134, 1.232].
Since this run shows no detectable nugget (below), SSF's jitter term has little to absorb here: fixing it at its floor gives 1.000 [0.998, 1.003].
GLMM-AR1 (an AR(1) on 7-step bins, with no tilt, no stable prompt intercept and a plug-in forecast, for run time) is weak over its first forecast steps, before revisits enter its data (1.106 [1.065, 1.162] over all forecasts); from step 100 on its error is 1.023 [1.010, 1.039] times SSF's, close to the margin on the SFT runs (1.017 [1.012, 1.023], Appendix~\ref{app:units}).
Ranking prompts by the probability that all 8 rollouts agree (zero advantage), the methods are close (weighted AUC 0.806 for SSF, 0.804 GLMM-AR1, 0.796 MoPPS, 0.792 KGPS); among prompts kept by a $[0.2, 0.8]$ predicted-rate filter, 0.180 [0.156, 0.202] have zero advantage under SSF, 0.205 under KGPS and 0.309 [0.288, 0.331] under MoPPS.
This replay measures forecasting along one fixed trajectory: every method sees the same realised rewards, so the comparison is like for like, but it does not test closed-loop selection, in which the filter would change which prompts are visited.
The replayed run encoded its prompts with a GPT-2-style pre-tokenizer instead of OLMo-2's canonical one, so its rewards can differ slightly from a canonical run's; the forecasting comparison uses the realised rewards and is not affected.
We stopped that run at step 237 and restarted it with the canonical tokenizer: the restart is our GRPO run of Appendix~\ref{app:rl}, scored with the main protocol (SSF/MoPPS (decay 1.0) 2.488, SSF/KGPS-pub-lr 2.091, SSF/FAQ 1.931, SSF/GLMM-AR1 1.017) and pooled in Table~\ref{tab:main} (RL from DPO).

As with SFT from the same start model at the same learning rate ($10^{-6}$; $\tau^2_{\mathrm{eff}} = -0.0056$ [$-0.0193$, 0.0084], Appendix~\ref{app:c3}), we detect no nugget in this run: revisits 1--29 steps apart have noise-corrected semivariance $-0.0013$ [$-0.0033$, 0.0007], and the linear-variogram intercept gives $\tau^2_{\mathrm{eff}} = -0.103$ [$-0.217$, 0.002] after removing the global drift, against 0.358 for constant-LR SFT at $10^{-5}$ and 0.0017 for SFT at $2\times10^{-6}$ (Appendix~\ref{app:rl}).
Over 1,000 steps the restarted run's checkpoint panel does show a small nugget (Appendix~\ref{app:rl}). With one GRPO run at one low learning rate, this does not separate RL from the learning rate.
Change between revisits grows with the lag (0.0064 [0.0043, 0.0090] per 125 steps after detrending), and the global drift accounts for 0.290 [0.234, 0.398] of the change between adjacent visits.

\subsection{Forecasting the next checkpoint}
\label{app:forecast}

Our main protocol scores each method on the checkpoint it has just seen. Here each method forecasts checkpoint $t+1$ from columns $0,\dots,t$ ($t = 1,\dots,18$; the same 26 runs and 4 subsample seeds), scored against the held-out estimate at $t+1$.
The factor uses the plain estimate at $t$ as its reference forecast, so its absolute values are not comparable with those of the main tables; ranks and ratios are.
Methods whose noise parameters are fitted on all columns (WK-F, KG-F, KGPS-pub-lr) are refitted on columns $0,\dots,t$ only.
SSF's one-step predictive mean (the jitter redrawn from its prior and one walk step, with $a_t$, $b_t$ and $\tau_t$ carried forward; no new parameters) is the most accurate forecast of all methods: 1.019 [1.013, 1.026] times better than GLMM-AR1's own one-step forecast (23 of 26 runs) and 1.086 [1.076, 1.095] times better than that of the causal walk filter WK-F (all 26 runs).
It also beats the strongest of the four GLMM-AR1 forecast forms we built (1.010 [1.005, 1.015], i.e.\ 1.0\% lower squared error; 22 of 26 runs) and the per-run best of the four, chosen on the held-out scores (1.010 [1.005, 1.014]).
Its lead over GLMM-AR1's own forecast grows with the horizon: 1.031 [1.023, 1.040] two checkpoints ahead (26 of 26), 1.042 [1.032, 1.053] three ahead (25 of 26) and 1.065 [1.050, 1.080] five ahead (26 of 26); over the strongest form it holds at 1.008--1.011 up to five checkpoints ahead, every interval above 1.
The predictive-mean forecast has no tuned constant.
As the model predicts, SSF's estimate at $t$ forecasts worse, because it includes the jitter of checkpoint $t$, which by the model does not carry over to $t+1$: the predictive mean is 1.051 [1.045, 1.055] times better than it (4.8\% lower squared error), and used as is, the estimate trails GLMM-AR1's estimate used the same way (0.988 [0.984, 0.992]; ahead in 10 of 26 runs; 0.982 under a constant rate, 1.010 under cosine decay), and ties the best of WK-F, LCB2F and BBH-L per run (1.000 [0.993, 1.008]).
The whole gain over SSF's estimate comes from redrawing the jitter; the walk step adds nothing (1.000 [0.999, 1.001]).

\subsection{SSF2: correlated jitter for dense checkpoints}
\label{app:ssf2}

SSF2 keeps SSF's lift, tilt and persistent walk, puts the walk on step time ($x' = x + \mathcal N(0, q\,\Delta t)$), and replaces the independent jitter by $\tau_t u$, where $u$ is a unit Ornstein--Uhlenbeck process in step time ($u' = \rho  u + \mathcal N(0, 1-\rho^2)$, $\rho = e^{-\Delta t/t_c}$); filtering on the $(x,u)$ grid stays exact, and the correlation time $t_c$ is estimated online with $q$.
It was developed on the development runs and one dense window (W1); its code was fixed without use of the other windows' scores.
On the three other dense windows (OLMo-2 W2, Qwen2.5, Llama-3.2; 4 subsample seeds, $m = 4$), SSF2 is worth 1.026 [1.021, 1.031] times the samples of SSF, 1.033 [1.025, 1.040] those of GLMM-AR1 and 1.022 [1.017, 1.027] those of a glmmTMB model with an OU process on step times plus a per-cell nugget, above 1 in all three windows and all 12 window--seed pairs.
Per window, $F$ for SSF / SSF2 / GLMM-AR1 / GLMM-OU is 5.308 / 5.466 / 5.320 / 5.371 (W2), 4.857 / 4.970 / 4.812 / 4.869 (Qwen2.5) and 4.469 / 4.581 / 4.411 / 4.460 (Llama-3.2).
The gain lies in the regular 10-step part of the windows (SSF2/SSF 1.029 [1.024, 1.034] beyond offset 20); on the log-spaced start it is 1.008 [1.004, 1.013], and there SSF2 does not beat GLMM-AR1 (0.995 [0.985, 1.005]).
On seed 0, the correlated jitter gives most of the gain (SSF2 over SSF2 with independent jitter 1.023 [1.018, 1.028]); the step-time walk alone gives 1.008 [1.003, 1.012] over SSF.
At the end of each window the online correlation time is 13.5--27.3 steps (mean of window means 19.7), consistent with the variogram's 22.5 [19.0, 30.0]; it needs 10--15 dense columns to settle and was still drifting upward at the end of most windows.
On six main runs (125-step grid), SSF2 keeps the edge over GLMM-AR1 (1.014 [1.006, 1.022], 5 of 6) but is slightly below SSF, 0.998 [0.996, 0.9999] (1 of 6 above 1), at about three times SSF's compute, so SSF suffices on that grid.

\section{Batch Size, Cooldown Forks and Adaptive Evaluation}
\label{app:rev3}

\subsection{Batch-size scaling of jitter}
\label{app:batch}

\paragraph{Design.}
The OLMo-2 runs fully fine-tune OLMo-2-1B on the 20k pool with AdamW ($\beta_1 = 0.9$, $\beta_2 = 0.999$, $\epsilon = 10^{-8}$, gradient clipping at norm 1), a constant learning rate after a warm-up of 3\% of the steps, and 160k examples in the same order (seed 5; 8 epochs of the pool) at every batch size $B$.
A checkpoint is saved every 8000 examples (20 per run), as in the main runs: every 500 steps at $B = 16$ (10000 steps), 125 at $B = 64$ (2500 steps) and 31 or 32 at $B = 256$ (625 steps).
The six cells lie on the three lines through $(B, \eta) = (64, 10^{-5})$ along which $\eta$, $\eta/\sqrt{B}$ or $\eta/B$ stays fixed (Table~\ref{tab:batch}).
Two further lines of constant $\eta/\sqrt{B}$ pass through the same cells.
The $B = 64$ reference curve consists of 13 constant-LR runs on the 20k pool (two are development runs): three at $2\times10^{-6}$, one at $5\times10^{-6}$, six at $10^{-5}$, one at $2\times10^{-5}$ and two at $3\times10^{-5}$.
A repeat of the seed-5 $B = 64$, $10^{-5}$ run with the same order differs from it by 0.111 in $\log\tau^2_{\mathrm{eff}}$ and is kept out of all fits.
On Qwen2.5-1.5B we ran the two $\eta/\sqrt{B}$ cells ($B = 16$ at $5\times10^{-6}$, $B = 256$ at $2\times10^{-5}$; seed 5, same checkpoint spacing) against a $B = 64$ reference curve of 11 constant-LR runs: three at $2\times10^{-6}$, one at $5\times10^{-6}$, five at $10^{-5}$, one at $2\times10^{-5}$ and one at $3\times10^{-5}$; a same-order repeat of its seed-5 $10^{-5}$ run (log difference 0.033) is again kept out.
We use the line-based $\tau^2_{\mathrm{eff}}$ of Section~\ref{sec:jitter-def} (lags 1--8 checkpoints, from the first scored checkpoint); an independent reimplementation reproduces every value to six significant digits.

\paragraph{Model.}
Over the 19 runs we fit $\log\tau^2_{\mathrm{eff}} = a + b_1 u + b_2 u^2$ with $u = \log\eta - c\log(B/64)$, so that $c = 0$ means the step size alone sets jitter, $c = \tfrac12$ the ratio $\eta/\sqrt{B}$ and $c = 1$ the ratio $\eta/B$.
We profile $c$ on a grid and report two 95\% intervals: an F-profile interval, and one that takes the between-seed standard deviation of $\log\tau^2_{\mathrm{eff}}$ in the $B = 64$ replicate groups (0.165, 8 degrees of freedom) as the known run noise.

\begin{table}[t]
\centering
\footnotesize
\setlength{\tabcolsep}{3pt}
\begin{tabular}{@{}lcccc@{}}
\toprule
line & $B{=}16$ & $B{=}64$ & $B{=}256$ & $\Delta$ \\
\midrule
$\eta = 10^{-5}$ & 0.424 & 0.265 & 0.092 & $-1.530$ \\
$\eta/B = 1.56\times10^{-7}$ & 0.113 & 0.265 & 0.389 & $+1.235$ \\
$\eta/\sqrt{B} = 6.25\times10^{-7}$ & 0.113 & 0.100 & 0.092 & $-0.211$ \\
$\eta/\sqrt{B} = 1.25\times10^{-6}$ & 0.236 & 0.265 & 0.246 & $+0.040$ \\
$\eta/\sqrt{B} = 2.5\times10^{-6}$ & 0.424 & 0.396 & 0.389 & $-0.085$ \\
\bottomrule
\end{tabular}
\caption{$\tau^2_{\mathrm{eff}}$ of OLMo-2-1B along lines of fixed $\eta$, $\eta/B$ and $\eta/\sqrt{B}$, at a matched number of examples (single runs; $B = 64$: the seed-5 run, or seed 3 at $5\times10^{-6}$; the mean of six seeds at $10^{-5}$ is 0.233). $\Delta = \log(\tau^2_{B=256}/\tau^2_{B=16})$; the noise of one such log ratio is about $\sqrt2 \cdot 0.165 = 0.23$.}
\label{tab:batch}
\end{table}

\paragraph{Results.}
Figure~\ref{fig:jitter}b plots the 19 runs: the $B = 64$ runs at $\eta$, and each $B = 16$ or 256 run both at $\eta$ (open) and at $\eta\sqrt{64/B}$ (filled, with its 95\% item-bootstrap interval).
The exponent is $c = 0.530$ (F-profile interval [0.463, 0.600]; [0.448, 0.615] with the between-seed noise).
Step size alone ($c = 0$) and $\eta/B$ ($c = 1$) are excluded ($F = 232$ and 183, both $p < 10^{-9}$); $c = \tfrac12$ is not ($p = 0.36$).
With $c = \tfrac12$, the $B = 64$ curve predicts the six other cells with a root-mean-square error of 0.084 in $\log\tau^2_{\mathrm{eff}}$, below the between-seed standard deviation (0.165); with $c = 0$ or $c = 1$ the error is 0.865 or 0.771.
All three $\eta/\sqrt{B}$ lines in Table~\ref{tab:batch} are flat within the noise of one log ratio, while the $\eta$ and $\eta/B$ lines move by 5--7 times that noise.
The estimate is stable: leaving out one run gives 0.507--0.540, the $B = 16$ cells alone 0.568 [0.440, 0.708], the $B = 256$ cells alone 0.502 [0.370, 0.620], the seed-5 runs alone 0.535 [0.487, 0.580] and the fit without the $2\times10^{-6}$ runs 0.532 [0.485, 0.583]; a cubic in $u$, a line in $u$ without the $2\times10^{-6}$ reference runs and a seed-5 fixed effect give 0.532, 0.537 and 0.532.

\paragraph{Second family.}
On Qwen2.5-1.5B, $\tau^2_{\mathrm{eff}}$ is 0.352 at $B = 16$ and 0.293 at $B = 256$, against 0.335 for the seed-5 $B = 64$, $10^{-5}$ run on the same $\eta/\sqrt{B}$ line ($\Delta = -0.183$).
Over the 13 runs, $c = 0.578$ (F-profile interval [0.330, 0.830], the same with the between-seed noise: SD 0.213, 6 degrees of freedom).
Step size alone and $\eta/B$ are excluded ($F = 24.4$, $p = 0.0008$; $F = 13.7$, $p = 0.005$); $c = \tfrac12$ is not ($p = 0.49$).
With $c = \tfrac12$ the $B = 64$ curve predicts the two cells with a root-mean-square error of 0.119 (0.719 with $c = 0$, 0.540 with $c = 1$).
The interval is wider than for OLMo-2 because there are only two cells, both on one line, and run noise is higher (between-seed SD 0.213 against 0.165); leaving out one run gives 0.512--0.625, and at matched loss (0.035--0.15) $c = 0.568$ [0.323, 0.818].
A joint fit over both families (32 runs; one $c$, family-specific $a$, $b_1$, $b_2$) gives $c = 0.540$ (F-profile [0.468, 0.610]; [0.453, 0.625] with the pooled between-seed noise, SD 0.187, 14 degrees of freedom); step size alone and $\eta/B$ are excluded ($p < 10^{-11}$), $c = \tfrac12$ is not ($p = 0.28$), and separate exponents per family fit no better ($F = 0.23$, $p = 0.63$).
At matched loss the joint fit gives 0.517 [0.412, 0.620]. At matched examples with the decorrelated lags below, it gives 0.590 [0.507, 0.672], which excludes step size alone and $\eta/B$ and also $\tfrac12$ ($p = 0.035$; for OLMo-2 alone this variant gives 0.523 on the linear scale, below).

\paragraph{Matched loss and training loss.}
Restricting each run to the checkpoints whose training loss lies in 0.035--0.15, a band that keeps at least five checkpoints of every run (the $2\times10^{-6}$ runs never go below a loss of 0.109), gives $c = 0.495$ [0.375, 0.615] (step size alone and $\eta/B$ excluded, $p < 10^{-6}$).
Narrower bands give 0.398 [0.265, 0.525] (0.05--0.15) and 0.575 [0.415, 0.770] (0.035--0.09, 16 runs).
The training loss itself follows $c = 0.515$ [0.450, 0.580], and the loss curves along each $\eta/\sqrt{B}$ line nearly coincide.
Within $B = 64$, jitter still rises with $\eta$ at matched loss (log-log slope 0.63--0.89 across the bands), so it is not a function of the loss level alone.

\paragraph{Decorrelation in examples, not steps.}
At $B = 64$, 90\% of the jitter decorrelates within about 55 optimiser steps (Appendix~\ref{app:dense}).
Jitter that decorrelated over a fixed number of steps would be partly shared by the $B = 256$ checkpoints, 31 steps apart, and pull lags 1--3 below the line through lags 4--8.
They lie no further below it than at $B = 64$, where checkpoints are 125 steps apart: the lag-1 excess is $-0.09$ and $-0.04$ of the nugget for the $B = 256$ cells at $2\times10^{-5}$ and $4\times10^{-5}$ (the $10^{-5}$ cell is concave, $+0.63$), against $+0.04$ to $-0.16$ for the seven $B = 64$, $10^{-5}$ runs.
This is consistent with jitter decorrelating over a number of examples rather than of steps; with two single-seed cells the comparison is not precise.
Using only lags of at least 120 steps (which changes only the $B = 256$ cells) gives $c = 0.593$ [0.502, 0.682] at matched examples (the only OLMo-2 variant whose interval excludes $\tfrac12$, $p = 0.047$; fitted on the linear scale it gives 0.523, $p = 0.63$ for $\tfrac12$) and 0.438--0.637 in the loss bands; across all eight OLMo-2 variants, step size alone has $p \le 2.4\times10^{-4}$ and $\eta/B$ has $p \le 0.017$.

\paragraph{Scope.}
The grid varies $\eta$ and $B$ only.
In the grid, Adam's $\beta_1$, $\beta_2$ and $\epsilon$ were the same at every $B$, whereas the square-root scaling rule of \citet{Malladi:2022:sde} also rescales them (with $\kappa = B/64$: $1-\beta \to \kappa(1-\beta)$, $\epsilon \to \epsilon/\sqrt{\kappa}$).
A run of the $B = 256$, $2\times10^{-5}$ cell under the full rule ($\beta_1 = 0.6$, $\beta_2 = 0.996$, $\epsilon = 5\times10^{-9}$; same examples, same order) has $\tau^2_{\mathrm{eff}} = 0.244$, against 0.246 with fixed $\beta$ and $\epsilon$ (log ratio $-0.008$, item-bootstrap 95\% interval [$-0.18$, 0.17]) and 0.265 for the $B = 64$, $10^{-5}$ run on the same $\eta/\sqrt{B}$ line (mean of six seeds 0.233); the decorrelated variant gives 0.284 against 0.270.
So at this cell fixed $\beta$ and $\epsilon$ leave jitter unchanged, and the half-life of $\beta_2$ at $B = 256$ (about 693 steps, longer than the run) does not bias it measurably; the $B = 256$ cells alone also give a slightly lower $c$ (0.502) than the $B = 16$ cells (0.568).
This run is kept out of all fits.
Gradient clipping is active on 93--100\% of steps at $B = 16$ and on about 1\% at $B = 256$; rerunning the $B = 16$, $5\times10^{-6}$ cell without clipping gives 0.919 [0.790, 1.085] and 0.993 [0.838, 1.163] (OLMo-2, two data orders) and 0.942 [0.842, 1.048] (Qwen2.5) times the clipped run's $\tau^2_{\mathrm{eff}}$, 0.951 [0.878, 1.032] pooled, within the noise of same-order repeats at $B = 64$ (0.89 and 0.97; Appendix~\ref{app:r4}).
All cells use one seed; Qwen2.5-1.5B has only the two $\eta/\sqrt{B}$ cells.

\subsection{Cooldown forks}
\label{app:cooldown}

\begin{table*}[t]
\centering
\footnotesize
\setlength{\tabcolsep}{3pt}
\begin{tabular}{@{}lcccc@{}}
\toprule
 & OLMo-2 & Qwen2.5 & Llama-3.2 & OLMo-2-7B \\
\midrule
cooldown spread / $g_0$ & 0.51 & 0.72 & 0.95 & 0.72 \\
constant spread / $g_0$ & 1.70 & 1.61 & 2.12 & 1.60 \\
cooldown / constant & 0.30 & 0.45 & 0.45 & 0.45 \\
\quad leave one branch out & 0.28--0.32 & 0.39--0.49 & 0.43--0.47 & 0.42--0.49 \\
cooldown spread, $\tau^2$ scale & 0.119 & 0.260 & 0.268 & 0.358 \\
constant-LR $\tau^2_{\mathrm{eff}}$ (original run) & 0.230 & 0.336 & 0.304 & 0.453 \\
greedy flips, cooldown & 0.104 & 0.175 & 0.118 & 0.144 \\
greedy flips, constant & 0.128 & 0.199 & 0.140 & 0.183 \\
\midrule
replay spread / $g_0$, cooldown & 0.02 & 0.06 & 0.13 & 0.10 \\
replay spread / $g_0$, constant & 0.55 & 0.71 & 0.91 & -- \\
replay / order spread, cooldown & 0.04 & 0.08 & 0.13 & 0.14 \\
replay / order spread, constant & 0.32 & 0.44 & 0.43 & -- \\
greedy flips, cooldown replay & 0.043 & 0.097 & 0.079 & 0.063 \\
greedy flips, constant replay & 0.118 & 0.184 & 0.103 & -- \\
\midrule
pass-rate range, cooldowns (points) & 0.33 & 0.61 & 0.53 & 0.44 \\
greedy-accuracy range, cooldowns (points) & 1.56 & 2.33 & 2.67 & 1.66 \\
\bottomrule
\end{tabular}
\caption{Cooldown forks: spread between the endpoints of branches from the same step-2000 state (lenient grading; spreads relative to the original run's per-checkpoint nugget $g_0$). Ranges are over the five cooldown branches (OLMo-2-7B: four). Replay rows: the same-order replay pair of each kind (one pair per family); order spread: the spread between all branches of that kind above. First three columns: the 1--1.5B parents (OLMo-2-1B, Qwen2.5-1.5B, Llama-3.2-1B). OLMo-2-7B: branches of the constant-LR seed-3 run itself, four cooldowns and three constant branches, one cooldown replay pair; --: no constant-LR replay at 7B.}
\label{tab:cooldown}
\end{table*}

\paragraph{Design.}
For each family we rerun the constant-LR main-pool seed-3 run ($\eta = 10^{-5}$) and, from its full state (weights and optimiser moments) at step 2000, train branches for 500 steps: five WSD cooldowns, decaying linearly to zero as in Appendix~\ref{app:setup}, and three at constant $\eta$, one of them the parent's own continuation.
One branch of each kind keeps the parent's data order; the others (four cooldowns, two constant) reorder the examples of steps 2001--2500 with different seeds.
To separate data order from nondeterministic GPU kernels, we rerun each parent once more to step 2000 and from its state train a same-order replay pair per kind: two branches with identical commands and the parent's data order.
Each endpoint (step 2500) is evaluated on the 900 items of the evaluation set with 64 samples per item at temperature 1.0 and greedily.

\paragraph{Statistic.}
For two branches $a$ and $b$, $\tfrac12[(\hat p_a - \hat p_b)^2 - \hat v_a - \hat v_b]$ with $\hat v = \hat p(1-\hat p)/(n-1)$ estimates half the squared difference of their true pass rates on an item, free of sampling noise.
We average it over items and over all pairs of an arm (10 cooldown pairs, 3 constant pairs) and report it relative to the nugget $g_0$ of the original constant-LR run (steps 250--2500, line-based, Section~\ref{sec:jitter-def}), and on the $\tau^2_{\mathrm{eff}}$ scale (divided by the mean unbiased $p^2(1-p)^2$ of the endpoint cells).
Intervals are 95\% item-bootstrap intervals (300 replicates), conditional on the branches, so they do not include the variability of the order draws; for the per-family ratio, leave-one-branch-out ranges (Table~\ref{tab:cooldown}) show how much single draws matter.

\paragraph{Results.}
Pooled over families, the cooldown branches end apart by 0.74 [0.66, 0.82] of the nugget and the constant branches by 1.75 [1.55, 1.96]; the ratio of the two is 0.42 [0.36, 0.49] (Table~\ref{tab:cooldown}).
Using only the reordered branches (6 cooldown pairs; one constant pair per family) gives 0.73 [0.66, 0.82] and 0.39 [0.32, 0.47], and strict grading gives 0.74 and 0.42.
In the original WSD branches the nugget over steps 2313--2500 is 0.011 (Qwen), 0.064 (Llama) and 0.079 (OLMo) of the parent's, 0.046 [$-$0.045, 0.154] pooled (Section~\ref{sec:jitter-schedule}); over the last quarter of the six cosine runs (steps 1875--2500) it is $-$0.003 to 0.066 of the matched constant-LR run's (highest in Llama-3.2 on the 5k pool): late in a cooldown the checkpoints barely jitter, but branches with different orders still end apart, on average over items by 0.51--0.95 of the per-checkpoint nugget at a constant rate.
Greedy verdicts differ between cooldown branches on 10.4--17.5\% of items, 0.85 [0.80, 0.92] of the rate between constant branches.
Mean pass rates of the five cooldowns of a family lie within 0.33--0.61 points, greedy accuracy within 1.56--2.67 points.
An independent rerun of the whole run with the same data order also ends apart from the original: 0.82, 1.16 and 1.99 of the nugget at the cooldown endpoint and 1.43, 1.53 and 1.25 at the constant one (OLMo, Qwen, Llama), consistent with reruns being independent trajectories (Appendix~\ref{app:dense}).

\paragraph{Same-order replay.}
Two cooldowns run with identical commands from one step-2000 state end apart by 0.068 [0.032, 0.100] of the nugget, 0.093 [0.044, 0.139] of the spread between all cooldown branches (per family 0.04, 0.08 and 0.13; strict grading 0.093), so data order sets about nine tenths of the cooldown spread.
At a constant rate the replay pair ends apart by 0.73 [0.61, 0.83] of the nugget, 0.41 [0.35, 0.48] of the spread between the constant branches: over 500 steps without decay, kernel noise alone moves trajectories far apart, as in reruns (Appendix~\ref{app:dense}).
Net of the replay spread, the order-driven spread is 0.67 [0.58, 0.76] of the nugget for cooldowns and 1.03 [0.82, 1.23] for constant branches, a ratio of 0.65 [0.52, 0.84].
Greedy verdicts are more sensitive to kernel noise: same-order cooldown replays differ on 7.3\% [6.2, 8.3] of items (constant: 13.5\% [12.2, 14.9]), 0.41--0.67 of the rate between cooldown branches with different orders.
Each of these values rests on one replay pair per arm and family, and the replay parent is a rerun, not the parent of the other branches.

\paragraph{At 7B.}
On OLMo-2-7B the branches start from the step-2000 state of the constant-LR seed-3 run itself (Appendix~\ref{app:7b}): its WSD branch and three cooldowns with new orders, its own continuation and two constant branches with new orders, and a same-order replay of its WSD branch from the same state (last column of Table~\ref{tab:cooldown}).
The cooldowns end apart by 0.72 [0.61, 0.86] of the nugget and the constant branches by 1.60 [1.41, 1.82], a ratio of 0.45 [0.38, 0.54] (reordered branches only 0.42 [0.34, 0.55]; strict grading 0.45), at the upper end of the 1--1.5B values of 0.30--0.45.
Over steps 2313--2500 the nugget of the four cooldowns is 0.008 [$-$0.045, 0.074] of the parent's (pooled), and that of the two reordered constant branches 0.97 [0.68, 1.50].
Greedy verdicts differ between cooldown branches on 14.4\% of items, 0.79 [0.69, 0.89] of the rate between constant branches.
The replay ends apart from the original cooldown by 0.10 [0.05, 0.15] of the nugget, 0.14 [0.08, 0.22] of the cooldown spread, so data order sets about 0.86 of it (1--1.5B: about nine tenths); greedy verdicts of the replay pair differ on 6.3\% [4.5, 7.8] of items.
These values rest on one parent, one branch point and few order draws, and with no constant-LR replay at 7B the net order-driven ratio is not available.

\subsection{Adaptive evaluation budget}
\label{app:adaptive}

\paragraph{Setup.}
For each of the 26 runs and 4 subsample seeds, the samples of every scored cell are split once into an allocation pool of 8 and held-out truth (the other 8 or 24).
An arm that spends $m$ samples on a cell sees the first $m$ of the pool in a fixed random order, common to all arms.
The budget $\bar m$ is the mean number of samples per item and scored checkpoint.
Uniform arms spend $m = \bar m$ on every cell and estimate with $c/n$ or with SSF.
Adaptive arms spend one sample per item at each checkpoint, update SSF online on it, and give the remaining $(\bar m - 1)I$ samples, at most 8 per cell, to the cells with the largest expected gain under SSF's posterior of $p_{it}$, matched to a Beta distribution; they then refit SSF on the full checkpoint.
The pass@1 objective is the expected reduction of the posterior variance, which is concave in the number of added samples, so greedy allocation maximises it at each checkpoint; the filter objective is the expected reduction of the probability of the wrong decision on $p \in [0.2, 0.8]$.
Three further arms keep the SSF estimator and change only the allocation score: the history-pooled rate, $\bar p(1-\bar p)$ times the drop in $1/n_{\mathrm{eff}}$, with BBH-L's pooled counts and effective size (H-pq); the expected variance reduction under BBH-L's history Beta posterior (H-Beta); and the same under the posterior of the simplified SSF-T1-normal (S-T1n).
A history-free variance allocator is no alternative: after the pilot sample every cell's Jeffreys posterior is Beta(1.5, 0.5) or its mirror, with equal variance, so it allocates uniformly up to ties.
The arm A-Beta below is therefore uniform allocation with each cell's Jeffreys posterior mean; it measures the history-free estimator.
The error and factor $F$ follow Section~\ref{sec:protocol}, with intervals from 300 item-bootstrap replicates; the saving of an arm is $4/\bar m^\ast$, where $\bar m^\ast$ is the budget at which its $F$ equals that of uniform SSF at $\bar m = 4$ (log-log interpolation over budgets of 1.5--6).

\begin{figure}[t]
\centering
\includegraphics[width=\columnwidth]{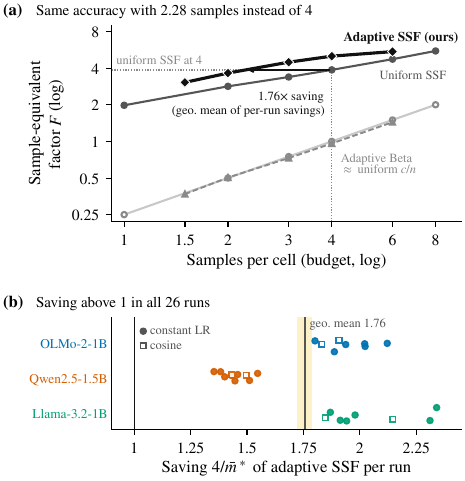}
\caption{Adaptive evaluation budget (26 runs, 64 start samples per item, errors averaged over 4 subsample seeds).
(a) $F$ (geometric mean over runs) against samples per cell for uniform $c/n$, uniform SSF, uniform allocation with each cell's Jeffreys posterior mean (adaptive Beta: the variance allocator under each cell's own Beta posterior, uniform after the pilot sample; it overlaps uniform $c/n$) and the variance allocator under SSF's posterior (adaptive SSF); the adaptive arms start at 1.5 samples, as they first spend one per item.
(b) Saving $4/\bar m^\ast$ of adaptive SSF in each run, where $\bar m^\ast$ is the budget at which it reaches the run's uniform 4-sample SSF; line and band: geometric mean 1.76 [1.72, 1.79] (95\%, 300 item-bootstrap replicates, runs fixed). Filled: constant LR; open: cosine.}
\label{fig:adaptive}
\end{figure}

\paragraph{Results.}
Uniform SSF at 4 samples reaches $F = 3.875$ under this split (3.863 in Table~\ref{tab:main_full}).
Adaptive SSF reaches it with a saving of 1.76 [1.72, 1.79] (geometric mean over runs of the per-run saving; 4 divided by the unrounded saving gives 2.28 samples per cell), above 1 in all 26 runs (Qwen2.5 1.35--1.55, OLMo-2 1.80--2.12, Llama-3.2 1.85--2.34).
At equal budgets of 2 and 4 samples, adaptive SSF has $F = 3.648$ and 5.024, against 2.839 and 3.875 for uniform SSF (Figure~\ref{fig:adaptive}).

A-Beta, uniform allocation with the history-free Jeffreys estimate, reaches only $F = 1.20$--1.70 at 6 samples (geometric mean 1.44), below uniform SSF at 2 samples (2.839) in every run.
The saving is above 1 in every run whatever its jitter size, and across runs it is not ordered by $\tau^2_{\mathrm{eff}}$ (Spearman 0.19, $p = 0.36$, with the $\tau^2_{\mathrm{eff}}$ of Table~\ref{tab:perrun}); it is lowest for Qwen2.5 (ranges above).
Adaptive SSF stays calibrated: its 90\% predictive intervals cover 0.889--0.903 of held-out counts per run at every budget from 1.5 to 6.
With 4 instead of 64 start samples per item, the saving is 1.21--1.92 in 24 of 26 runs; in the other two (Llama-3.2, 5k pool), adaptive SSF at 2 samples already exceeds uniform SSF at 4, a saving above 2, the largest this grid can resolve.
Counting the start column, the saving is 23.3\% of all samples per item with the 64-sample start ($64 + 19 \times 2.28 = 107.3$ against 140) and 33.2\% with the 4-sample start (2.60 samples per cell from the pooled curves, 53.4 against 80).

\paragraph{Which posterior allocates best.}
With the SSF estimator fixed (subsample seed 0, 64-sample start; Table~\ref{tab:alloc}), allocating by SSF's posterior saves 1.762 [1.709, 1.808], more than allocating by the history-pooled rate (1.598 [1.564, 1.629]) or by the history Beta posterior (1.587 [1.556, 1.618]) in all 26 runs (paired ratios 1.103 [1.082, 1.116] and 1.110 [1.089, 1.126]).
The posterior of the simplified SSF-T1-normal allocates as well as the full one (1.764 [1.711, 1.810]; ratio 0.999 [0.993, 1.004]).
With the 4-sample start (seed 0), SSF allocation reaches $F = 2.889$ and 4.185 at 2 and 4 samples per cell, against 2.826 and 3.970 for H-pq and 2.795 and 4.099 for H-Beta.
With the 64-sample start every arm stays calibrated (90\% PIT coverage 0.889--0.908 per run).

\begin{table}[t]
\centering
\footnotesize
\setlength{\tabcolsep}{3pt}
\begin{tabular}{@{}lccc@{}}
\toprule
Allocation & $F$ at 2 & $F$ at 4 & Saving [95\%] \\
\midrule
Uniform & 2.825 & 3.860 & 1 \\
H-pq & 3.406 & 4.916 & 1.598 [1.564, 1.629] \\
H-Beta & 3.412 & 4.874 & 1.587 [1.556, 1.618] \\
S-T1n & 3.643 & 4.982 & 1.764 [1.711, 1.810] \\
SSF & 3.630 & 4.981 & 1.762 [1.709, 1.808] \\
\bottomrule
\end{tabular}
\caption{Allocation rules with the SSF estimator fixed (26 runs, subsample seed 0, 64-sample start; one pilot sample per cell): uniform, history-pooled rate (H-pq), history Beta posterior (H-Beta), simplified SSF-T1-normal posterior (S-T1n) and SSF's posterior. $F$ at 2 and 4 samples per cell (geometric mean over runs); saving $4/\bar m^\ast$ against uniform SSF at 4 samples. H-pq, H-Beta and S-T1n were run at budgets 2--4 (also 1.5 in 16 runs); every $\bar m^\ast$ lies inside the grid.}
\label{tab:alloc}
\end{table}

\paragraph{Prompt filtering.}
For the filter $p \in [0.2, 0.8]$, decisions are $P(0.2 \le p \le 0.8) > 0.5$, scored against a truth that is decisive (Jeffreys posterior of the held-out samples at least 0.9 on one side).
With 2 samples per cell, the filter objective misclassifies 0.045 of these decisions, as few as uniform SSF with 4 (0.046) and fewer than $c/n$ with 4 (0.115); the share of kept prompts with zero advantage in groups of 8 is 0.099, 0.103 and 0.233 (means of per-run shares; with the 8-sample allocation pool as truth source these differ slightly from the 0.108 and 0.220 of Appendix~\ref{app:downstream}).

\end{document}